%% file: main.tex
\pdfoutput=1
\documentclass[]{mosi}
\usepackage{enumitem}
\usepackage[hang,flushmargin]{footmisc}
\usepackage{tabularx}
\usepackage{needspace}
\usepackage{tikz}
\usetikzlibrary{arrows.meta,positioning}
\input{design}

\newcommand{\reportname}{\etamodel: On the Emergence of}
\newcommand{\reportcontinuation}{Robot Use Capabilities in Agentic Models}
\newcommand{\reportteam}{OpenETA Team}
\hypersetup{pdftitle={\reportname\space\reportcontinuation},
            pdfauthor={\reportteam}}
\input{tables__numbers}
\title{\boldmath\reportname\\\reportcontinuation}
\author{\hyperref[sec:credits]{\reportteam}}
\abstract{
We introduce \etamodel{} (ETA0), a 27B agentic model for robot use.
In the ETA System, \etamodel{} controls simulated and physical robots
through a shared interface called OpenETA. Given a goal, the model
decides what to measure and how to move the robot, then uses the
result of each motion to revise its plan.
To study which capabilities emerge from simulated experience alone,
we fine-tune the base model directly on 2,083 successful trajectories
from 38 LIBERO tasks. This raises success on 24 RoboCasa kitchen tasks
from 25.0\% to 50.4\%. On a physical Franka arm, the simulation-only
variant finds a block moved mid-reach and places it in the tray in all
five trials. After two passes over the recorded trajectories, this
variant reaches 85.5\% on LIBERO, close to the full model's 88.5\%.
Trained on both real and simulated data, \etamodel{} completes 29 of 30
Franka trials and coordinates two arms on a Piper platform unseen
during training. On LIBERO-Pro, \etamodel{} succeeds in 81.0\% of trials
where the task changes, compared with published rates of 0.0--0.8\%
for three vision-language-action (VLA) models.
We also observe one-shot skill transfer. After seeing the arm write
the digit 2 once, \etamodel{} writes \textsc{ETA} on a whiteboard
without further training.
}
\renewcommand{\arraystretch}{1.14}
\begin{document}
\maketitle
\begingroup
\input{extended__introduction}
\endgroup
\Needspace{10\baselineskip}
\input{extended__system}
\Needspace{9\baselineskip}
\input{extended__training}
\input{extended__simulation}
\input{extended__physical}
\begingroup
\setlength{\parskip}{3pt plus 1pt}
\setlength{\intextsep}{4pt plus 1pt minus 1pt}
\captionsetup[figure]{skip=4pt}
\input{drafts__piper_deployment}
\endgroup
\Needspace{.88\textheight}
\input{extended__context}
\Needspace{12\baselineskip}
\input{extended__discussion}
\input{sections__contributions}
\clearpage
\phantomsection
\markboth{References}{}\pdfbookmark[1]{References}{reportrefs}
\providecommand{\doi}[1]{\href{https://doi.org/#1}{doi: #1}}
\bibliographystyle{unsrtnat}
\begingroup
\Urlmuskip=0mu plus 2mu\relax
\bibliography{references}
\endgroup
\appendix
\input{sections__implementation}
\input{sections__coordination}
\input{sections__coordination_details}

\input{sections__experience}
\input{drafts__piper_failure_cases}
\end{document}

%% file: design.tex
\usepackage{helvet}
\usepackage[scale=.965,nosfdefault]{sourcesanspro}
\AtBeginEnvironment{figure}{}
\fancypagestyle{firststyle}{%
  \fancyhead[R]{}%
  \fancyhead[L]{%
    \vskip 6mm
    \includegraphics[height=9mm]{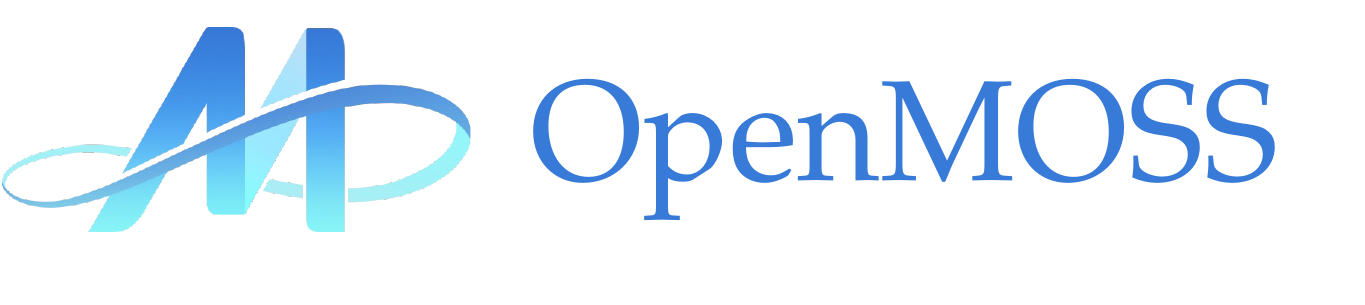}%
    \hspace{3mm}\includegraphics[height=9mm]{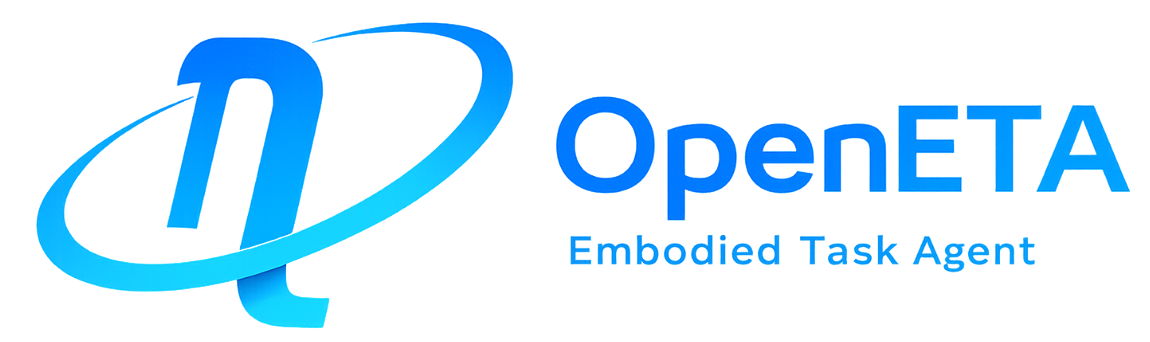}}}
\usepackage{pgfplots}
\usepackage{twemojis}
\usepackage{fontawesome5}
\pgfplotsset{compat=1.18}
\usetikzlibrary{calc,patterns.meta,backgrounds}
\definecolor{deep}{HTML}{16355B}
\definecolor{muted}{HTML}{51647A}
\definecolor{tealink}{HTML}{087C77}
\definecolor{ochre}{HTML}{B65024}
\definecolor{slate}{HTML}{71829A}
\definecolor{paperblue}{HTML}{EFF5FC}
\definecolor{grid}{HTML}{D9E2EB}
\definecolor{ink}{HTML}{192E44}
\definecolor{lavender}{HTML}{795B93}
\newcommand{\etamodel}{\texorpdfstring{\ensuremath{\eta_0}}{\unichar{951}\unichar{8320}}}
\newcommand{\etalabel}{{\boldmath\etamodel}}
\newcommand{\chartfont}{\sffamily\fontsize{8.8}{10.2}\selectfont}
\newcommand{\tickfont}{\sffamily\fontsize{7.9}{9.3}\selectfont}
\newcommand{\panelname}[1]{{\sffamily\bfseries\color{deep}#1}}
\newcommand{\panel}[1]{{\sffamily\bfseries\color{mosiblue}#1}}
\newcommand{\keyrow}{\rowcolor{paperblue}}

\newcommand{\tabfont}{\fontsize{9.3}{10.9}\selectfont\sffamily}
\newcommand{\smalltab}{\fontsize{8.7}{10.15}\selectfont\sffamily}
\newcommand{\framecaption}[1]{{\chartfont\color{deep}#1}}

\newcommand{\tint}[1]{\cellcolor{mosiblue!#1}}
\AtBeginEnvironment{tabular*}{\sffamily\color{ink}}
\AtBeginEnvironment{tabularx}{\sffamily\color{ink}}
\AtBeginEnvironment{table}{\arrayrulecolor{muted!68}}
\newcommand{\reportlink}[3]{%
  \makebox[8.65em][c]{\href{#1}{\mbox{#2\hspace{.45em}\textbf{#3}}}}}
\newcommand{\reportlinkdivider}{%
  \makebox[0pt][c]{\textcolor{muted!16!paperblue}{\rule[-.2ex]{.55pt}{1.9ex}}}}
\newcommand{\reportlinks}{%
  {\centering\sffamily\fontsize{10.5}{12}\selectfont
  \reportlink{https://openmoss.ai/OpenETA/index.html}%
    {\raisebox{-.26ex}{\twemoji[height=1.96ex]{1f310}}}{Project}%
  \reportlinkdivider%
  \reportlink{https://github.com/OpenMOSS/OpenETA}%
    {\raisebox{-.09ex}{\color{ink}\large\faGithub}}{Code}%
  \reportlinkdivider%
  \reportlink{https://huggingface.co/collections/OpenMOSS-Team/openeta}%
    {\raisebox{-.34ex}{\twemoji[height=2.14ex]{1f917}}}{Models}%
  \par}}

\renewcommand{\checkdatalist}{\reportlinks}

%% file: tables__numbers.tex
\newcommand{\proRate}{82.0\%}
\newcommand{\tenRate}{69.0\%}
\newcommand{\proTenRate}{51.6\%}
\newcommand{\pairedN}{613}
\newcommand{\stageOnePairedMean}{13.83}
\newcommand{\etaPairedMean}{5.98}
\newcommand{\pairedEvalSaving}{7.85}

%% file: extended__introduction.tex
\begingroup
\setlength{\intextsep}{5pt}
\input{figures__overview}
\endgroup

\section{Introduction}

What does an agentic model need to learn to use a robot in an
unfamiliar workspace? RT-2 showed that knowledge acquired from web
data can help robots interpret instructions involving concepts absent
from their robot training data~\citep{rt2}. Even when the instruction
is clear, the scene can change during execution. If someone moves a
block as the arm reaches for it, the model must notice the change,
locate the block again and redirect the arm.

\setlength{\parskip}{4pt plus 1pt minus .5pt}
We use the term \emph{robot use} to describe an agentic model's ability
to control a robot through a shared interface, independently deciding
what to observe, how to act, and when to revise its plans.

We introduce \etamodel{}, a 27B agentic model built on a pretrained
vision-language model (VLM). To study how these capabilities emerge,
we train \etamodel{} on complete interactions through OpenETA. This
interface provides the same commands in simulation and on physical
robots, so we can change the cameras and controller while keeping
the learned policy fixed.

\Needspace{8\baselineskip}
We use Kimi K3.1 Pro to control robots through OpenETA in
LIBERO~\citep{libero}. We retain 2,083 successful trajectories
spanning 38 manipulation tasks,
from selecting an object by its location to placing several items in a
basket. We judge success at the end of each episode and keep the
intermediate interactions. A failed grasp inside a
successful episode is particularly informative: it shows the student
what the teacher observed before abandoning one approach and trying
another. Offline supervised fine-tuning (SFT) lets the student learn
from these sequences without first having to discover a successful
trajectory through its own rollouts.

To test what these episodes alone contribute, we fine-tune Qwen3.8-27B
Base directly on them. This variant skips the full model's initial stage
of training on real and simulated robot data. After two passes, LIBERO
success rises from 18.0\% to 85.5\%. Since the teacher demonstrated 38
of the 40 LIBERO tasks, this gain leaves open a central question: how
much of what the model learned is useful outside the collection setting?

We test transfer at two scales. First, we replace the simulated workspace
and task suite. In RoboCasa~\citep{robocasa}, both the pretrained model
and the directly fine-tuned variant use OpenETA to attempt the same 240
trials across 24 kitchen tasks. Fine-tuning on LIBERO raises success from
25.0\% to 50.4\% without any RoboCasa demonstrations. Second, we test the
displaced-block scenario on a physical Franka arm. We move the block
once the gripper starts descending and give the model no further
instructions. The simulation-only variant finds the block again and
places it in the tray in all five trials (\cref{sec:recovery}).

Rephrasing an instruction tests whether a robot can recognize the same
goal in different words. Changing the goal tests whether it can produce
a different course of action. LIBERO-Pro separates these cases for three
vision-language-action models: $\pi_0$~\citep{pi0}, $\pi_{0.5}$~\citep{pi05},
and OpenVLA~\citep{openvla}. Their reported success rates exceed 90\% on
rephrased instructions but fall to 0.0--0.8\% on task changes~\citep{pro}. Under our evaluation protocol,
\etamodel{} scores 83.5\% and 81.0\%, respectively
(\cref{fig:pro_comparison}).

One-shot imitation learning asks whether a robot can perform a demonstrated
task in a new setting~\citep{duan2017one}. We ask whether the robot can
also reuse the demonstrated technique for a different goal.
We observe this \emph{one-shot skill transfer} on a physical arm (\cref{sec:context}). After seeing the arm
write the digit 2 on a whiteboard once, \etamodel{} writes \textsc{ETA} without
a weight update. The demonstration shows how to bring the marker into
contact with the board, yet contains none of the requested letters.
To write the new text, the model must reuse the technique for handling
the marker while generating a different sequence of strokes.

\textbf{Our contributions are fourfold:}
\begin{itemize}[leftmargin=1.5em,itemsep=3pt,parsep=0pt,topsep=3pt,partopsep=0pt]
  \item \textbf{Offline training and execution time}~
  The teacher and student use the same OpenETA commands. We train the
  student on 2,083 recorded LIBERO trajectories without online student
  rollouts. On the \pairedN{} LIBERO-Pro trials solved by both Stage~1
  and \etamodel{}, agentic SFT reduces mean completion time from
  \stageOnePairedMean{} to \etaPairedMean{} minutes.

  \item \textbf{Transfer across simulators and to physical hardware}~
 With simulation-only robot post-training, the model more than doubles success on RoboCasa and recovers from target displacement in
  all five physical trials. The full system completes 29 of 30 Franka trials and demonstrates zero-shot transfer to Piper, a dual-arm
  embodiment unseen during training, by completing a long-horizon bimanual cooking task.

  \item \textbf{Generalization to changed goals}~
  We show that the relative performance of \etamodel{} and three VLA baselines
  reverses across two LIBERO-Pro tests. The baselines lead on instruction
  paraphrases, but \etamodel{} achieves 81.0\% on task changes compared with
  published rates of 0.0--0.8\%.

  \item \textbf{Emergent one-shot skill transfer}~
  We document two physical demonstrations of transfer without weight
  updates. \etamodel{} changes its grasp to reproduce a demonstrated flower
  arrangement and reuses a demonstrated writing technique to form new
  letters.
\end{itemize}

%% file: figures__overview.tex
\begin{figure}[!ht]
\centering
\begin{tikzpicture}[x=1cm,y=1cm,font=\chartfont,text=ink,inner sep=0pt]
\node[anchor=west,font=\sffamily\bfseries\fontsize{10.5}{12}\selectfont,text=deep]
  at (0,4.05){LIBERO-Pro success rate};
\foreach \y/\model/\rate/\bar in {
  3.31/{\etalabel}/82.0/mosiblue,
  2.05/{Kimi K3.1 Pro}/62.3/slate,
  .79/{$\pi_{0.5}$}/53.0/slate}{
  \node[anchor=west,font=\sffamily\fontsize{9.6}{11}\selectfont] at (0,\y){\model};
  \node[anchor=east,font=\sffamily\bfseries\fontsize{10.5}{12}\selectfont,text=\bar]
    at (7.18,\y){\rate\%};
  \fill[grid!65] (0,\y-.70) rectangle (7.18,\y-.35);
  \fill[\bar] (0,\y-.70) rectangle ({.0718*\rate},\y-.35);}
\draw[grid,line width=.65pt] (7.67,.09)--(7.67,4.24);
\node[anchor=west,font=\sffamily\bfseries\fontsize{10.5}{12}\selectfont,text=deep]
  at (8.15,4.05){\etalabel{} on a Franka arm};
\node[anchor=east,font=\sffamily\bfseries\fontsize{10.5}{12}\selectfont,text=mosiblue]
  at (15.92,4.05){29 of 30 trials completed};
\begin{scope}
  \clip (8.15,.09) rectangle (11.85,3.57);
  \node[anchor=north] at (9.62,3.57){\includegraphics[height=4.09cm]{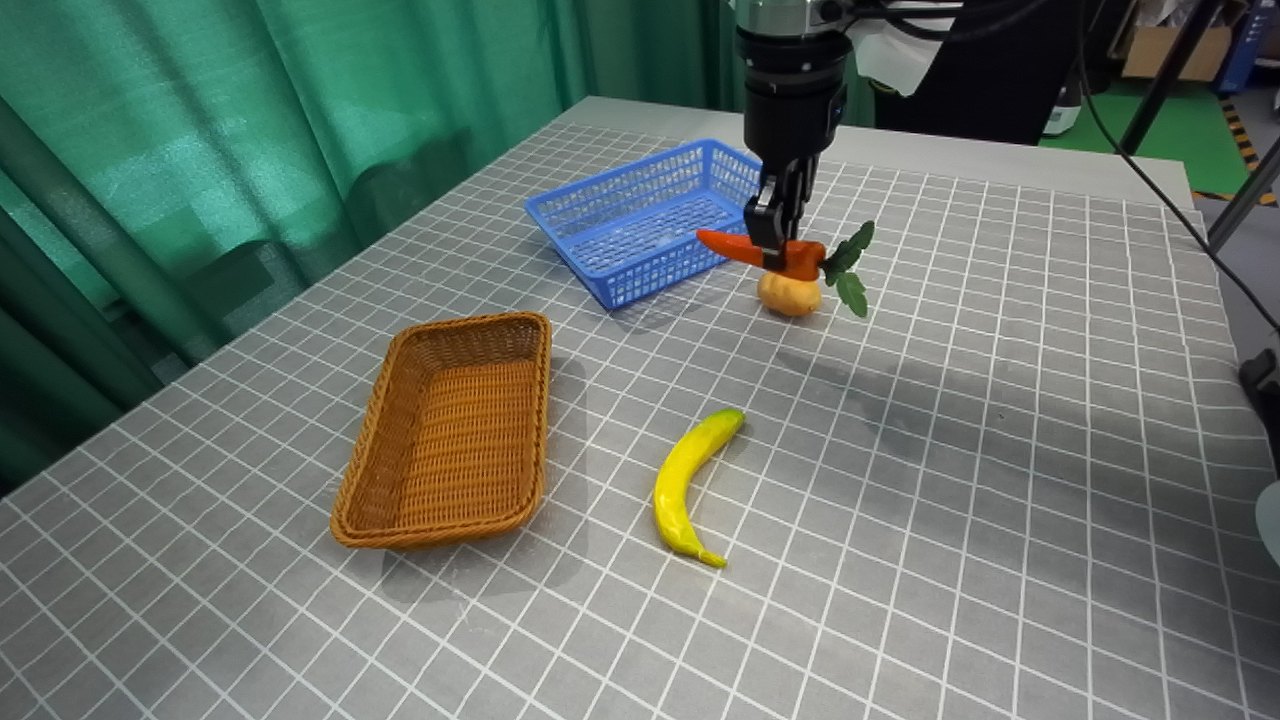}};
\end{scope}
\foreach \y/\task/\scoretext in {
  3.00/{Pick and place}/{20/20},
  1.83/{Sorting}/{4/5},
  .66/{Block moved mid-reach}/{5/5}}{
  \node[anchor=west] at (12.13,\y){\task};
  \node[anchor=east,font=\chartfont\bfseries,text=deep] at (15.92,\y)
    {\scoretext};}
\draw[grid] (12.13,2.42)--(15.92,2.42) (12.13,1.24)--(15.92,1.24);
\end{tikzpicture}
\caption{\etamodel{} and Kimi K3.1 Pro each ran 1,000 trials with different time
and action limits (\cref{tab:results}). The $\pi_{0.5}$ score comes from the
official LIBERO-Pro leaderboard~\citep{pro}.}
\label{fig:demo}
\end{figure}
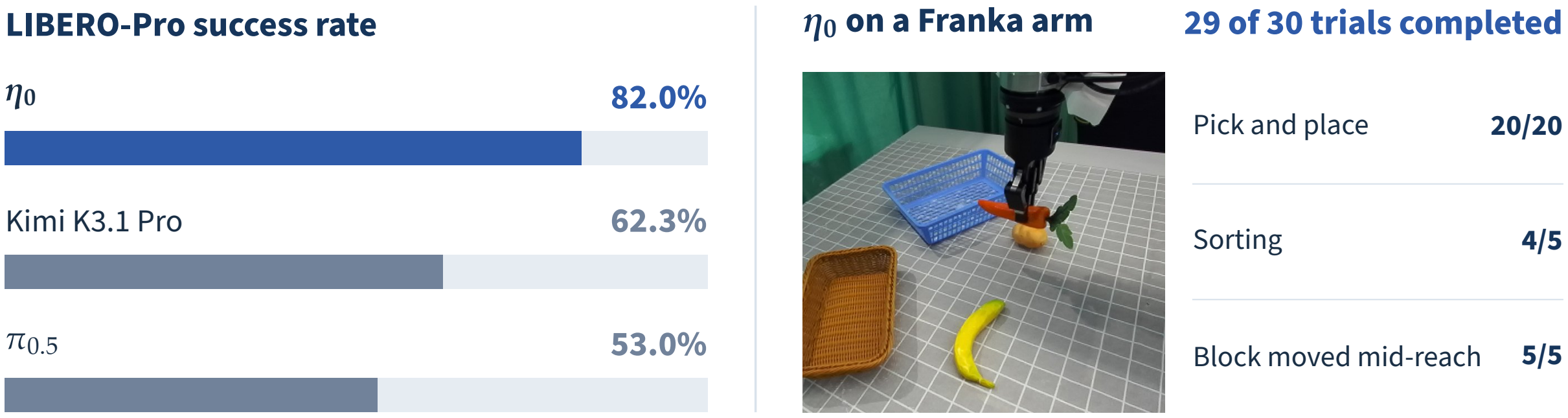

%% file: extended__system.tex
\section{The ETA System}\label{sec:harness}
\subsection{One model and a minimal execution harness}
In the ETA System, \etamodel{} chooses where to measure and how to move
the robot. OpenETA translates each request into a query on the current
camera view or a command for the robot controller. It returns the
measurement or the result of the motion to \etamodel{}
(\cref{fig:system_overview}).

\input{figures__system_overview}

In our main benchmarks, \etamodel{} denotes the trained
\texttt{ETA0-27B} model (System~1). We evaluate each checkpoint through
OpenETA, a stateless interface for perception and actuation. Replacing
\etamodel{} with Qwen Base leaves the available tools unchanged. When we move
from simulation to a Franka arm, we keep the model weights fixed and
connect OpenETA to the new cameras and controller.

The ETA System can extend this setup with two independent modules
(\cref{fig:system_overview}). When an instruction is ambiguous or the
robot needs guidance on which part of an object to grasp, a coordinator
(System~2) sends the model a short text suggestion. Before a motion
begins, a safety layer (System~0) can check inverse kinematics (IK)
and test the volume swept by the arm for collisions.
Appendices~\ref{sec:coord} and~\ref{app:coordination} evaluate both
modules against the default configuration of System~1 and OpenETA.

The teacher and student use the same OpenETA commands. During data
collection, the teacher chooses where to query depth in the simulated
scene. At evaluation time, the student chooses a pixel or region in
its own camera view and plans the next motion from the measurement
OpenETA returns.

\subsection{The OpenETA minimal harness}
A tool call refers to a particular observation. In LIBERO, OpenETA provides
an external view and a wrist view, each $512\times512$ pixels. The wrist
view shows the robot base axes at the measured tool center point, with
ticks spaced 10\,mm apart. The harness rejects stale observation identifiers:
a coordinate selected before a motion need not identify the same surface
after the wrist has moved.

\begin{table}[ht]
\centering\small
\caption{\textbf{OpenETA commands in simulation.} The simulator and Franka arm share the same interface. Relative moves in simulation start from the measured pose (Appendix~\ref{app:implementation}).}
\begin{tabularx}{\linewidth}{@{}lX@{}}
\toprule
Command & Effect \\
\midrule
\texttt{mark\_point} & Read depth at one pixel and return the surface position and offset from the tool.\\
\texttt{bbox} & Mark an image rectangle and summarize the 3D points with valid depth inside it.\\
\texttt{move\_to} & Apply a translation and a rotation relative to the measured pose.\\
\texttt{motion\_traj} & Follow a sequence of absolute end-effector targets at specified ticks.\\
\texttt{finish} & End the attempt. The benchmark checks whether the task succeeded.\\
\bottomrule
\end{tabularx}
\end{table}

\textbf{Visual queries.} The model selects a pixel or a rectangular
region in the image. For a pixel, OpenETA returns the corresponding
surface position. For a region, it summarizes the valid depth samples
inside the rectangle. The model then chooses a gripper pose. For
example, it can use the horizontal coordinates of a point on an object
while setting a higher approach height.

\textbf{Motion commands.} OpenETA applies a relative displacement $d$
in the robot base frame to the measured position $p_t$, giving a target
of $p_t+d$. If the arm falls short of a target, the next relative move
starts from the actual endpoint. An absolute trajectory specifies a
sequence of target poses at selected ticks.

The simulator interpolates between targets at 20\,Hz. Each segment
lasts one to 60 ticks and carries a single gripper command. By issuing
separate commands to close the gripper and lift the object, the model
can inspect the grasp before lifting. Appendix~\ref{app:implementation}
gives the rotation convention and interpolation rule.

\subsection{The model as a policy over commands}
We retain the architecture of Qwen3.8-27B Base. The model generates text
without a separate action head. A command can request information, move
the robot or end the episode. Let $g$ denote the instruction, $o_t$ the
current observation and $h_t$ the available interaction history. We write
one decision and its response as
\[
 c_t\sim p_\theta(\cdot\mid g,h_t,o_t),\qquad
 (r_t,o_{t+1})=\mathcal H(c_t,o_t; E_t),
\]
where $\mathcal H$ denotes OpenETA interacting with environment $E_t$.
The result $r_t$ is a measurement or an execution report. A visual query
returns information about the current image, while a motion produces a
new view that may reveal an unexpected change.

\subsection{A closed-loop reach on the Franka}
\input{figures__interface}

In the carrot trial, the first query identifies a point on the surface
at $z=-49$\,mm in the robot base frame. \etamodel{} keeps the horizontal
coordinates of that point and sets the approach height to 150\,mm.
After the move, OpenETA returns a fresh image and the measured
gripper height of 150.8\,mm.

Each visual query adds to the interaction history even when the arm
stays still. In our standard benchmark harness,
the model summarizes the goal, progress, poses and unresolved questions
in about 4,096 tokens upon reaching 200,000 tokens in a 262,144-token
window, then resumes with fresh images. In our multi-level deployment
harness (Appendices~\ref{sec:coord} and~\ref{app:coordination}), a
4-Block prefix-stable layout (\cref{fig:system_overview}) further aligns
stage compaction with \texttt{ETA0-27B}'s 128K training horizon: the static prompt
prefix stays KV-cached (Block~1), while older trajectory turns roll into
a compact stage summary ledger (Block~2) once the active verbatim tail
(Block~3) exceeds stride $K=24$, bounding peak prompts under 100K tokens
without prematurely truncating short or medium episodes. A retained note
about an object's earlier position can guide a search, but the current
observation determines whether the position is still useful.

%% file: figures__system_overview.tex
\begin{figure}[!ht]
\centering
\resizebox{\linewidth}{!}{%
\begin{tikzpicture}[
  x=1cm, y=1cm,
  font=\chartfont,
  text=ink,
  >=Stealth,
  mainbox/.style={rounded corners=4pt, line width=.9pt, inner sep=0pt},
  optbox/.style={rounded corners=3.5pt, line width=.85pt, densely dashed, inner sep=0pt},
  pill/.style={rounded corners=2pt, font=\sffamily\bfseries\fontsize{6.6}{7.6}\selectfont, inner xsep=3.0pt, inner ysep=1.3pt},
  tile/.style={rounded corners=2.2pt, font=\sffamily\fontsize{6.3}{7.3}\selectfont, align=center, inner xsep=2.0pt, inner ysep=1.8pt},
  lbl/.style={font=\sffamily\fontsize{7.0}{8.2}\selectfont, inner sep=1pt},
]

\draw[fill=paperblue, draw=mosiblue!32, rounded corners=7pt, line width=.85pt]
  (0.25, 1.52) rectangle (16.45, 6.26);

\node[anchor=east, inner sep=0pt] at (11.88, 5.60)
  {\includegraphics[height=0.84cm]{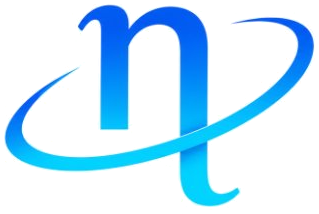}};
\node[anchor=west, font=\sffamily\bfseries\fontsize{11.2}{12.6}\selectfont, text=deep]
  at (12.04, 5.76) {ETA System};
\node[anchor=west, font=\sffamily\fontsize{7.0}{8.2}\selectfont, text=muted]
  at (12.06, 5.37) {Multi-level embodied runtime};

\draw[optbox, draw=tealink, fill=white!92!tealink] (0.45, 5.06) rectangle (8.75, 6.06);
\node[pill, fill=tealink, text=white, anchor=west] at (0.60, 5.80) {System 2};
\node[anchor=west, font=\sffamily\bfseries\fontsize{8.1}{9.4}\selectfont, text=deep] at (2.14, 5.80) {Upper Coordinator};

\node[anchor=center, inner sep=0pt] at (5.72, 5.80)
  {\includegraphics[height=0.33cm]{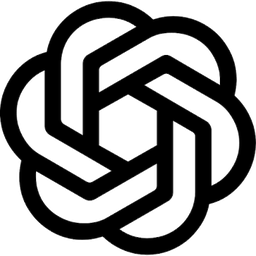}};

\begin{scope}[shift={(6.22, 5.80)}]
  \draw[fill=deep, draw=deep, rounded corners=2pt, line width=.4pt] (-0.165, -0.165) rectangle (0.165, 0.165);
  \node[font=\sffamily\bfseries\fontsize{6.0}{6.0}\selectfont, text=white, inner sep=0pt] at (-0.02, -0.01) {K};
  \fill[mosiblue!45!white] (0.09, 0.09) circle (0.030);
\end{scope}

\node[lbl, anchor=east, text=tealink] at (8.60, 5.80) {\emph{optional / gated}};

\node[tile, fill=white, draw=tealink!55, text=deep, minimum width=1.84cm, anchor=west]
  (t1) at (0.60, 5.33) {Ambiguity};
\node[tile, fill=white, draw=tealink!55, text=deep, minimum width=2.50cm, anchor=west]
  (t2) at (2.58, 5.33) {Part Affordance};
\draw[->, tealink!85, line width=.8pt] (5.20, 5.33) -- (5.68, 5.33);
\node[tile, fill=tealink!14, draw=tealink!65, text=tealink, font=\sffamily\bfseries\fontsize{6.4}{7.4}\selectfont, minimum width=2.76cm, anchor=east]
  at (8.60, 5.33) {Distilled Text Only};

\draw[mainbox, draw=mosiblue, fill=mosiblue] (0.45, 1.72) rectangle (7.30, 4.18);
\node[pill, fill=white, text=mosiblue, anchor=west] at (0.60, 3.91) {System 1};

\begin{scope}[shift={(2.44, 3.91)}, scale=0.92]
  \draw[white, line width=.65pt, rounded corners=1.2pt] (-0.12, -0.12) rectangle (0.12, 0.12);
  \fill[white] (0, 0) circle (0.045);
  \foreach \p in {-0.06, 0.06} {
    \draw[white, line width=.5pt] (\p, 0.12) -- (\p, 0.19);
    \draw[white, line width=.5pt] (\p, -0.12) -- (\p, -0.19);
    \draw[white, line width=.5pt] (0.12, \p) -- (0.19, \p);
    \draw[white, line width=.5pt] (-0.12, \p) -- (-0.19, \p);
  }
\end{scope}

\node[anchor=west, font=\sffamily\bfseries\fontsize{8.2}{9.4}\selectfont, text=white] at (2.74, 3.91) {\etalabel{} model};
\node[lbl, anchor=west, text=paperblue] at (0.60, 3.53) {Interpret goal \& choose a command};

\draw[rounded corners=3pt, fill=white!96!paperblue, draw=mosiblue!35, line width=.5pt]
  (0.57, 1.84) rectangle (7.18, 3.24);
\node[anchor=west, font=\sffamily\bfseries\fontsize{6.6}{7.6}\selectfont, text=deep]
  at (0.69, 3.04) {4-Block context};
\node[anchor=east, font=\sffamily\fontsize{6.4}{7.4}\selectfont, text=muted]
  at (7.06, 3.04) {KV-stable \textbar\ adaptive $K$};

\node[tile, fill=deep, text=white, font=\sffamily\fontsize{6.0}{7.0}\selectfont, minimum width=1.42cm, minimum height=0.66cm, anchor=south west]
  (b1) at (0.66, 1.96) {\textbf{B1} Prefix\\{\fontsize{5.4}{6.4}\selectfont KV-cached}};
\node[tile, fill=lavender, text=white, font=\sffamily\fontsize{6.0}{7.0}\selectfont, minimum width=1.46cm, minimum height=0.66cm, anchor=south west]
  (b2) at (2.17, 1.96) {\textbf{B2} Ledger\\{\fontsize{5.4}{6.4}\selectfont Summary}};
\node[tile, fill=mosiblue!82, text=white, font=\sffamily\fontsize{6.0}{7.0}\selectfont, minimum width=1.78cm, minimum height=0.66cm, anchor=south west]
  (b3) at (3.72, 1.96) {\textbf{B3} Active Tail\\{\fontsize{5.4}{6.4}\selectfont $\le K$ turns}};
\node[tile, fill=ochre, text=white, font=\sffamily\fontsize{6.0}{7.0}\selectfont, minimum width=1.48cm, minimum height=0.66cm, anchor=south west]
  (b4) at (5.59, 1.96) {\textbf{B4} Live\\{\fontsize{5.4}{6.4}\selectfont Obs / Check}};

\draw[->, lavender, line width=.75pt] (4.24, 2.65) to[out=135, in=45] (3.24, 2.65);

\draw[->, line width=1.1pt, mosiblue] (7.30, 3.34) -- node[above=2pt, font=\chartfont\bfseries, text=mosiblue]{JSON} (8.55, 3.34);
\draw[<-, line width=1.1pt, tealink]  (7.30, 2.56) -- node[below=2pt, font=\chartfont\bfseries, text=tealink]{Result} (8.55, 2.56);

\draw[mainbox, draw=tealink, fill=tealink] (8.55, 1.72) rectangle (12.02, 4.18);

\begin{scope}[shift={(8.82, 3.91)}, scale=0.90]
  \draw[white, line width=.65pt] (0,0) circle (0.11);
  \fill[tealink] (0,0) circle (0.045);
  \draw[white, line width=.55pt] (0,0) circle (0.045);
  \foreach \a in {0,45,90,135,180,225,270,315} {
    \draw[white, line width=.75pt] (\a:0.11) -- (\a:0.175);
  }
\end{scope}

\node[anchor=west, font=\sffamily\bfseries\fontsize{8.0}{9.2}\selectfont, text=white] at (9.08, 3.91) {OpenETA harness};
\node[lbl, anchor=west, text=paperblue] at (8.70, 3.53) {Minimal core interface};

\draw[rounded corners=2.8pt, fill=white!96!paperblue, draw=tealink!35, line width=.5pt]
  (8.67, 1.84) rectangle (11.90, 3.24);
\node[anchor=north west, font=\sffamily\bfseries\fontsize{6.6}{7.6}\selectfont, text=deep]
  at (8.78, 3.16) {Tool Interface};
\node[tile, fill=tealink!12, draw=tealink!40, text=deep, font=\ttfamily\fontsize{6.3}{7.3}\selectfont, minimum width=2.98cm, anchor=center]
  at (10.285, 2.61) {mark\_point $\cdot$ bbox};
\node[tile, fill=mosiblue!12, draw=mosiblue!40, text=deep, font=\ttfamily\fontsize{6.3}{7.3}\selectfont, minimum width=2.98cm, anchor=center]
  at (10.285, 2.13) {move\_to $\cdot$ motion\_traj};

\draw[optbox, draw=ochre, fill=ochre!9] (13.02, 1.72) rectangle (16.25, 4.18);
\node[pill, fill=ochre, text=white, anchor=west] at (13.14, 3.91) {System 0};

\begin{scope}[shift={(14.84, 3.91)}, scale=0.86]
  \draw[ochre, fill=white, line width=.7pt, rounded corners=.5pt]
    (0, 0.16) -- (0.14, 0.10) -- (0.12, -0.05) -- (0, -0.17) -- (-0.12, -0.05) -- (-0.14, 0.10) -- cycle;
  \draw[ochre, line width=.75pt] (-0.06, 0.00) -- (-0.01, -0.05) -- (0.07, 0.05);
\end{scope}

\node[anchor=east, font=\sffamily\fontsize{6.0}{7.0}\selectfont, text=ochre] at (16.14, 3.91) {\emph{optional}};
\node[lbl, anchor=west, text=deep] at (13.14, 3.53) {\textbf{Safety layer}};

\node[tile, fill=white, draw=ochre!55, text=deep, font=\sffamily\fontsize{5.9}{6.9}\selectfont, minimum width=2.94cm, minimum height=0.52cm, anchor=center]
  at (14.635, 2.86) {IK \& Collision Check};
\node[tile, fill=white, draw=ochre!55, text=ochre, font=\sffamily\fontsize{5.9}{6.9}\selectfont, minimum width=2.94cm, minimum height=0.52cm, anchor=center]
  at (14.635, 2.18) {Repair / Bounded Retry};

\draw[->, densely dashed, line width=.85pt, ochre] (12.02, 3.22) -- node[above=1.5pt, font=\sffamily\fontsize{6.1}{7.1}\selectfont, text=ochre]{check} (13.02, 3.22);
\draw[<-, densely dashed, line width=.85pt, ochre] (12.02, 2.52) -- node[below=1.5pt, font=\sffamily\fontsize{6.1}{7.1}\selectfont, text=ochre]{ok / fix} (13.02, 2.52);

\draw[->, densely dashed, line width=.95pt, tealink] (3.88, 5.06) -- node[right=3pt, lbl, text=tealink]{gated directive} (3.88, 4.18);

\draw[mainbox, draw=slate!55, fill=white] (0.45, 0.00) rectangle (7.30, 0.94);
\node[anchor=center, font=\chartfont\bfseries, text=deep] at (3.88, 0.63) {Task instruction};
\node[lbl, anchor=center, text=muted] at (3.88, 0.27) {Object, destination and constraints};

\draw[->, line width=1.0pt, mosiblue] (3.88, 0.94) -- node[right=3pt, lbl, text=muted]{direct (default)} (3.88, 1.72);
\draw[->, densely dashed, line width=.8pt, tealink] (0.45, 0.47) -- (0.00, 0.47) -- (0.00, 5.56) -- (0.45, 5.56);

\draw[mainbox, draw=slate!55, fill=white] (8.55, 0.00) rectangle (16.25, 0.94);
\node[anchor=center, font=\chartfont\bfseries, text=deep] at (12.40, 0.63) {Physical or simulated environment};
\node[lbl, anchor=center, text=muted] at (12.40, 0.27) {Franka, LIBERO or RoboCasa};

\draw[<-, line width=1.05pt, tealink] (9.55, 1.72) -- node[left=2pt, font=\chartfont\bfseries, text=tealink]{Sensors} (9.55, 0.94);
\draw[->, line width=1.05pt, tealink] (11.10, 1.72) -- node[right=2pt, font=\chartfont\bfseries, text=tealink]{Motion} (11.10, 0.94);
\draw[->, densely dashed, line width=.95pt, ochre] (14.64, 1.72) -- node[right=2pt, font=\sffamily\fontsize{6.6}{7.6}\selectfont, text=ochre]{gated motion} (14.64, 0.94);

\end{tikzpicture}}
\caption{\textbf{The ETA System architecture.} The complete \textbf{ETA System} (light-blue container) integrates our trained \etamodel{} model (System~1, with 4-Block prefix-stable context \textbf{B1}--\textbf{B4}), the minimal core \textbf{OpenETA harness} (JSON tool interface for perception and actuation), and two optional dashed tiers: \textbf{System~2} (gated upper VLM coordinator supplying distilled language for ambiguous goals or hard part affordances) and \textbf{System~0} (independent pre-execution safety layer checking inverse kinematics and swept-volume collisions before actuation). Core benchmark evaluations run the lean \etamodel{} + OpenETA minimal harness loop directly, while Appendices~\ref{sec:coord} and~\ref{app:coordination} analyze when System~2 and System~0 improve accuracy or safety.}
\label{fig:system_overview}
\end{figure}

%% file: figures__interface.tex
\begin{figure}[ht]
\centering
\begin{tikzpicture}[font=\chartfont,text=ink,inner sep=0pt]
\node[anchor=south west] at (0,0) {\includegraphics[width=3.6cm,trim=280 0 280 0,clip]{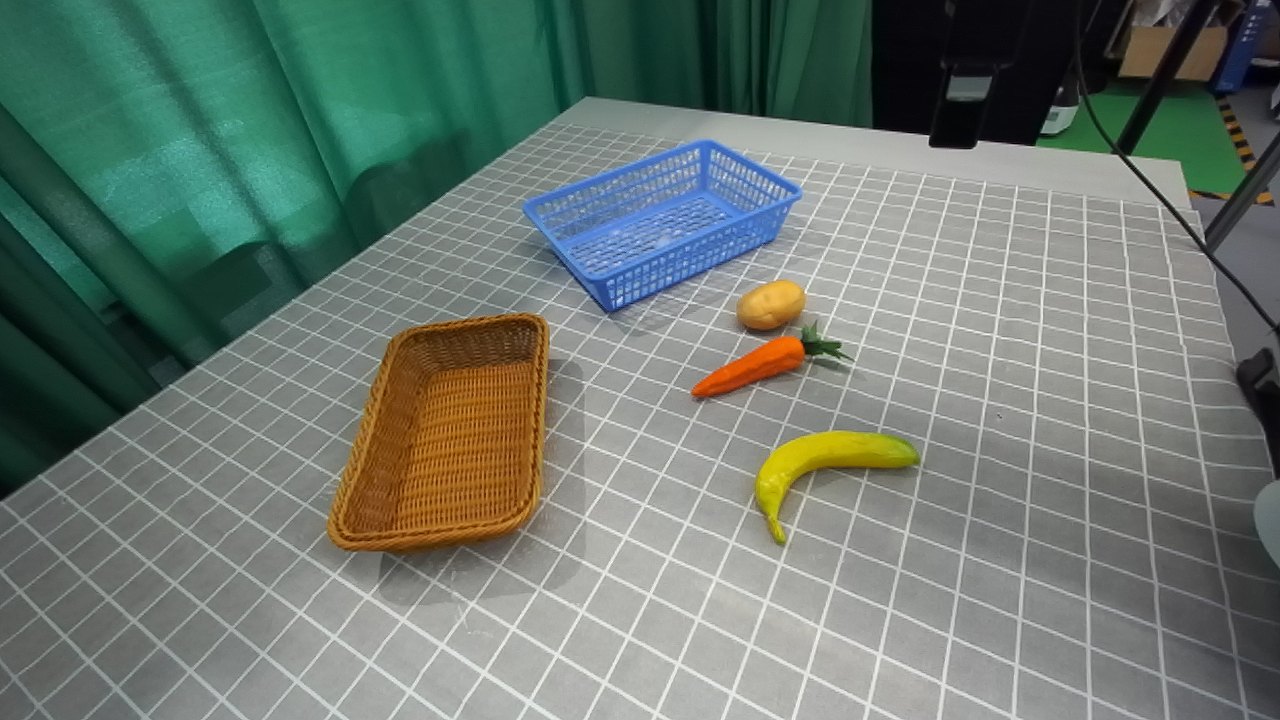}};
\node[anchor=west] at (0,3.95){\panel{a}\enspace\panelname{Locate the carrot}};
\node[anchor=south west] at (12.3,0) {\includegraphics[width=3.6cm,trim=280 0 280 0,clip]{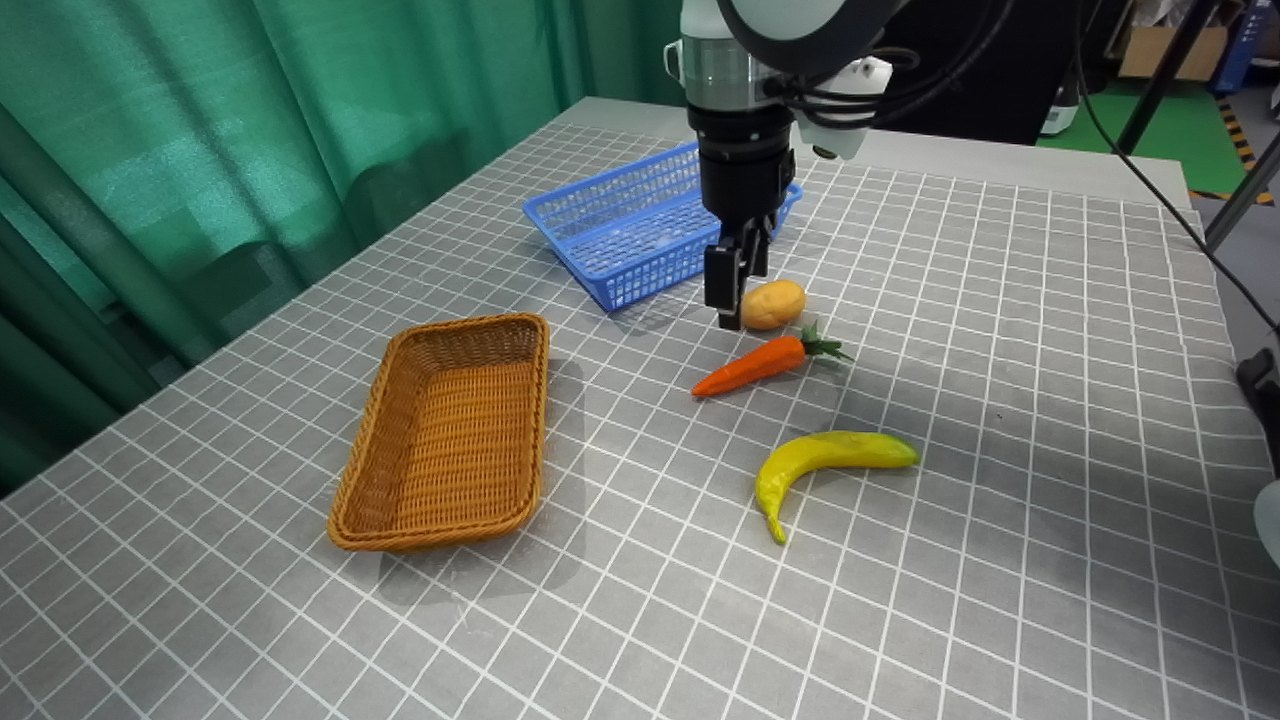}};
\node[anchor=west] at (12.3,3.95){\panel{c}\enspace\panelname{Check the gripper pose}};
\begin{scope}[shift={(-1.4,3.6)},x=.005cm,y=-.005cm]
\draw[white,thick,densely dashed] (686,323) rectangle (850,402);
\draw[yellow!85!white,thick] (688,343) rectangle (800,399);
\filldraw[black,fill=white,line width=.5pt] (741,366) circle[radius=1.55pt];
\end{scope}
\node[anchor=west] at (4,3.95){\panel{b}\enspace\panelname{\etamodel{} command}};
\node[anchor=west] at (8.15,3.95){\panelname{OpenETA response}};
\fill[paperblue] (3.88,0) rectangle (12.02,1.16);
\foreach \y/\num/\act/\arg/\res/\detail/\col in {
3.02/01/{Query one pixel}/{Pixel $(328,260)$}/{Surface point}/{$(503,-60,-49)$\,mm}/tealink,
1.82/02/{Query two boxes}/{Same camera frame}/{Depth statistics}/{One set per region}/tealink,
.6/03/{Move above target}/{$(503,-60,150)$\,mm}/{New camera frame}/{Measured $z=150.8$\,mm}/mosiblue}{
\draw[grid] (3.88,\y+.57)--(12.02,\y+.57);
\node[anchor=west,text=\col,font=\chartfont\bfseries] at (4.03,\y+.18){\num};
\node[anchor=west,font=\chartfont\bfseries] at (4.6,\y+.18){\act};
\node[anchor=west,text=muted] at (4.6,\y-.2){\arg};
\draw[-{Stealth[length=4pt]},\col,line width=.7pt] (7.51,\y)--(7.95,\y);
\node[anchor=west,font=\chartfont\bfseries] at (8.15,\y+.18){\res};
\node[anchor=west,text=muted] at (8.15,\y-.2){\detail};}
\end{tikzpicture}
\caption{\textbf{Two queries and a move on the Franka arm.} The dot and boxes mark the two queries. The arm reaches a height of 150.8\,mm for a commanded height of 150\,mm.}
\label{fig:interface}
\end{figure}
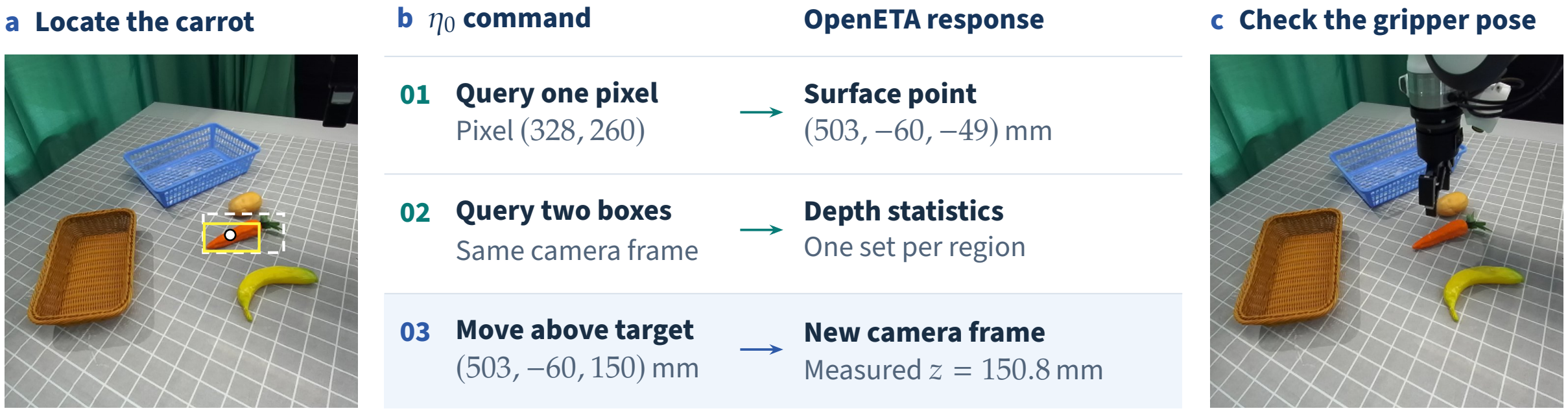

%% file: extended__training.tex
\section{Training \etamodel}\label{sec:sft}
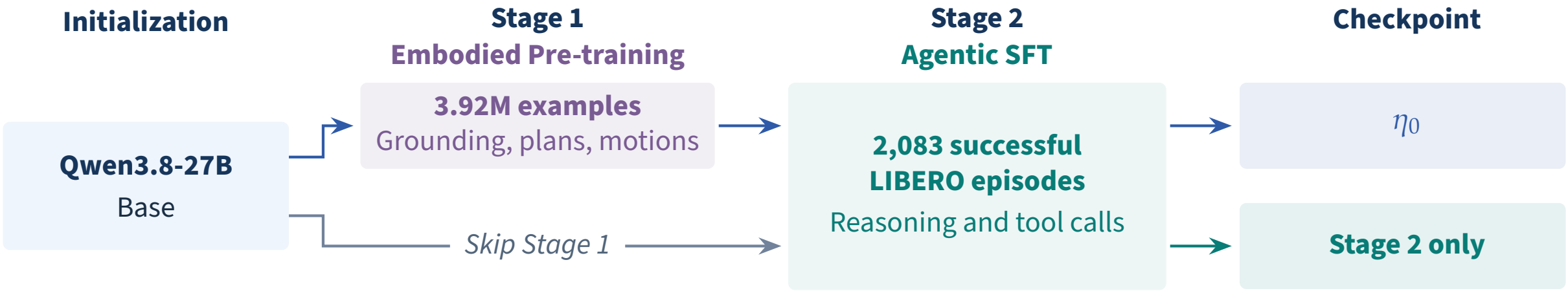
\begin{figure}[!ht]
\centering
\begin{tikzpicture}[font=\chartfont,inner sep=0pt,>=Stealth,text=ink]
\foreach \x/\title in {1.46/Initialization,5.46/{Stage 1},9.95/{Stage 2},14.34/Checkpoint}{
  \node[font=\chartfont\bfseries,text=deep] at (\x,3.09){\title};}
\node[text=lavender,font=\chartfont\bfseries] at (5.46,2.72){Embodied Pre-training};
\node[text=tealink,font=\chartfont\bfseries] at (9.95,2.72){Agentic SFT};
\fill[paperblue,rounded corners=2pt] (0,.74) rectangle (2.92,2.05);
\node[align=center] at (1.46,1.395){\panelname{Qwen3.8-27B}\\[2pt]Base};
\fill[lavender!10,rounded corners=2pt] (3.65,1.57) rectangle (7.27,2.45);
\node[align=center,text=lavender] at (5.46,2.01){\textbf{3.92M examples}\\Grounding, plans, motions};
\node[font=\chartfont\itshape,text=muted,fill=white,inner xsep=4pt] (skip) at (5.46,.78){Skip Stage 1};
\fill[tealink!7,rounded corners=2pt] (8.02,.33) rectangle (11.88,2.45);
\node[align=center,text=tealink] at (9.95,1.39){\textbf{2,083 successful}\\\textbf{LIBERO episodes}\\[2pt]Reasoning and tool calls};
\foreach \y/\name/\c in {2.01/\etamodel/mosiblue,.78/{Stage 2 only}/tealink}{
  \fill[\c!10,rounded corners=2pt] (12.63,\y-.44) rectangle (15.96,\y+.44);
  \node[text=\c,font=\chartfont\bfseries] at (14.34,\y){\name};
  \draw[->,\c,thick] (11.92,\y)--(12.55,\y);}
\draw[->,mosiblue,thick] (2.92,1.69)--(3.27,1.69)|-(3.58,2.01);
\draw[->,mosiblue,thick] (7.31,2.01)--(7.95,2.01);
\draw[slate,thick] (2.92,1.09)--(3.27,1.09)|-(skip.west);
\draw[->,slate,thick] (skip.east)--(7.95,.78);
\end{tikzpicture}
\caption{\textbf{Agentic SFT with and without embodied pre-training.} Both runs use the same teacher
trajectories, sampling order and optimizer settings. Only the starting weights differ.}
\label{fig:routes}
\end{figure}

We train Qwen3.8-27B Base for robot use in two stages (\cref{fig:routes}).
In \emph{Stage~1}, the model learns to locate objects, plan subtasks
and predict robot motions from diverse real and simulated data.
In \emph{Stage~2}, it learns when to request a measurement, move the
arm or retry a grasp as it interacts through OpenETA. Both stages
use supervised next-token prediction.

\subsection{Stage 1. Embodied Pre-training}
We adapt the VLM to robotics through supervised continued pre-training.
Our 3.92 million examples from 17 sources combine VLA datasets, 2D
grounding data and simulated interactions. From 13 robot demonstration
datasets we derive task plans at two levels of detail and sparse
end-effector waypoints. Each waypoint records time, pose and gripper
state. We mask missing components in the loss.

On AgiBot PhysicalReasoning, the model predicts native 44-dimensional
commands from the head camera view and robot state. Since sequence
lengths vary, we balance the five pools by input tokens (\cref{tab:mix}).

\begin{table}[!ht]
\centering\tabfont
\setlength{\tabcolsep}{4pt}
\newcommand{\sharebar}[1]{\makebox[1.7cm][l]{\rlap{\color{grid}\rule[.18em]{1.5cm}{3.7pt}}\color{mosiblue}\rule[.18em]{\dimexpr1.5cm*#1/30\relax}{3.7pt}}#1\%}
\caption{\textbf{Embodied pre-training data.} The first two pools contain 0.67\% of examples before sampling. We allocate them 60\% of the input-token budget.}
\label{tab:mix}
\begin{tabularx}{\linewidth}{@{}lrrX@{}}
\toprule
Pool & Examples & Token budget & Supervision \\
\midrule
Native robot commands & 18,738 & \sharebar{30} & AgiBot command sequences (44 dimensions) \\
Simulated interactions & 7,476 & \sharebar{30} & Full episodes and shorter action windows \\
End-effector waypoints & 1,230,440 & \sharebar{25} & Timed poses and gripper states \\
Planning & 1,312,668 & \sharebar{10} & Coarse and fine sequences of subtasks \\
2D grounding & 1,355,047 & \sharebar{5} & Image points, boxes and paths \\
\bottomrule
\end{tabularx}
\par\medskip
\begin{minipage}{\linewidth}
\smalltab\color{muted}
\textbf{Data sources.} Single-arm and bimanual recordings include
BridgeData V2~\citep{bridgedata}, DROID~\citep{droid},
ABC-130K~\citep{abc130k}, RoboCOIN~\citep{robocoin},
MolmoAct2 Bimanual YAM~\citep{molmoact2}, RoboMIND~\citep{robomind},
RoboMIND 2.0~\citep{robomind2} and Galaxea Open-World~\citep{galaxea}.
Simulated data include the 2026 BEHAVIOR-1K Challenge~\citep{behavior1k},
LIBERO~\citep{libero}, LIBERO-Pro~\citep{pro}, RLBench~\citep{rlbench}
and VLABench~\citep{vlabench}.
\end{minipage}
\end{table}

\pagebreak[3]
\subsection{Stage 2. Agentic Supervised Fine-tuning (SFT)}
Stage~2 uses 2,083 successful LIBERO episodes. We retain the full
chain of thought (CoT) and JSON command that Kimi K3.1 Pro generated
at each valid turn while controlling the robot through OpenETA.
After a missed grasp, for example, the trace includes the image of
the empty gripper and the teacher's reasoning about where to grasp next.

\begin{figure}[!ht]
\centering
\begin{tikzpicture}[font=\chartfont,text=ink,inner sep=0pt]
\foreach \x/\name in {0/Suite,3.36/Tasks,5.46/Episodes,7.95/Teacher turns,10.80/Mean turns per episode}{
  \node[anchor=west,font=\chartfont\bfseries,text=deep] at (\x,3.22){\name};}
\draw[grid] (0,2.93)--(15.98,2.93);
\foreach \y/\suite/\count/\episodes/\turns/\avg/\col in {
  2.52/Spatial/10/543/{12,574}/23.2/mosiblue,
  1.81/Object/10/541/{10,369}/19.2/mosiblue,
  1.10/Goal/10/550/{15,429}/28.1/mosiblue,
  .39/10/8/449/{16,704}/37.2/tealink}{
  \node[anchor=west] at (0,\y){LIBERO-\suite};
  \node[anchor=east] at (4.13,\y){\count/10};
  \node[anchor=east] at (6.62,\y){\episodes};
  \node[anchor=east] at (9.81,\y){\turns};
  \fill[grid!60] (10.8,\y-.105) rectangle (14.90,\y+.105);
  \fill[\col] (10.8,\y-.105) rectangle ({10.8+4.1*\avg/40},\y+.105);
  \node[anchor=east,font=\chartfont\bfseries,text=\col] at (15.92,\y){\avg};}
\draw[grid] (0,0)--(15.98,0);
\end{tikzpicture}
\caption{\textbf{Trajectories for agentic SFT.} LIBERO-10 contributes 22\% of episodes and 30\% of teacher turns.}
\label{fig:teacherdata}
\end{figure}

The teacher succeeded on 38 of 40 LIBERO tasks (\cref{fig:teacherdata}).
The other two specify left and right without a viewpoint (\cref{sec:perturbations}).

To fit the context window, we split long episodes between observations.
The 2,279 fragments contain 55,076 teacher turns. We train on both
CoT and JSON command tokens, using observations and tool results as
context. With two fragments per update, two passes take 2,279 updates.

To isolate the effect of embodied pre-training, we repeat Stage~2
from Qwen Base instead of the Stage~1 checkpoint (\cref{fig:routes}).
We call this variant \emph{Stage~2 only}.

\Needspace{6\baselineskip}
\subsection{What each training stage contributes}
Adding agentic SFT to the Stage~1 checkpoint raised LIBERO-Pro success from
64.3\% to \proRate{} and more than halved mean completion time on the
\pairedN{} trials both models solved, from \stageOnePairedMean{} to
\etaPairedMean{} minutes (\cref{tab:cost}).

With agentic SFT held fixed, embodied pre-training added 21 successes on the
same 1,000 starts. \etamodel{} solved 75 trials that the Stage~2--only model
missed, while the reverse held for 54. On the 745 trials both solved,
mean completion times differed by less than a second (388.4 seconds for
\etamodel{} and 389.3 for Stage~2 only).

The gains from LIBERO demonstrations carried over to RoboCasa.
Training Qwen Base directly on these demonstrations doubled its success
rate from 25.0\% to 50.4\%. Starting from Stage~1 yielded seven more
successes in 240 trials, bringing the rate to 53.3\% (\cref{sec:contrasts}).

On the Franka arm, the two models reached the same outcome by different
paths. Both placed the displaced block in the tray in all five trials
without further fine-tuning. For the first sideways move toward the block,
\etamodel{} commanded a height of at least 100\,mm in all five trials, compared
with two for the Stage~2--only model (\cref{sec:recovery}).

%% file: extended__simulation.tex
\section{Simulation Experiments}\label{sec:simulation}

\subsection{Experimental setup}
We evaluate all Qwen checkpoints across three simulation benchmarks with fixed initial states:
LIBERO (40 standard tasks, 10 starts per task; 400 trials),
LIBERO-Pro (200 perturbed task variants, 5 starts per variant; 1,000 trials), and
RoboCasa (the 24 kitchen tasks evaluated in Cosmos Policy~\citep{cosmospolicy}, 10 starts per task; 240 trials).
These three benchmarks move progressively further from the Stage~2 training distribution.
Stage~2 covers 38 of the 40 standard LIBERO tasks, so LIBERO primarily tests in-distribution execution.
LIBERO-Pro varies object positions, identities, instructions, goals, and layouts; Stage~1 includes 617 LIBERO-Pro records, while \emph{Stage~2 only} skips Stage~1 and therefore sees none of them.
RoboCasa introduces a separate kitchen simulator and set of tasks with no Stage~2 training episodes, testing cross-simulator transfer.

All Qwen checkpoints run through OpenETA with a one-hour wall-clock budget per trial, which includes model inference, simulator execution, and API waits while excluding GPU queue time.
An episode terminates when the policy issues \texttt{finish} or reaches the time limit, and the benchmark grades task completion automatically.
Unless noted otherwise, we report success rates (\%) across valid starts, which exclude the few trials lost to infrastructure errors (\cref{tab:results}).
Appendix~\ref{app:implementation} lists the serving parameters.
For PEAR~\citep{pear}, we report the higher of its scores with its native harness and with OpenETA.
The VLA and world action model results come from the official leaderboard and published papers (\cref{fig:pro_comparison}).

\Needspace{12\baselineskip}
\subsection{Main results}
\input{tables__results}

Across all three benchmarks and both long-horizon subsets, \etamodel{} achieves the highest success rate of any evaluated model (\cref{tab:results}): 88.5\% on LIBERO, \proRate{} on LIBERO-Pro, and 53.3\% on RoboCasa.
On the long-horizon subsets, it reaches \tenRate{} on LIBERO-10 and \proTenRate{} on LIBERO-Pro-10.
Both stages improve clearly over Qwen Base, and sequential two-stage training outperforms either stage alone on all three benchmarks.

The 27B student also outperforms its Stage~2 teacher, Kimi K3.1 Pro, on all three benchmarks (88.5\% vs.\ 64.0\% on LIBERO, \proRate{} vs.\ 62.3\% on LIBERO-Pro, and 53.3\% vs.\ 28.5\% on RoboCasa).
The two systems use different evaluation budgets (\cref{tab:results}).
Kimi is limited to 12 hours and 40 motions per trial.
\etamodel{} has a one-hour limit and can exceed 40 motions, averaging 40.47 across all 1,000 LIBERO-Pro trials (Appendix~\ref{app:implementation}).

\subsection{Cross-environment transfer and training ablations}\label{sec:contrasts}
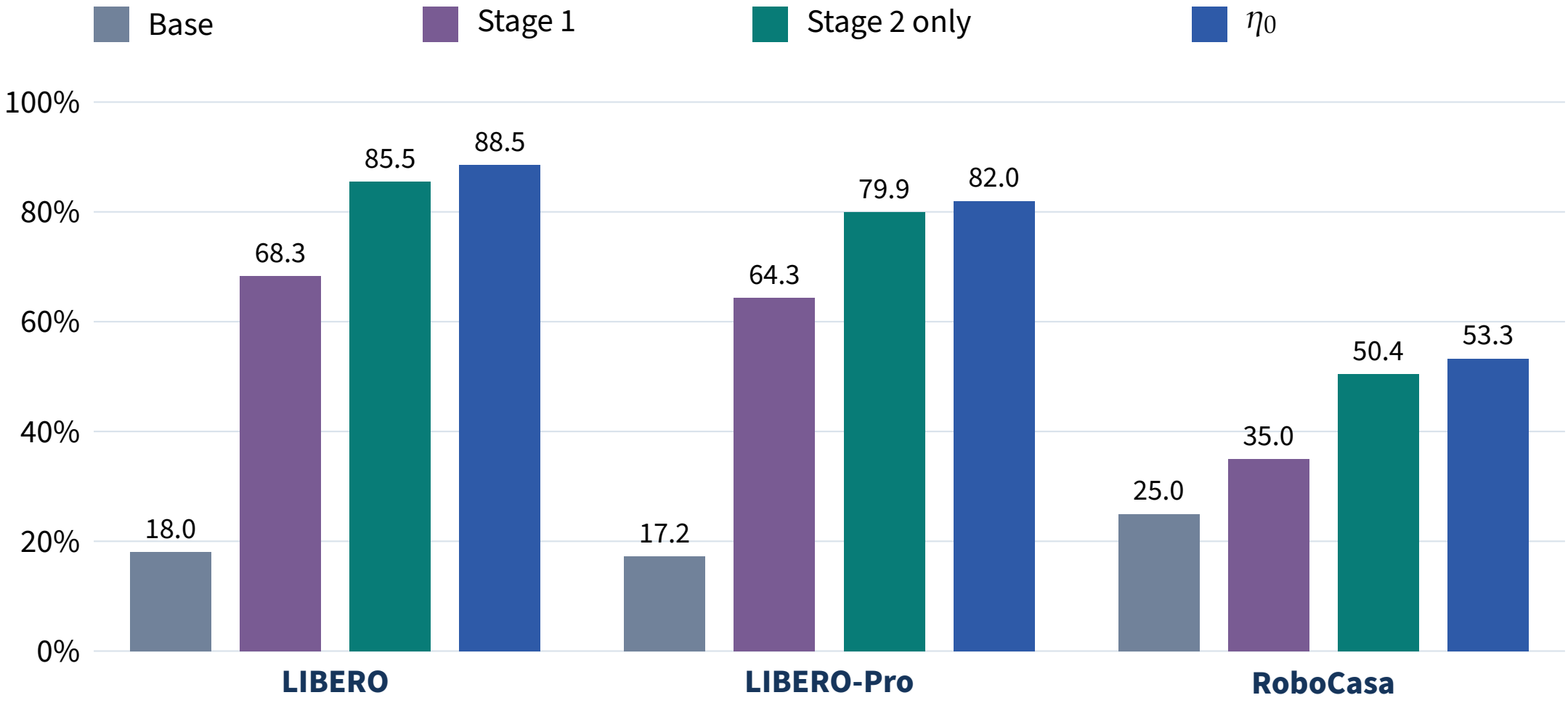
\begin{figure}[!ht]
\centering
\begin{tikzpicture}[font=\chartfont]
\foreach \v in {0,20,40,60,80,100}{\draw[grid] (0,0.05*\v)--(13.4,0.05*\v);\node[left] at (0,0.05*\v){\v\%};}
\foreach \x/\suite/\a/\b/\c/\d in {2.2/LIBERO/18.0/68.3/85.5/88.5,6.7/LIBERO-Pro/17.2/64.3/79.9/82.0,11.2/RoboCasa/25.0/35.0/50.4/53.3}{
\node[below] at (\x,-.05){\panelname{\suite}};
\foreach \offset/\val/\col in {-1.5/\a/slate,-.5/\b/lavender,.5/\c/tealink,1.5/\d/mosiblue}{
\fill[\col] (\x+\offset-.37,0) rectangle (\x+\offset+.37,.05*\val);
\node[above,font=\tickfont] at (\x+\offset,.05*\val){\val};}}
\foreach \x/\name/\col in {0/Base/slate,3/Stage 1/lavender,6/Stage 2 only/tealink,10/\etamodel/mosiblue}{\fill[\col] (\x,5.55) rectangle ++(.32,.32);\node[right] at (\x+.37,5.71){\name};}
\end{tikzpicture}
\caption{\textbf{Success by training path.} Comparing the two rightmost bars within each group shows the effect of adding embodied pre-training before agentic SFT.}
\label{fig:training_path}
\end{figure}

\emph{Stage~2 only} applies agentic SFT on LIBERO teacher trajectories directly to Qwen Base, without embodied pre-training or any RoboCasa data.
It doubles success on RoboCasa from 25.0\% to 50.4\% and raises LIBERO from 18.0\% to 85.5\% and LIBERO-Pro from 17.2\% to 79.9\% (\cref{fig:training_path}).
Starting from Stage~1, the same agentic SFT stage raises RoboCasa success from 35.0\% to 53.3\%, a gain of 18.3 percentage points compared with 25.4 from Qwen Base.
The benefit of closed-loop supervision from a single manipulation benchmark thus extends to a different simulator with unfamiliar scenes and objects.
Part of this gain may come from issuing valid commands more reliably (\cref{sec:discussion}).

Adding embodied pre-training before agentic SFT yields small gains of 2 to 3 percentage points on all three benchmarks (85.5\% to 88.5\% on LIBERO, 79.9\% to \proRate{} on LIBERO-Pro, and 50.4\% to 53.3\% on RoboCasa).
On the long-horizon LIBERO-Pro-10 subset, however, the two checkpoints are nearly tied (51.2\% vs.\ \proTenRate{}).
Because binary success rates do not reveal how the arm approaches an object or recovers from a miss, \cref{sec:hardware} compares both checkpoints directly on a physical robot under target displacement.

\FloatBarrier
\subsection{Perturbation robustness and long-horizon breakdown}\label{sec:perturbations}
\input{figures__libero-pro}
\input{tables__perturbations}

On LIBERO-Pro, \etamodel{} varies little across the five perturbation axes, staying between 81.0\% (Object and Task) and 83.5\% (Language) (\cref{fig:pro_comparison}a).
Its advantage over the VLAs, however, depends strongly on the perturbation.
The three VLAs ($\pi_{0.5}$, OpenVLA, and $\pi_0$) lead where memorized motion patterns still apply, reaching 90.5\%--97.3\% on Object and Language.
\etamodel{} trails them on both, with 81.0\% on Object and 83.5\% on Language, even though Language is its highest rate (167 of 200 trials, \cref{tab:family}).
Conversely, Task is tied for \etamodel's lowest rate (81.0\%, or 162 of 200 trials), yet it puts \etamodel{} roughly 80 percentage points ahead of the VLAs (0.0\%--0.8\%).
\etamodel{} also leads by a wide margin on Position (82.0\% vs.\ 0.0\%--20.8\%).
Both perturbations (the two shaded rows in \cref{fig:pro_comparison}a) require replanning the trajectory.
Overall (\cref{fig:pro_comparison}b), \etamodel{} (\proRate{}) outperforms all evaluated VLAs (44.0\%--53.0\%), world action models (45.6\%--51.4\%), and agentic baselines (61.5\%--62.3\%).

LIBERO-Pro-10 accounts for 121 of \etamodel's 180 failures (\cref{tab:family}).
Of these, 46 come from the two tasks with no successful Stage~2 demonstrations
(\cref{fig:teacherdata}). \etamodel{} solves 0 of 20 trials on these tasks in
LIBERO-10 and 4 of 50 on their LIBERO-Pro variants. On the other eight
tasks, it solves 69 of 80 trials in LIBERO-10 and 125 of 200 in LIBERO-Pro-10.

\Needspace{6\baselineskip}
The two tasks missing from Stage~2 share an ambiguity in the original
LIBERO instructions. Both use left or right without specifying a viewpoint.
In the two-mug task, the
``left plate'' for the white mug appears on the right in the external
camera image, while the ``right plate'' for the yellow-and-white mug
appears on the left. In the second task, ``put the chocolate pudding
to the right of the plate'' refers to a fixed \(10 \times 10\)\,cm
square on the left in that view. The simulator checks whether the center
of the pudding box lies inside this unmarked square.

These two tasks explain only part of the gap between LIBERO-Pro-10 and
the other three suites (\cref{tab:family}). Even on the other eight tasks,
\etamodel{} achieves only 62.5\%, compared with 92.1\% (691 of 750 trials) across
the Spatial, Object, and Goal suites.

\subsection{Time to completion and paired outcomes}
\input{figures__completion}
Within 10 minutes per trial, \etamodel{} already solves 668 LIBERO-Pro trials (66.8\%) (\cref{fig:time}).
This exceeds the full-hour totals of Stage~1 (643) and PEAR (615).
Kimi K3.1 Pro has no successes at 10 minutes, 515 at one hour, and 623 at three hours.
The curves also reveal a clear difference in how each model uses extra time.
PEAR climbs rapidly early on (531 at 10 minutes) and then plateaus, whereas Stage~1 starts more slowly (346) but keeps solving more trials and overtakes PEAR by the end of the hour.
\etamodel{} combines both strengths and leads the other models in \cref{fig:time} from 10 minutes through the full hour.

\input{figures__paired}
\FloatBarrier

On matched initial states against Stage~1 (\cref{fig:paired}), both models solve \pairedN{} trials and neither solves 150.
Of the remaining 237 trials, \etamodel{} solves 207 missed by Stage~1 while Stage~1 solves 30 missed by \etamodel, yielding a net gain of 177 successes.
Among the \pairedN{} shared successes, \etamodel{} finishes 541 within 10 minutes and Stage~1 finishes 334.

\Needspace{12\baselineskip}
\subsection{Interaction cost and failure modes}
\Cref{tab:cost}a averages over each model's own successes, so its rows cover different sets of trials.
The \emph{Stage~2 only} model has a slightly lower mean time than \etamodel{} (7.30 vs.\ 7.48 minutes) despite a slightly higher median (4.08 vs.\ 4.02 minutes).
To compare efficiency on the exact same goals and initial states, \cref{tab:cost}b restricts the comparison to the \pairedN{} trials solved by both Stage~1 and \etamodel.

\input{tables__cost}

On these shared trials, Stage~2 cuts mean completion time from \stageOnePairedMean{} to \etaPairedMean{} minutes (saving \pairedEvalSaving{} minutes) and median time from 8.93 to 3.69 minutes.
Physical motions drop from 23.25 to 15.99 (about 31\%) and model calls from 37.59 to 26.12 (about 31\%), while generated tokens fall far more sharply, from 95,470 to 19,620 per trial (about 79\%).
Average output per call falls from roughly 2,540 tokens for Stage~1 to 751 for \etamodel.
Most of the speedup therefore comes from shorter model turns rather than fewer calls.
Of \etamodel's 180 unsuccessful trials, 174 reach the one-hour time limit and six fail during context compression (Appendix~\ref{app:implementation}).

%% file: tables__results.tex
\begin{table}[ht]
\centering\small
\renewcommand{\arraystretch}{1.15}
\setlength{\tabcolsep}{4pt}
\caption{\textbf{Simulation success rates (\%).} The last two columns isolate the ten long-horizon tasks already included in LIBERO and LIBERO-Pro. Trial counts and protocol details are given in \cref{sec:simulation}.}
\label{tab:results}
\begin{tabular*}{\linewidth}{@{\extracolsep{\fill}}lccccc@{}}
\toprule
& \multicolumn{3}{c}{All evaluated tasks} & \multicolumn{2}{c}{Long-horizon subsets}\\
\cmidrule(lr){2-4}\cmidrule(l){5-6}
Model & LIBERO & LIBERO-Pro & RoboCasa (Cosmos) & LIBERO-10 & LIBERO-Pro-10 \\
\midrule
Qwen Base & 18.0\% & 17.2\% & 25.0\% & 10.0\% & 9.6\% \\
PEAR~\citep{pear} & 72.0\% & 61.5\% & 33.8\% & 47.0\% & 34.8\% \\
Stage~1 & 68.3\% & 64.3\% & 35.0\% & 42.0\% & 39.2\% \\
Stage~2 only & 85.5\% & 79.9\% & 50.4\% & 63.0\% & 51.2\% \\
\keyrow \etalabel & \textbf{\textcolor{mosiblue}{88.5\%}} & \textbf{\textcolor{mosiblue}{\proRate}} & \textbf{\textcolor{mosiblue}{53.3\%}} & \textbf{\textcolor{mosiblue}{\tenRate}} & \textbf{\textcolor{mosiblue}{\proTenRate}} \\
\midrule
Kimi K3.1 Pro$^\dagger$ & 64.0\% & 62.3\% & 28.5\% & 45.0\% & 39.6\% \\
\bottomrule
\end{tabular*}
\par\smallskip
\begin{minipage}{\linewidth}\footnotesize
Excludes two Qwen Base infrastructure errors (one in LIBERO-Pro-10) and one Kimi API outage on RoboCasa.
PEAR reports the higher score across its native harness and OpenETA.
$^\dagger$Kimi runs with up to 12 hours, 120 calls, 40 motions, and 2,400 simulator steps per trial. We reuse the first valid outcome for each of 400 LIBERO starts.
\end{minipage}
\end{table}

%% file: figures__libero-pro.tex
\begin{figure}[!ht]
\centering
\begin{tikzpicture}[font=\chartfont,inner sep=0pt,text=ink]
\node[anchor=west,font=\chartfont\bfseries,text=deep] at (0,4.95)
  {\textcolor{mosiblue}{a}\enspace Success by perturbation (\%)};
\node[anchor=west,font=\chartfont\bfseries,text=deep] at (10.89,4.95)
  {\textcolor{mosiblue}{b}\enspace Overall success (\%)};
\draw[grid] (10.57,.02) -- (10.57,5.1);
\fill[paperblue] (0,2.30) rectangle (10.29,3.92);
\foreach \x/\name in {2.91/{\etalabel},5.01/{$\pi_{0.5}$},7.11/OpenVLA,9.21/{$\pi_0$}}{
  \node[font=\chartfont\bfseries,text=deep] at (\x,4.32) {\name};}
\foreach \y/\kind/\eta/\half/\openvla/\zero in {
  3.51/Position/82.0/20.8/0.0/0.0,
  2.71/Task/81.0/0.8/0.0/0.0,
  1.91/Object/81.0/96.0/93.0/90.5,
  1.11/Language/83.5/95.8/97.3/90.5,
   .31/Layout/82.5/52.8/68.0/38.8}{
  \node[anchor=west,font=\chartfont\bfseries] at (.10,\y) {\kind};
  \foreach \x/\val/\col in {1.94/\eta/mosiblue,4.04/\half/lavender,6.14/\openvla/lavender,8.24/\zero/lavender}{
    \fill[grid] (\x,\y-.132) rectangle ++(1.18,.264);
    \ifdim\val pt>0pt
      \fill[\col] (\x,\y-.132) rectangle ++(.0118*\val,.264);
    \fi
    \node[anchor=east,font=\chartfont] at (\x+1.91,\y) {\val};}}
\foreach \y/\model/\rate/\bar in {
  4.32/{\etalabel}/82.0/mosiblue,
  3.78/{Kimi K3.1 Pro}/62.3/slate,
  3.24/PEAR/61.5/slate,
  2.57/{$\pi_{0.5}$}/53.0/lavender,
  2.03/OpenVLA/52.0/lavender,
  1.49/{$\pi_0$}/44.0/lavender,
   .82/{Fast-WAM}/51.4/tealink,
   .28/{Cosmos Policy}/45.63/tealink}{
  \node[anchor=west] at (10.89,\y) {\model};
  \fill[grid] (13.03,\y-.135) rectangle ++(2.03,.27);
  \fill[\bar] (13.03,\y-.135) rectangle ++(.0203*\rate,.27);
  \node[anchor=east,font=\chartfont\bfseries,text=deep] at (15.86,\y)
    {\pgfmathprintnumber[fixed,precision=1,zerofill,assume math mode=true]{\rate}};}
\foreach \y in {2.905,1.155}{\draw[grid] (10.89,\y)--(15.86,\y);}
\end{tikzpicture}
\caption{\textbf{LIBERO-Pro.} \textbf{a} Each rate averages the four suites equally.
\etamodel{} uses five trials per task variant (\cref{tab:family}). The
\href{https://github.com/Zxy-MLlab/LIBERO-PRO}{official leaderboard}~\citep{pro}
uses 50 trials per task variant for the VLAs $\pi_{0.5}$~\citep{pi05},
OpenVLA~\citep{openvla} and $\pi_0$~\citep{pi0}.
\textbf{b} Overall rates include the world action models Fast-WAM~\citep{fastwam} as reported by
Fang et al.~\citep[Table~1]{bridgewam} and Cosmos Policy~\citep{cosmospolicy}
as reported by Zuo et al.~\citep[Table~1]{marswam}.}
\label{fig:pro_comparison}
\end{figure}
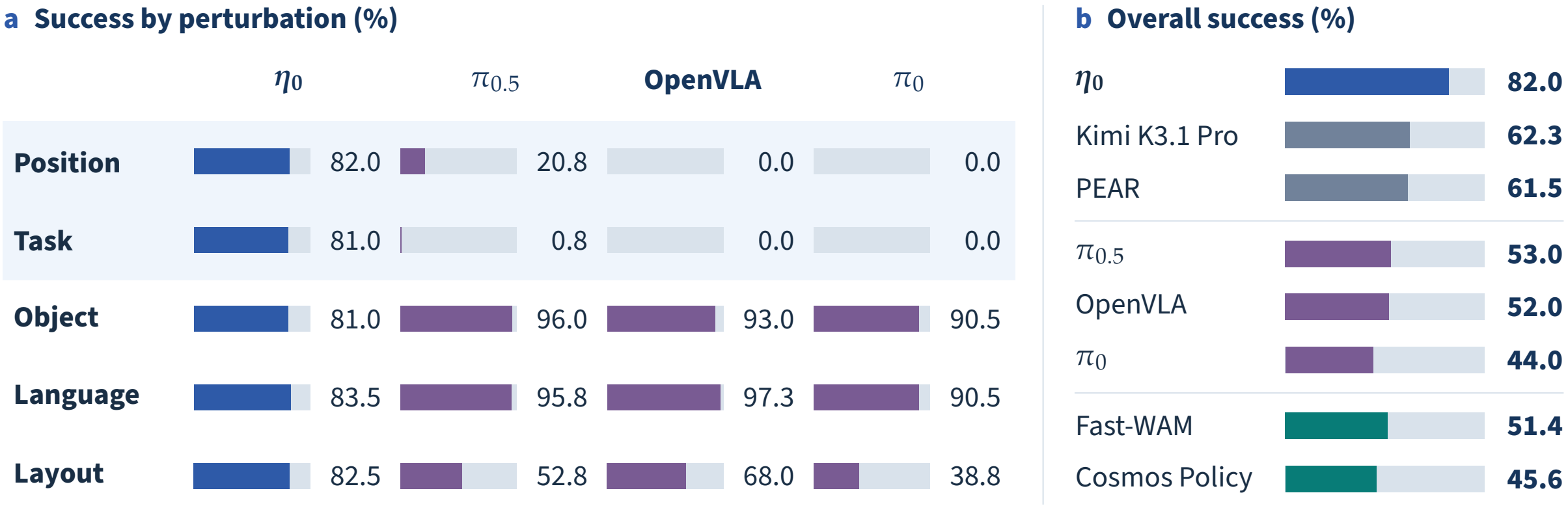

%% file: tables__perturbations.tex
\begin{table}[ht]
\centering\tabfont\setlength{\tabcolsep}{3pt}
\caption{\textbf{\etamodel{} outcomes on LIBERO-Pro.} Each shaded cell counts successes
in 50 trials. The rightmost columns total all five perturbations for each suite.}
\label{tab:family}
\begin{tabularx}{\linewidth}{@{}l*{5}{>{\centering\arraybackslash}X}rr@{}}
\toprule
Suite & Position & Object & Language & Task & Layout & Solved & Failed \\
\midrule
Spatial & \tint{33}49 & \tint{34}50 & \tint{33}49 & \tint{34}50 & \tint{33}49 & 247 & 3 \\
Object & \tint{31}47 & \tint{27}44 & \tint{33}49 & \tint{32}48 & \tint{28}45 & 233 & 17 \\
Goal & \tint{27}44 & \tint{28}45 & \tint{21}39 & \tint{21}39 & \tint{27}44 & 211 & 39 \\
LIBERO-Pro-10 & \tint{4}24 & \tint{3}23 & \tint{11}30 & \tint{5}25 & \tint{8}27 & 129 & \panel{121} \\
\midrule
All suites & 164 & 162 & 167 & 162 & 165 & 820 & 180 \\
\bottomrule
\end{tabularx}
\end{table}

%% file: figures__completion.tex
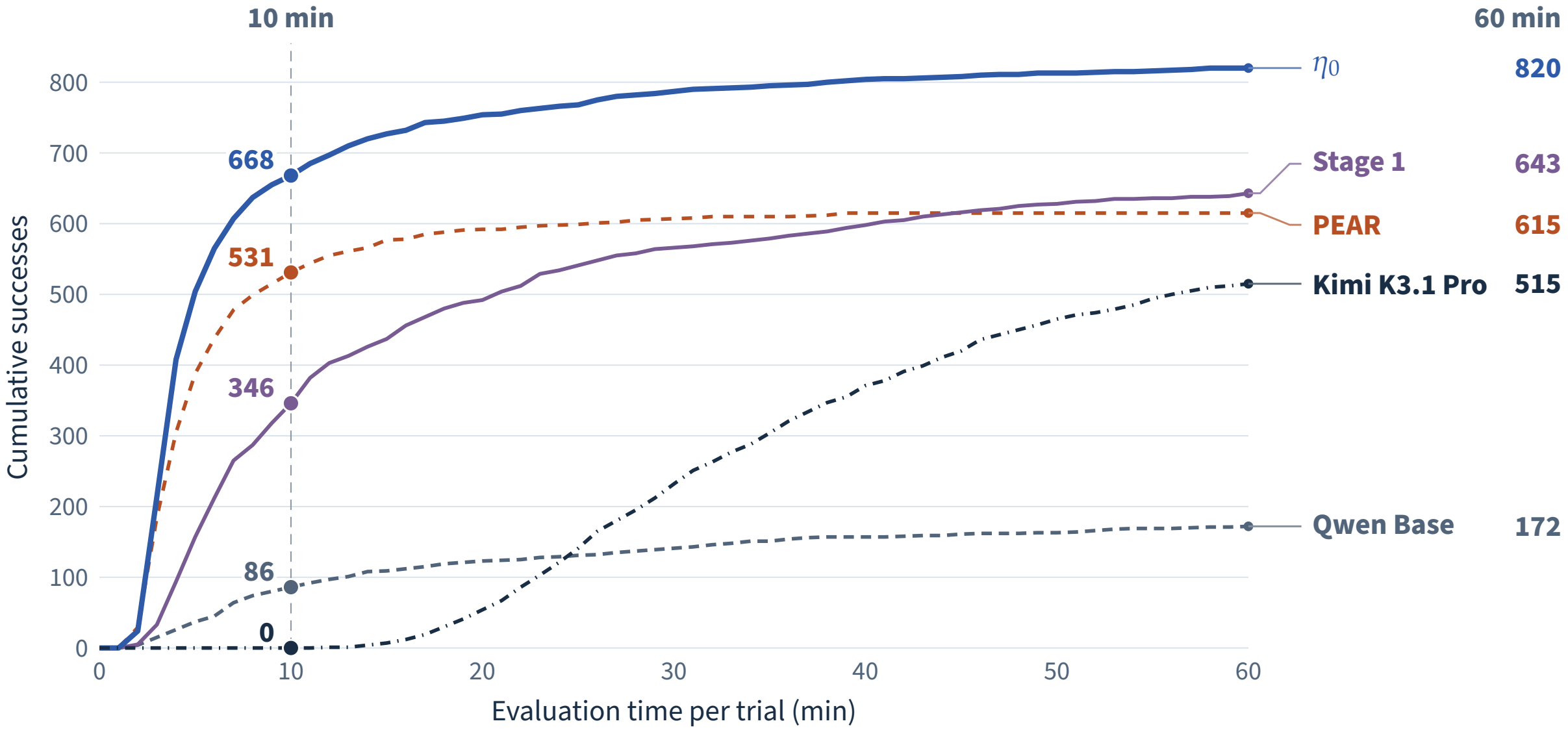
\begin{figure}[!ht]
\centering
\begin{tikzpicture}[font=\chartfont,text=ink,inner sep=1pt]
\node[rotate=90] at (-.84,3.06){Cumulative successes};
\begin{scope}[x=.195cm,y=.0072cm]
\foreach \y in {0,100,...,800}{
  \draw[grid,line width=.36pt] (0,\y)--(60,\y);
  \node[left=2pt,text=muted,font=\tickfont] at (0,\y){\y};}
\foreach \x in {0,10,...,60}
  \node[below=3pt,text=muted,font=\tickfont] at (\x,0){\x};
\node[below] at (30,-66){Evaluation time per trial (min)};
\draw[muted!65,densely dashed] (10,0)--(10,855);
\draw[muted,densely dashed,line width=1.05pt,line join=round] plot coordinates {
  (0,0) (1,0) (2,4) (3,15) (4,26) (5,37) (6,45) (7,64) (8,74) (9,80)
  (10,86) (11,92) (12,97) (13,101) (14,108) (15,109) (16,112) (17,115) (18,119) (19,121)
  (20,123) (21,124) (22,125) (23,128) (24,129) (25,131) (26,132) (27,135) (28,137) (29,139)
  (30,141) (31,143) (32,146) (33,148) (34,151) (35,151) (36,154) (37,156) (38,157) (39,157)
  (40,157) (41,157) (42,158) (43,159) (44,159) (45,161) (46,162) (47,162) (48,162) (49,163)
  (50,163) (51,164) (52,166) (53,168) (54,169) (55,169) (56,169) (57,170) (58,171) (59,171)
  (60,172)
};
\draw[ochre,dashed,line width=1.05pt,line join=round] plot coordinates {
  (0,0) (1,0) (2,29) (3,185) (4,305) (5,388) (6,438) (7,478) (8,499) (9,515)
  (10,531) (11,544) (12,555) (13,561) (14,566) (15,577) (16,578) (17,585) (18,588) (19,591)
  (20,592) (21,592) (22,595) (23,597) (24,598) (25,599) (26,601) (27,602) (28,605) (29,606)
  (30,607) (31,608) (32,610) (33,610) (34,610) (35,610) (36,610) (37,611) (38,612) (39,615)
  (40,615) (41,615) (42,615) (43,615) (44,615) (45,615) (46,615) (47,615) (48,615) (49,615)
  (50,615) (51,615) (52,615) (53,615) (54,615) (55,615) (56,615) (57,615) (58,615) (59,615)
  (60,615)
};
\draw[lavender,line width=1.1pt,line join=round] plot coordinates {
  (0,0) (1,0) (2,5) (3,33) (4,94) (5,157) (6,212) (7,265) (8,287) (9,318)
  (10,346) (11,382) (12,403) (13,413) (14,426) (15,437) (16,456) (17,468) (18,480) (19,488)
  (20,492) (21,504) (22,512) (23,529) (24,534) (25,541) (26,548) (27,555) (28,558) (29,564)
  (30,566) (31,568) (32,571) (33,573) (34,576) (35,579) (36,583) (37,586) (38,589) (39,594)
  (40,598) (41,603) (42,605) (43,610) (44,613) (45,616) (46,619) (47,621) (48,625) (49,627)
  (50,628) (51,631) (52,632) (53,635) (54,635) (55,636) (56,636) (57,638) (58,638) (59,639)
  (60,643)
};
\draw[mosiblue,line width=1.55pt,line join=round] plot coordinates {
  (0,0) (1,0) (2,24) (3,214) (4,408) (5,504) (6,565) (7,607) (8,637) (9,655)
  (10,668) (11,685) (12,697) (13,710) (14,720) (15,727) (16,732) (17,743) (18,745) (19,749)
  (20,754) (21,755) (22,760) (23,763) (24,766) (25,768) (26,775) (27,780) (28,782) (29,784)
  (30,787) (31,790) (32,791) (33,792) (34,793) (35,795) (36,796) (37,797) (38,800) (39,802)
  (40,804) (41,805) (42,805) (43,806) (44,807) (45,808) (46,810) (47,811) (48,811) (49,813)
  (50,813) (51,813) (52,814) (53,815) (54,815) (55,816) (56,817) (57,818) (58,820) (59,820)
  (60,820)
};
\draw[ink,dash dot,line width=1.05pt,line join=round] plot coordinates {
  (0,0) (1,0) (2,0) (3,0) (4,0) (5,0) (6,0) (7,0) (8,0) (9,0)
  (10,0) (11,0) (12,1) (13,1) (14,4) (15,7) (16,12) (17,19) (18,30) (19,41)
  (20,54) (21,67) (22,86) (23,103) (24,121) (25,141) (26,165) (27,180) (28,195) (29,212)
  (30,232) (31,251) (32,263) (33,277) (34,288) (35,304) (36,321) (37,334) (38,347) (39,355)
  (40,371) (41,378) (42,391) (43,399) (44,411) (45,420) (46,436) (47,443) (48,450) (49,457)
  (50,465) (51,471) (52,474) (53,479) (54,485) (55,494) (56,500) (57,505) (58,510) (59,512)
  (60,515)
};
\end{scope}
\node[text=muted,font=\chartfont\bfseries] at (1.95,6.43){10 min};
\node[anchor=east,text=muted,font=\chartfont\bfseries] at (14.93,6.43){60 min};
\foreach \lab/\clr/\ten/\sixty/\offset in {
  \etamodel/mosiblue/668/820/0,
  {Stage 1}/lavender/346/643/.30,
  PEAR/ochre/531/615/-.12,
  {Kimi K3.1 Pro}/ink/0/515/0,
  {Qwen Base}/muted/86/172/0}{
  \coordinate (early) at (1.95,.0072*\ten);
  \coordinate (finish) at (11.70,.0072*\sixty);
  \filldraw[fill=\clr,draw=white,line width=.55pt] (early) circle (2.35pt);
  \node[anchor=south east,font=\chartfont\bfseries,text=\clr,fill=white,inner sep=.55pt]
    at ([xshift=-4pt,yshift=1pt]early){\ten};
  \fill[\clr] (finish) circle (1.4pt);
  \draw[\clr!72,line width=.55pt] (finish) -- ++(.12,0) -- ++(.30,\offset) -- ++(.12,0);
  \node[anchor=west,text=\clr,font=\chartfont\bfseries] at (12.31,.0072*\sixty+\offset){\lab};
  \node[anchor=east,text=\clr,font=\chartfont\bfseries] at (14.93,.0072*\sixty+\offset){\sixty};}
\end{tikzpicture}
\caption{\textbf{LIBERO-Pro successes by time per trial.}
Qwen Base has 998 valid starts and the other models have 1,000 each.
Kimi reaches 515 successes at one hour, 617 at two and 623 at three, including API waits.}
\label{fig:time}
\end{figure}

%% file: figures__paired.tex
\begin{figure}[!ht]
\centering
\begin{tikzpicture}[yscale=.90,font=\chartfont,text=ink,inner sep=1pt]
\node[anchor=west] at (0,3.6){\panel{a}\enspace\panelname{\etalabel{} solved 177 more trials}};
\node[anchor=west] at (8.26,3.6){\panel{b}\enspace\panelname{Time on the \pairedN{} trials both solved}};
\draw[grid] (7.89,.02)--(7.89,3.75);
\foreach \x/\txt/\col in {1.52/{Both models}/grid,4.38/{This model only}/tealink}{
  \fill[\col] (\x,2.79) rectangle ++(.31,.21);
  \node[anchor=west] at (\x+.47,2.9){\txt};}
\foreach \y/\name/\total in {2.02/{Stage 1}/643,.88/\etalabel/820}{
  \node[anchor=west,font=\chartfont\bfseries] at (0,\y){\name};
  \fill[grid] (1.52,\y-.32) rectangle ++({.00625*\pairedN},.64);
  \fill[tealink] ({1.52+.00625*\pairedN},\y-.32) rectangle ({1.52+.00625*\total},\y+.32);
  \node[text=deep,font=\chartfont\bfseries] at ({1.52+.003125*\pairedN},\y){\pairedN};
  \node[anchor=west,text=deep,font=\sffamily\bfseries\fontsize{10.4}{11}\selectfont]
    at ({1.63+.00625*\total},\y){\total};}
\draw[tealink,line width=.55pt] (5.445,2.34)--(5.445,2.54)--(5.69,2.54);
\node[anchor=west,font=\chartfont\bfseries,text=tealink] at (5.71,2.55){30};
\node[font=\chartfont\bfseries,text=white] at (6.00,.88){207};
\foreach \y/\name/\fast/\slow in {2.02/{Stage 1}/334/279,.88/\etalabel/541/72}{
\node[anchor=west,font=\chartfont\bfseries] at (8.26,\y){\name};
\fill[grid] (9.78,\y-.32) rectangle ++({.0096*\pairedN},.64);
\fill[mosiblue] (9.78,\y-.32) rectangle ++(.0096*\fast,.64);
\node[text=white,font=\chartfont\bfseries] at (9.78+.0048*\fast,\y){\fast};
\node[text=deep,font=\chartfont\bfseries] at (9.78+.0096*\pairedN-.0048*\slow,\y){\slow};}
\foreach \x/\txt/\col in {9.78/{Within 10 min}/mosiblue,13.06/{After 10 min}/grid}{
\fill[\col] (\x,2.79) rectangle ++(.31,.21);
\node[anchor=west] at (\x+.47,2.9){\txt};}
\end{tikzpicture}
\caption{\textbf{Matched LIBERO-Pro trials.} Of 1,000 starts, both models solve
\pairedN{} and neither solves 150. Among the \pairedN{} shared successes,
541 finish within ten minutes with \etamodel{} and 334 with Stage~1.}
\label{fig:paired}
\end{figure}
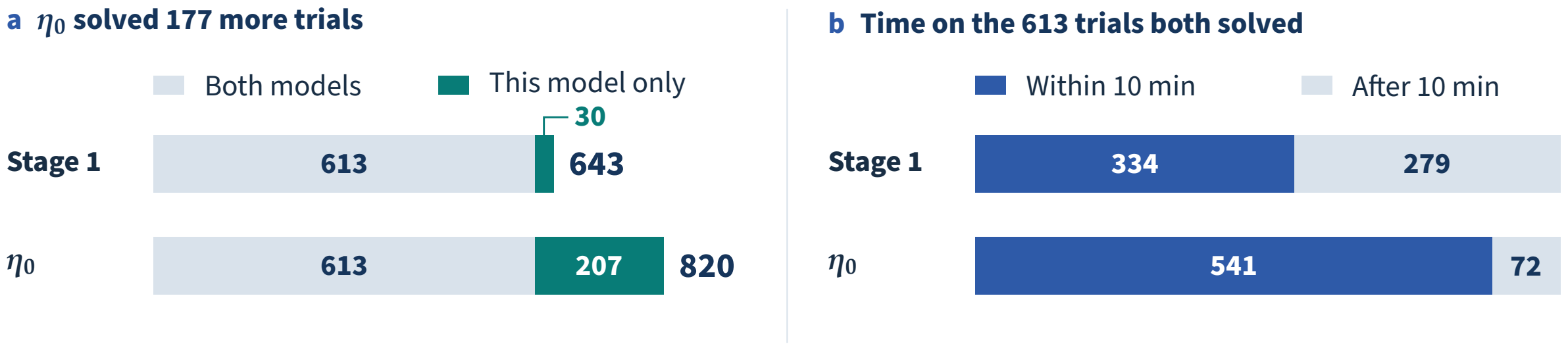

%% file: tables__cost.tex
\begin{table}[!ht]
\centering\tabfont
\caption{\textbf{Evaluation time and actions on successful LIBERO-Pro trials.}}
\label{tab:cost}
\renewcommand{\arraystretch}{1.10}
\setlength{\tabcolsep}{4pt}
\newcommand{\costhead}[1]{\makebox[.193\linewidth][r]{#1}}
\begin{tabularx}{\linewidth}{@{}Xrrr@{}}
\toprule
\multicolumn{4}{@{}l}{\panel{a}\enspace\panelname{All successful trials by model}}\\[2pt]
Model & \costhead{Successes} & \costhead{Mean time (min)} & \costhead{Median time (min)}\\
\midrule
Qwen Base & 172 & 15.94 & 10.08\\
PEAR$^\dagger$ & 615 & 6.00 & 4.02\\
Stage~1 & 643 & 13.96 & 9.14\\
Stage~2 only & 799 & 7.30 & 4.08\\
\leavevmode\panel{\etalabel} & \panel{820} & \panel{7.48} & \panel{4.02}\\
\midrule
\addlinespace[2pt]\multicolumn{4}{@{}l}{\panel{b}\enspace\panelname{\pairedN{} trials solved by both Stage~1 and \etalabel}}\\[2pt]
Metric & Stage~1 & \etalabel{} & Reduction\\
\midrule
\keyrow \textbf{Mean time (min)} & \textbf{\stageOnePairedMean} & \textbf{\etaPairedMean} & \panel{\pairedEvalSaving{} min}\\
Median time (min) & 8.93 & 3.69 & \panel{5.24 min}\\
Mean motions per trial & 23.25 & 15.99 & \panel{7.26 motions}\\
Mean model calls per trial & 37.59 & 26.12 & \panel{11.47 calls}\\
Mean tokens generated per trial & 95,470 & 19,620 & \panel{75,850 tokens}\\
\bottomrule
\end{tabularx}
\par\smallskip
\begin{minipage}{\linewidth}\footnotesize
$^\dagger$For PEAR we estimate each trial's duration from the episode
deadline and the timestamp of the final checkpoint.
\end{minipage}
\end{table}

%% file: extended__physical.tex
\Needspace{6\baselineskip}
\section{Real-World Transfer and Adaptation}\label{sec:hardware}
\subsection{Deploying the system without fine-tuning}
We deployed \etamodel{} without further fine-tuning on a single Franka arm
and a dual-arm Piper platform. On Franka, we held the tabletop setup,
objects and instructions out of both training stages. On Piper, the
embodiment itself was unseen during training. We report the Piper
cases separately in \cref{sec:piper-zero-shot}.

Each platform provides three camera views. On Franka,
we use $512\times512$ center crops from the external, wrist and auxiliary
cameras. On Piper, a fixed external camera covers the shared workspace
and a camera on each wrist provides a close view of its gripper.
We calibrated the Piper cameras and connected OpenETA to both arm
controllers. OpenETA resizes each Piper view to preserve its aspect ratio and pads
it to $512\times512$ pixels. The model can query depth at selected
pixels in any of the three views.

On the Franka arm, we used a Robotiq 2F gripper and allowed \etamodel{}
120 calls and 80 actions per trial. We counted a success when
\etamodel{} issued \texttt{finish} and a reviewer confirmed the placement in
the final images. \etamodel{} completed 29 of 30 trials (\cref{tab:hardware}).
We also tested Qwen Base on single-object placement. To isolate transfer
from simulation, we ran the Stage~2--only model on target displacement.

\input{tables__hardware}

\subsection{Zero-shot placement in a held-out workspace}
\begin{figure}[!ht]
\centering
\begin{tikzpicture}[font=\chartfont,text=ink,inner sep=0pt,
  photo ring/.style={draw=#1,line width=.75pt,preaction={draw=deep,line width=1.55pt,opacity=.8}}]
\begin{scope}[shift={({4.03*(1-1)},0)}]
  \node[anchor=north west] at (0,0){\includegraphics[trim=480 190 370 100,clip,width=3.91cm]{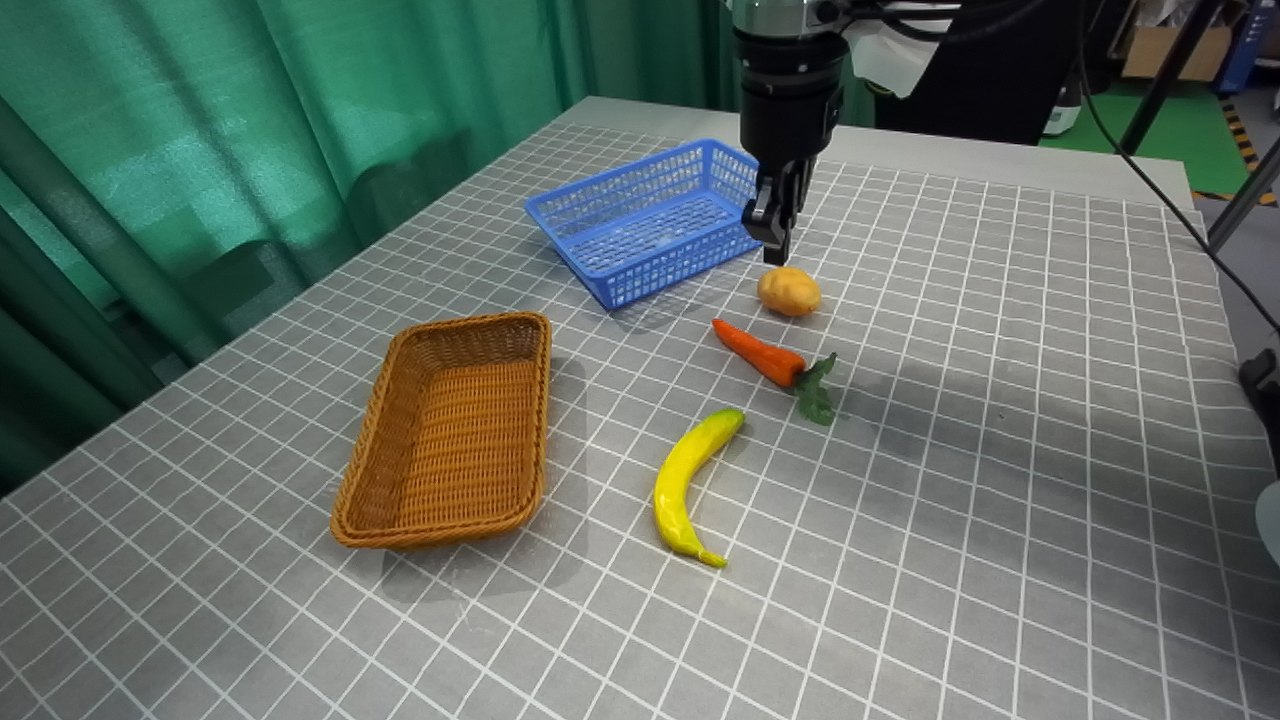}};
  \draw[photo ring=white] ({(772-480)*3.91/430},{(100-365)*3.91/430}) circle[radius={74*3.91/430}];
  \node at (1.955,-4.17){\panel{1}\enspace First grasp misses};
\end{scope}
\begin{scope}[shift={({4.03*(2-1)},0)}]
  \node[anchor=north west] at (0,0){\includegraphics[trim=480 190 370 100,clip,width=3.91cm]{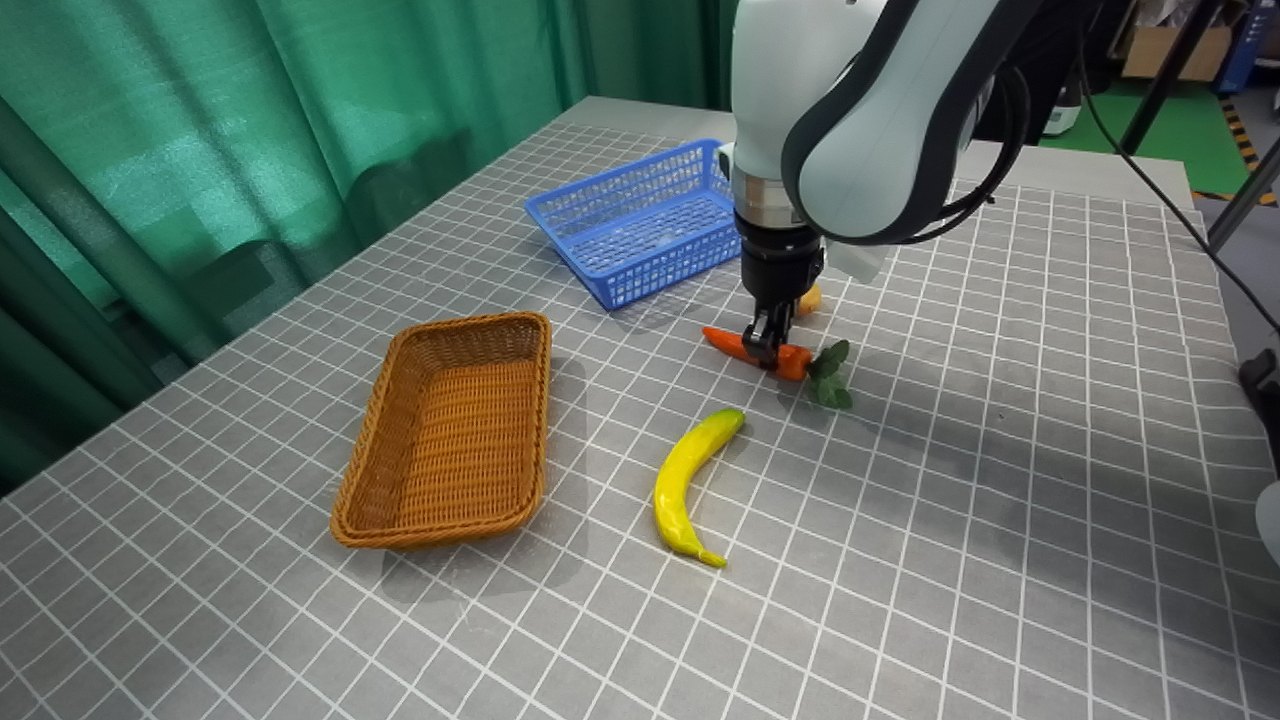}};
  \draw[photo ring=white] ({(772-480)*3.91/430},{(100-365)*3.91/430}) circle[radius={74*3.91/430}];
  \node at (1.955,-4.17){\panel{2}\enspace Return to the carrot};
\end{scope}
\begin{scope}[shift={({4.03*(3-1)},0)}]
  \node[anchor=north west] at (0,0){\includegraphics[trim=480 190 370 100,clip,width=3.91cm]{figures__food-lift.jpg}};
  \draw[photo ring=white] ({(785-480)*3.91/430},{(100-262)*3.91/430}) circle[radius={74*3.91/430}];
  \node at (1.955,-4.17){\panel{3}\enspace Lift};
\end{scope}
\begin{scope}[shift={({4.03*(4-1)},0)}]
  \node[anchor=north west] at (0,0){\includegraphics[trim=480 190 370 100,clip,width=3.91cm]{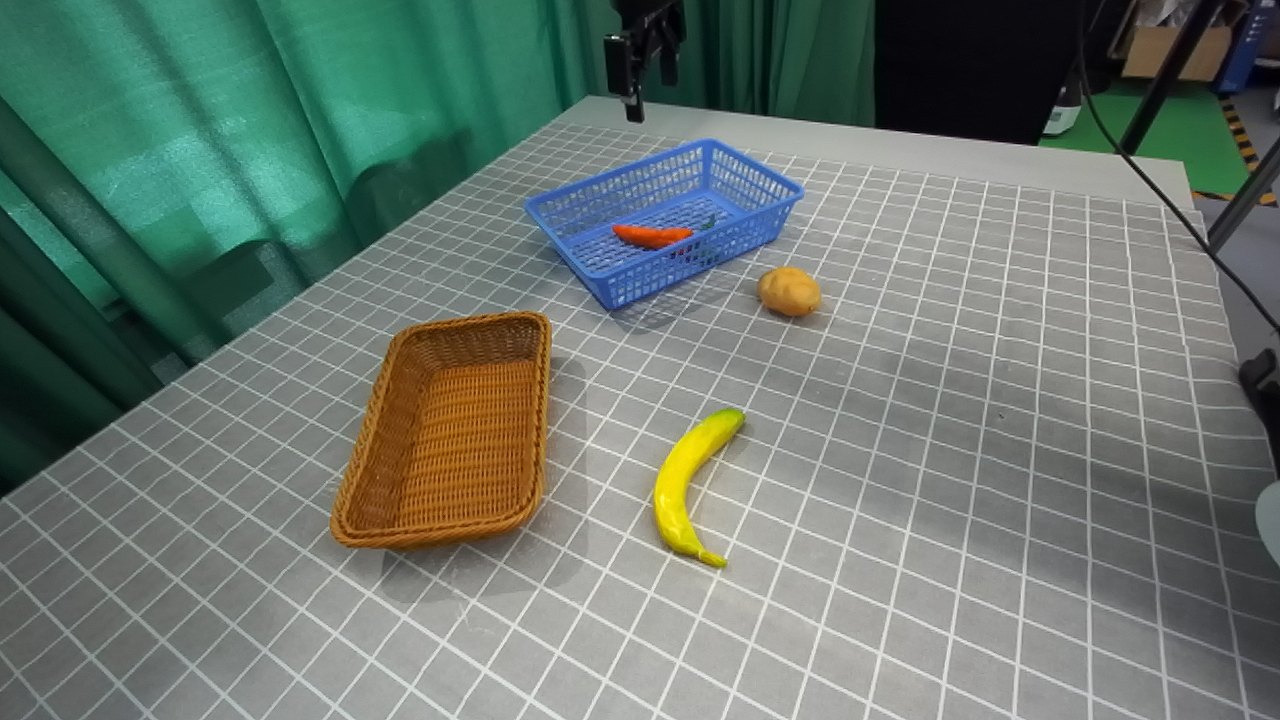}};
  \draw[photo ring=white] ({(657-480)*3.91/430},{(100-238)*3.91/430}) circle[radius={62*3.91/430}];
  \node at (1.955,-4.17){\panel{4}\enspace Carrot in the bin};
\end{scope}
\end{tikzpicture}
\caption{\textbf{Recovery after a missed grasp on the Franka.} The gripper closes above the carrot (circled) on the first attempt and reaches lower on the second.}\label{fig:foodsequence}
\end{figure}

\etamodel{} completed all 20 placements without fine-tuning, ten with blocks
and ten with food. When the first grasp left the carrot on the table
(\cref{fig:foodsequence}), \etamodel{} tried again without prompting and
placed it in the blue bin.

\Needspace{8\baselineskip}
\subsection{Following a rule across multiple placements}
In three trials, we asked \etamodel{} to put two cubes in a white tray
and two cylinders in a brown basket. In the other two, we reversed
the destinations (\cref{fig:sorting}). \etamodel{} succeeded in four of
five trials, including both with the reversed instruction. In the
remaining trial, it dropped a cylinder and triggered the arm's
force limit on the next attempt.

\input{figures__sorting}

In both trials shown in \cref{fig:sorting}, the red cube is in the
brown basket midway through sorting. In trial~2, the instruction
assigns cubes to the white tray, so \etamodel{} retrieves the cube and puts
it in the tray. With the destinations reversed in trial~3, \etamodel{} leaves
the cube in the basket and moves on to the cylinders.

Sorting four objects sometimes required revisiting an earlier placement,
as in trial~2. The median action count rose from six for a single block
placement to 30 for sorting, and median elapsed time rose from 116.1
to 329 seconds.

\Needspace{13\baselineskip}
\subsection{Recovery from unexpected object displacement}
\label{sec:recovery}
We asked the robot to place a wooden block in a white tray. When the
gripper first descended below 100\,mm, we paused the arm and moved the
block. On resuming, the model received fresh images and no further instructions.

\begin{figure}[!ht]
\centering
\definecolor{markyellow}{HTML}{FFD84D}
\begin{tikzpicture}[font=\chartfont,text=ink,inner sep=0pt,
  photo ring/.style={draw=#1,line width=.75pt,preaction={draw=deep,line width=1.55pt,opacity=.8}}]
\begin{scope}[shift={({2.686*0},0)}]
  \node[anchor=north west] at (0,0){\includegraphics[trim=440 30 410 190,clip,width=2.57cm]{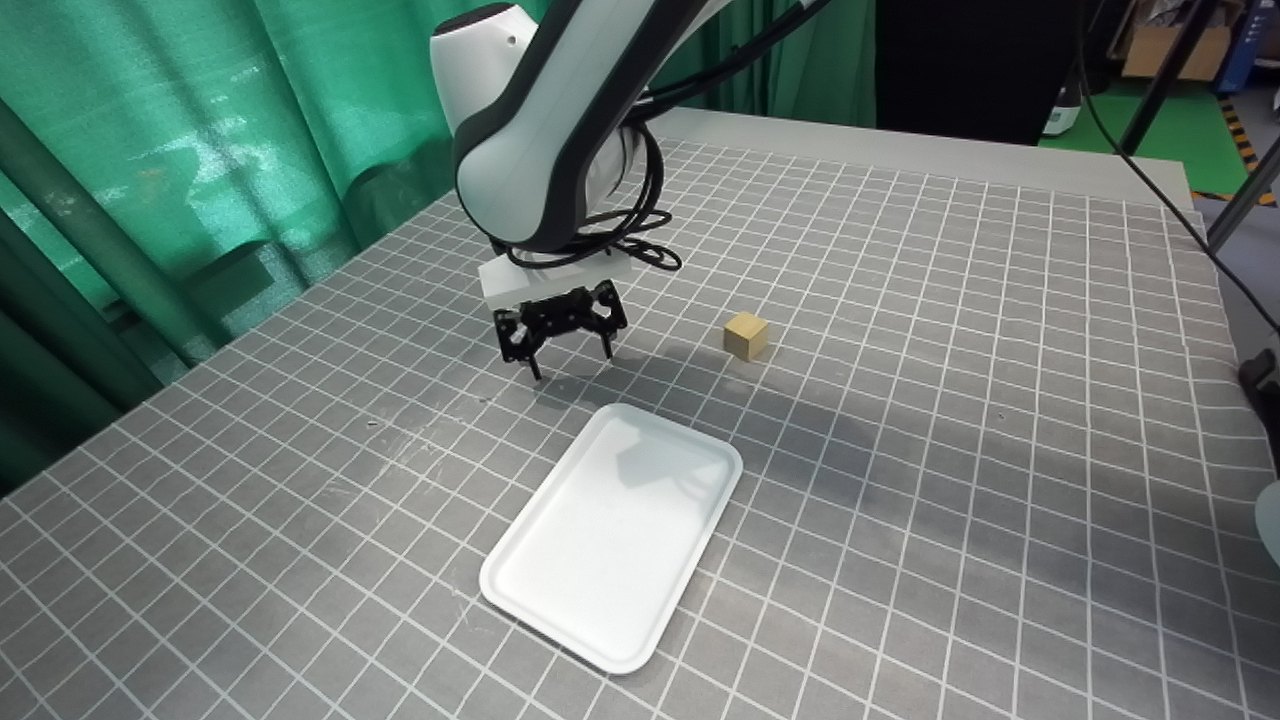}};
  \node at (1.285,-3.2){Block moved};
\end{scope}
\begin{scope}[shift={({2.686*1},0)}]
  \node[anchor=north west] at (0,0){\includegraphics[trim=440 30 410 190,clip,width=2.57cm]{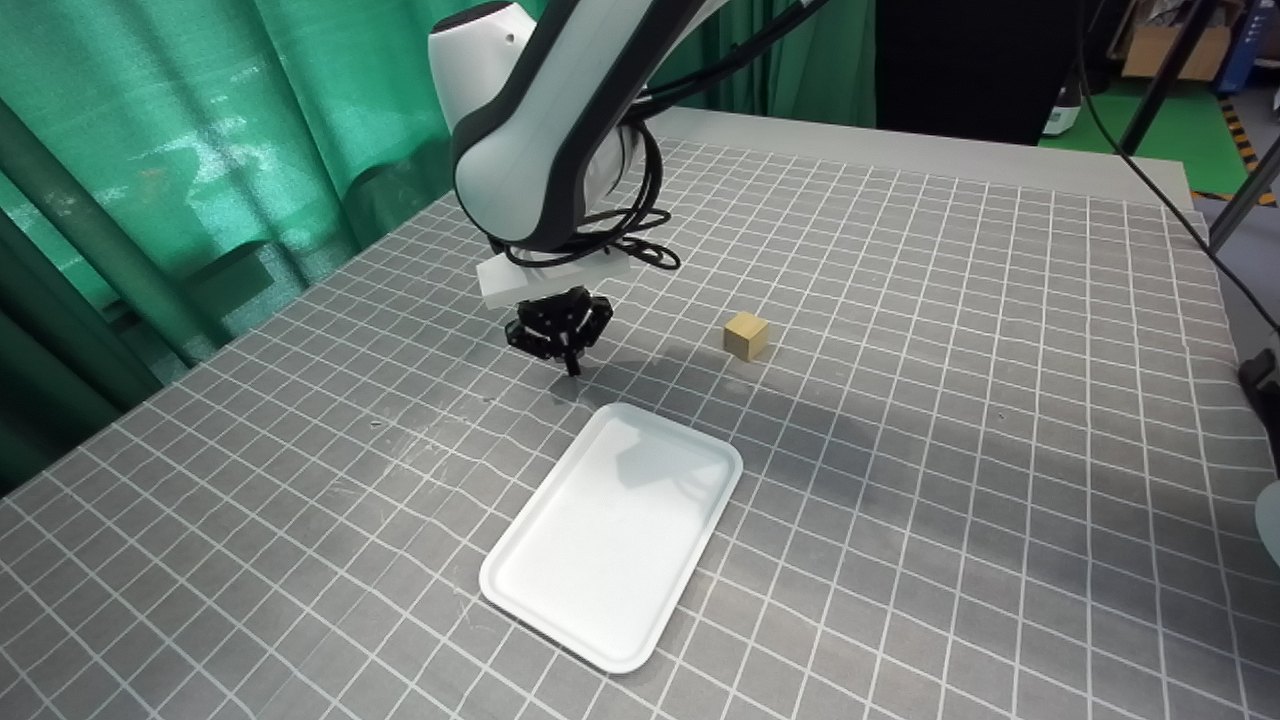}};
  \node at (1.285,-3.2){Missed grasp};
\end{scope}
\begin{scope}[shift={({2.686*2},0)}]
  \node[anchor=north west] at (0,0){\includegraphics[trim=440 30 410 190,clip,width=2.57cm]{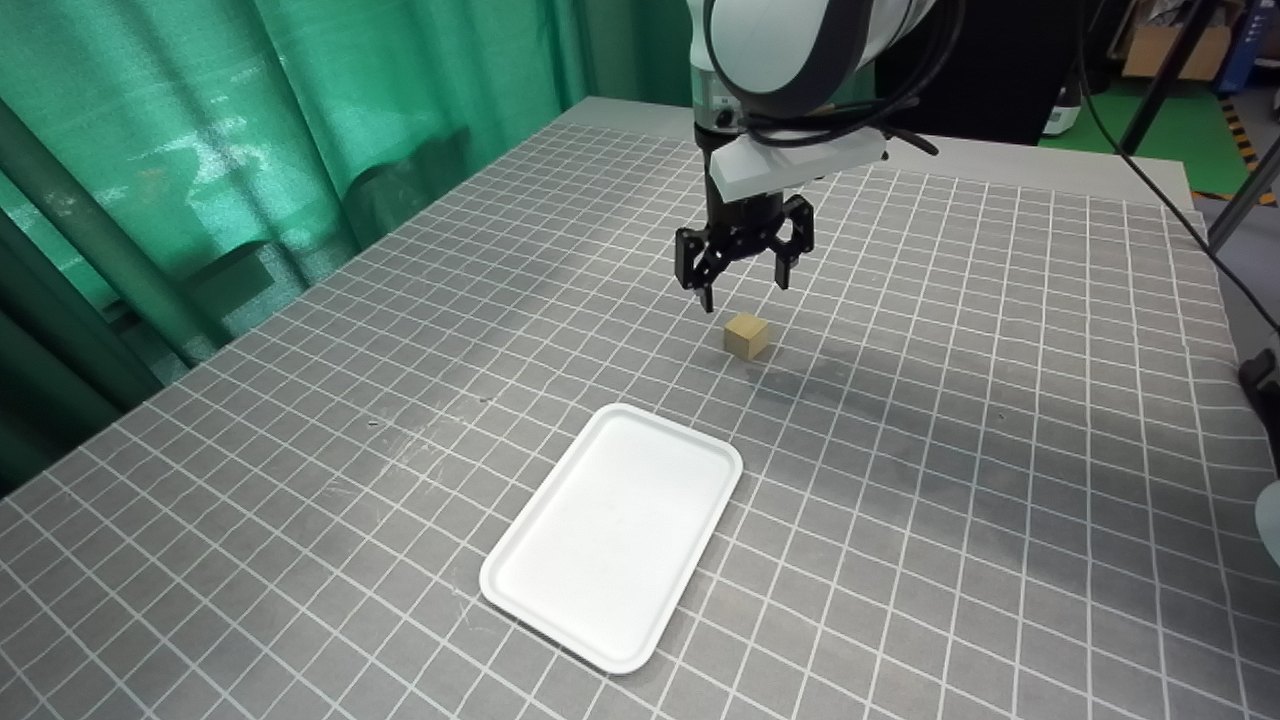}};
  \node at (1.285,-3.2){New approach};
\end{scope}
\begin{scope}[shift={({2.686*3},0)}]
  \node[anchor=north west] at (0,0){\includegraphics[trim=440 30 410 190,clip,width=2.57cm]{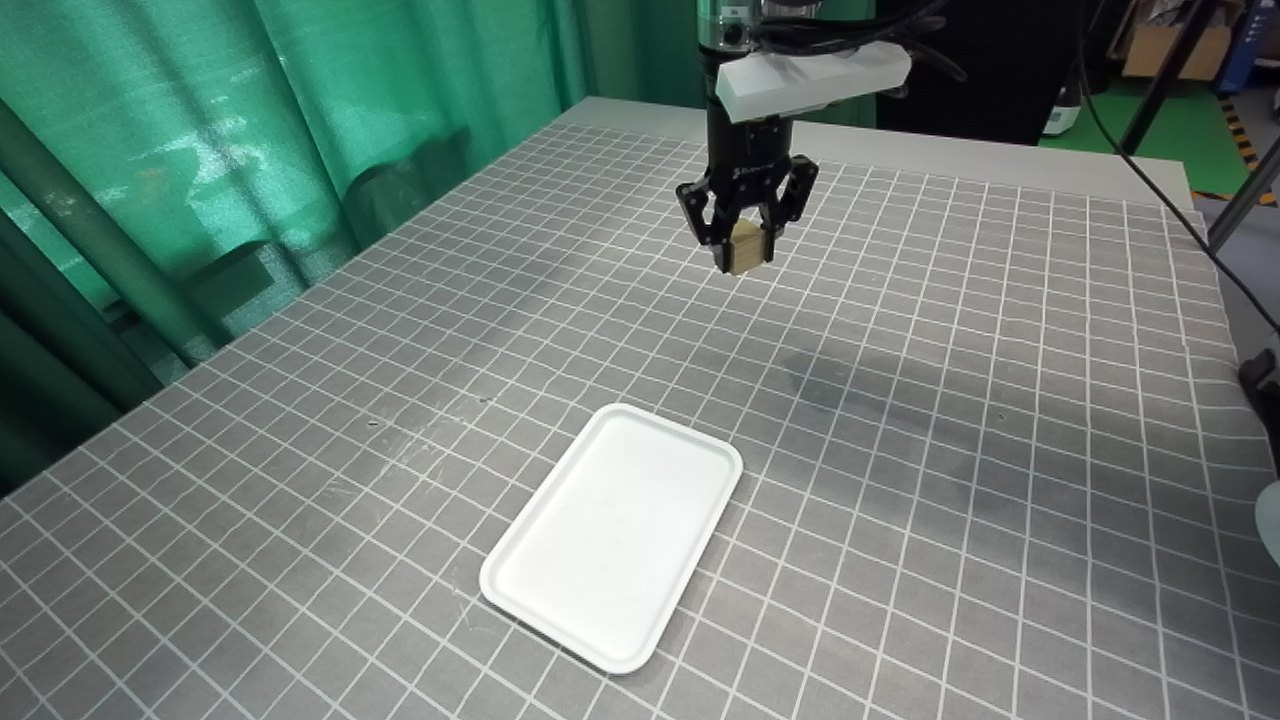}};
  \node at (1.285,-3.2){Block lifted};
\end{scope}
\begin{scope}[shift={({2.686*4},0)}]
  \node[anchor=north west] at (0,0){\includegraphics[trim=440 30 410 190,clip,width=2.57cm]{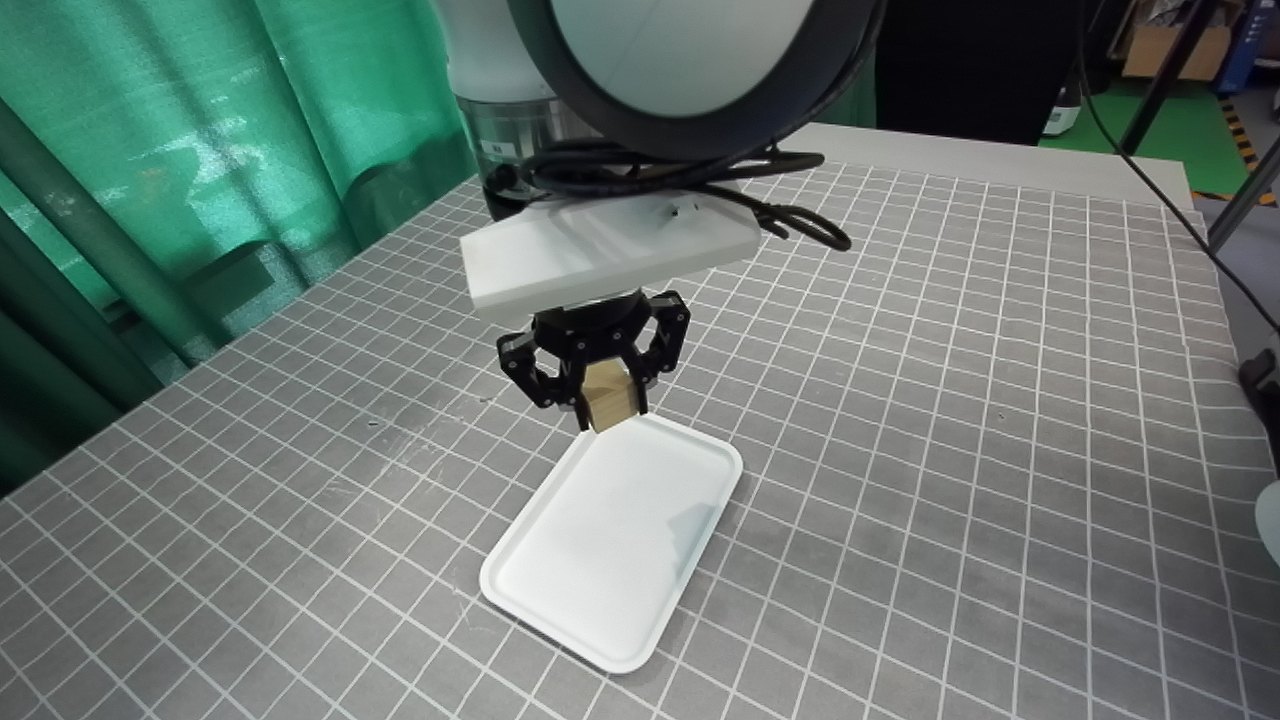}};
  \node at (1.285,-3.2){Above the tray};
\end{scope}
\begin{scope}[shift={({2.686*5},0)}]
  \node[anchor=north west] at (0,0){\includegraphics[trim=440 30 410 190,clip,width=2.57cm]{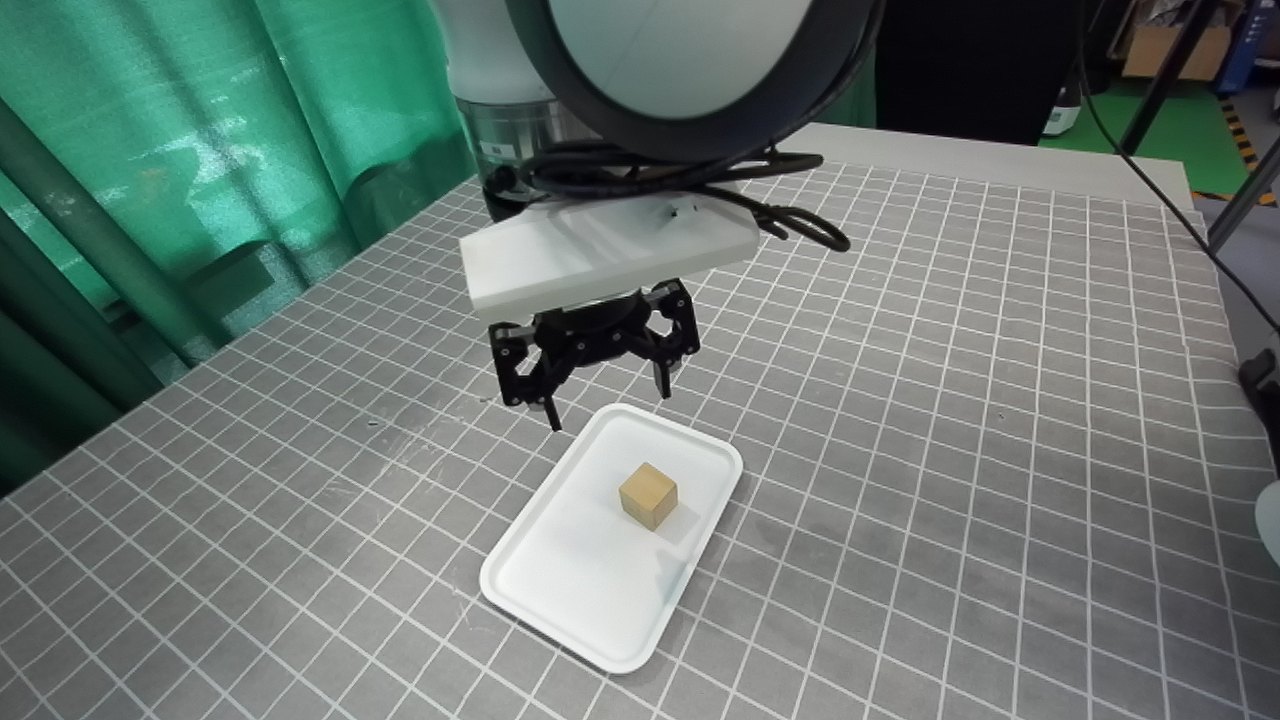}};
  \node at (1.285,-3.2){After release};
\end{scope}
\foreach \k in {0,1}{
  \draw[deep,opacity=.8,line width=1.7pt] ({2.686*\k+.508},-.717) rectangle +(.454,-.394);
  \draw[markyellow,line width=.95pt,densely dashed] ({2.686*\k+.508},-.717) rectangle +(.454,-.394);}
\draw[markyellow,line width=1.4pt,-{Stealth[length=4pt]}] (1.03,-.837)--(1.5,-.837);
\foreach \k/\px/\py in {2/745/340,3/752/248,4/612/396,5/647/495}{
  \draw[photo ring=white] ({2.686*\k+(\px-440)*2.57/430},{(190-\py)*2.57/430}) circle[radius=.263];}
\begin{scope}[shift={(1.5,-5.75)},x=.053cm,y=.0098cm]
  \foreach \h in {0,100,200}{\draw[grid] (0,\h)--(215,\h); \node[anchor=east,text=muted] at (-3,\h){\h};}
  \foreach \d in {0,50,100,150,200}{\node[text=muted] at (\d,-27){\d};}
  \node at (107,-62){Horizontal distance from the original location (mm)};
  \node[rotate=90] at (-18,100){Height (mm)};
  \draw[tealink,line width=1.5pt,line join=round] plot coordinates {(1,42) (76,98) (92,103) (111,118) (212,178)};
  \draw[slate,line width=1.2pt,densely dashed,line join=round] plot coordinates {(212,178) (2,40)};
  \draw[tealink,line width=1.5pt,line join=round] plot coordinates {(2,40) (8,40) (88,75) (105,78) (125,88) (211,118) (214,41)};
  \draw[ink,line width=1.3pt] (-1.8,31)--(1.8,50) (-1.8,50)--(1.8,31);
  \fill[tealink] (214,41) circle[radius=2.4pt];
  \node[anchor=west] at (4,14){\textbf{empty grasp}};
  \node[anchor=east,text=tealink] at (100,146){\textbf{moves over}};
  \node[anchor=west,text=slate] at (172,125){\textbf{goes back}};
  \node[anchor=west,text=tealink] at (100,48){\textbf{moves over again}};
  \node[anchor=west,text=tealink] at (218,41){\textbf{grasps the block}};
\end{scope}
\end{tikzpicture}
\caption{\textbf{Recovery after a missed grasp in trial 4.} \etamodel{} closed the gripper at the block's original location (dashed box), then found the displaced block (circled) and picked it up on the next attempt without further instructions. The plot shows gripper height along the way.}
\label{fig:perturb}
\end{figure}

\etamodel{} and the Stage~2--only model each placed the displaced block in the
tray in all five trials. In two \etamodel{} trials and three Stage~2--only trials,
the model first closed the gripper on empty space at the original location,
then moved to the block and completed the task (\cref{fig:perturb}).

\etamodel{} had a budget of 120 calls and 80 actions per trial. The Stage~2--only
model had 72 calls and 40 actions. All ten trials finished within
28 calls and 15 actions.

\FloatBarrier

\subsection{Approach height and grasp attempts after displacement}\label{app:recovery}
In \cref{fig:recovery}, the gripper started its sideways move from
positions just 48\,mm apart in the table plane. In trial~3, \etamodel{} raised
the gripper from 47 to 116\,mm as it traveled 262\,mm across the table,
then descended over the block and grasped it on the first attempt.

In trial~2, the Stage~2--only model moved the gripper 320\,mm sideways
at grasp height (38--44\,mm). At this height, a finger can reach the
block before the gripper is centered over it. By the end of the move,
the block had shifted and rotated relative to the grid on the mat.
The gripper closed on empty space twice before grasping the block.

\input{figures__recovery-examples}
\FloatBarrier

Since block displacement varied across trials, we compared the target
height of the first sideways move after the pause. In \cref{fig:recovery}b,
that target was 42\,mm. The gripper rose to 176\,mm only after the first miss.

\etamodel{} set its first sideways target between 120 and 180\,mm in all five
trials (\cref{fig:all_recovery}). The Stage~2--only model chose a high
target twice (250 and 150\,mm) and a target near the table in the other
three trials (40--42\,mm). Both of its high targets followed an empty grasp
at the original location. \etamodel{} also raised the gripper in the three trials
where it had no such miss, which suggests that it approaches from above by
default rather than only after a failure.

\input{figures__recovery}
\FloatBarrier

\begin{table}[!ht]
\centering\tabfont
\renewcommand{\arraystretch}{1.12}
\caption{\textbf{Approach height and grasp attempts by trial.}
The height is the target of the first sideways move. A grasp attempt
is a command to close the gripper.}
\label{tab:recovery_trials}
\begin{tabular*}{\linewidth}{@{\extracolsep{\fill}}llccccc@{}}
\toprule
Model & Measure & Trial 1 & Trial 2 & Trial 3 & Trial 4 & Trial 5\\
\midrule
\etamodel{} & Target height (mm) & 140 & 140 & 120 & 180 & 120\\
 & Attempts at original location & 1 & 0 & 0 & 1 & 0\\
 & Attempts after moving sideways & 1 & 1 & 1 & 1 & 1\\
\midrule
Stage~2 only & Target height (mm) & 40 & 42 & 250 & 40 & 150\\
 & Attempts at original location & 0 & 0 & 1 & 1 & 1\\
 & Attempts after moving sideways & 1 & \textbf{3} & 1 & 1 & 1\\
\bottomrule
\end{tabular*}
\end{table}
\FloatBarrier

At the new location, \etamodel{} grasped the block on the first attempt in
all five trials and the Stage~2--only model did so in four
(\cref{tab:recovery_trials}). The only retries came from the trial
shown in \cref{fig:recovery}b. The other two approaches at grasp
height succeeded on the first attempt.

%% file: tables__hardware.tex
\begin{table}[ht]
\centering\small
\caption{\textbf{Franka results by task.} We report median calls, actions, queries and elapsed time across all attempts. Elapsed time includes pauses. Three interrupted runs count as failures with estimated durations.}
\label{tab:hardware}
\begin{tabular*}{\linewidth}{@{\extracolsep{\fill}}llcrrrr@{}}
\toprule
Task & Model & Success & Calls & Actions & Queries & Time (s) \\
\midrule
Blocks & Qwen Base & 0/10 & 120 & 20 & 1.5 & 485.7 \\
       & \etamodel{} & \textbf{10/10} & 11.5 & 6 & 4.5 & 116.1 \\
\addlinespace
Food & Qwen Base & 1/10 & 120 & 27.5 & 3.5 & 515.4 \\
     & \etamodel{} & \textbf{10/10} & 15 & 8.5 & 5 & 178.9 \\
\midrule
Sorting & \etamodel{} & 4/5 & 42 & 30 & 12 & 329.0 \\
Perturbation & \etamodel{} & 5/5 & 13 & 9 & 4 & 235.3 \\
\bottomrule
\end{tabular*}
\end{table}

%% file: figures__sorting.tex
\begin{figure}[!ht]
\centering
\begin{tikzpicture}[font=\chartfont,text=ink,inner sep=0pt]
\begin{scope}[shift={(0,3.56)}]
  \node[anchor=west] at (0,2.09){\panel{a}\enspace\panelname{Trial 2}};
  \node[anchor=west] at (0,1.54){Cubes $\rightarrow$ tray};
  \node[anchor=west] at (0,1.12){Cylinders $\rightarrow$ basket};
  \begin{scope}[shift={({3.09+3.22*0},0)}]
    \node[anchor=south west] at (0,0){\includegraphics[width=3.12cm,trim=270 0 262 120,clip]{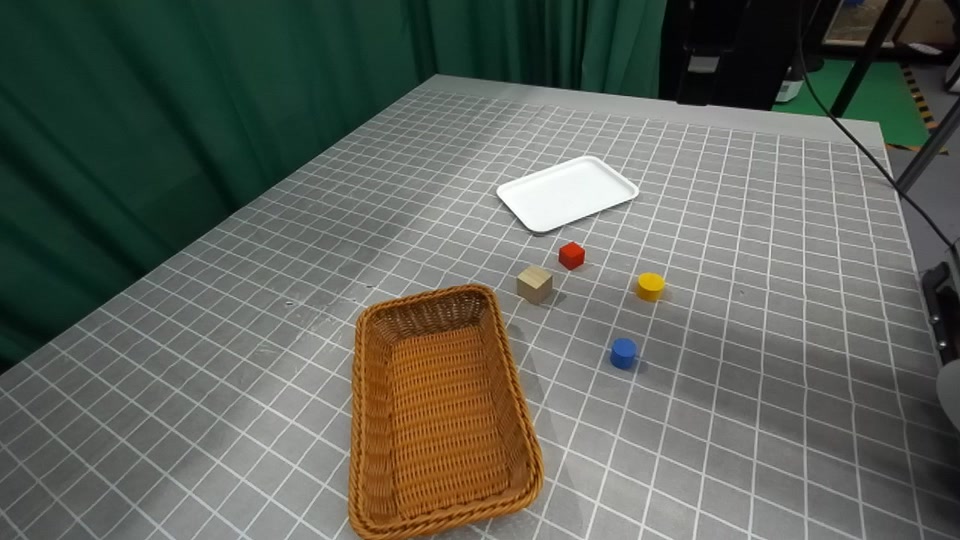}};
    \node at (1.56,-.24){Start};
    \draw[white,line width=.75pt,preaction={draw=deep,line width=1.55pt,opacity=.8}] ({(569-270)*3.12/428},{(420-255+120)*3.12/428}) circle[radius=1.85mm];
  \end{scope}
  \begin{scope}[shift={({3.09+3.22*1},0)}]
    \node[anchor=south west] at (0,0){\includegraphics[width=3.12cm,trim=270 0 262 120,clip]{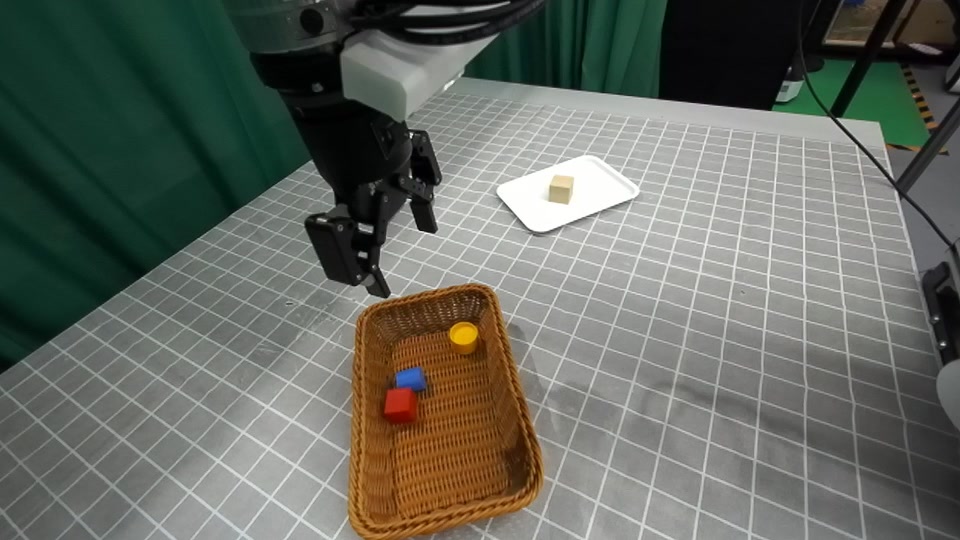}};
    \node at (1.56,-.24){\textbf{\color{ochre}Red cube: wrong place}};
    \draw[white,line width=.75pt,preaction={draw=deep,line width=1.55pt,opacity=.8}] ({(397-270)*3.12/428},{(420-405+120)*3.12/428}) circle[radius=1.85mm];
  \end{scope}
  \begin{scope}[shift={({3.09+3.22*2},0)}]
    \node[anchor=south west] at (0,0){\includegraphics[width=3.12cm,trim=270 0 262 120,clip]{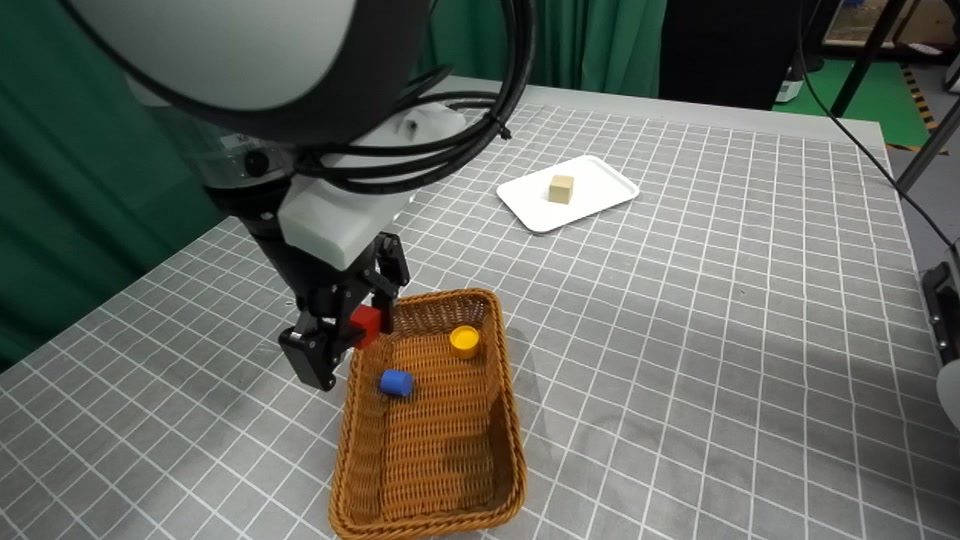}};
    \node at (1.56,-.24){Takes it back out};
    \draw[white,line width=.75pt,preaction={draw=deep,line width=1.55pt,opacity=.8}] ({(364-270)*3.12/428},{(420-323+120)*3.12/428}) circle[radius=1.85mm];
  \end{scope}
  \begin{scope}[shift={({3.09+3.22*3},0)}]
    \node[anchor=south west] at (0,0){\includegraphics[width=3.12cm,trim=270 0 262 120,clip]{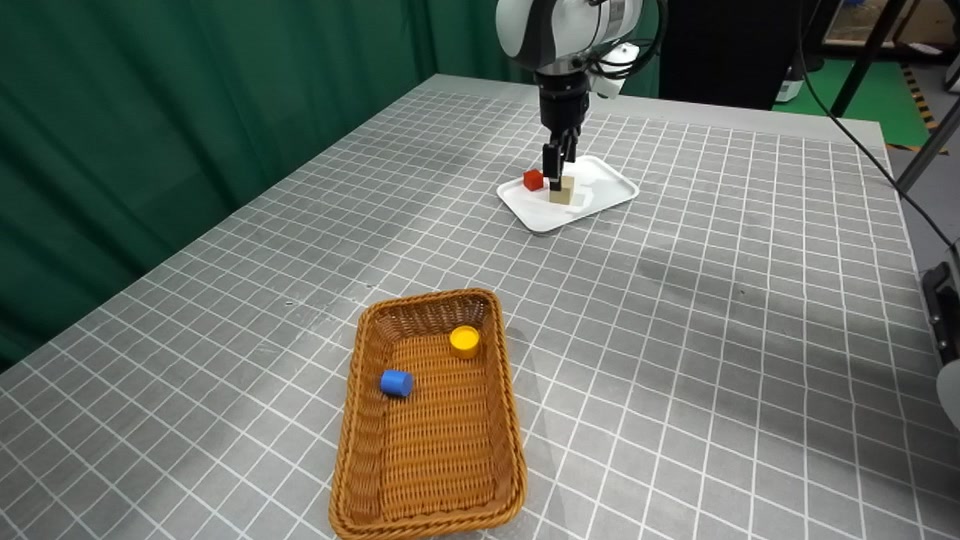}};
    \node at (1.56,-.24){\textbf{\color{tealink}Red cube in the tray}};
    \draw[white,line width=.75pt,preaction={draw=deep,line width=1.55pt,opacity=.8}] ({(533-270)*3.12/428},{(420-181+120)*3.12/428}) circle[radius=1.85mm];
  \end{scope}
\end{scope}
\begin{scope}[shift={(0,0)}]
  \node[anchor=west] at (0,2.09){\panel{b}\enspace\panelname{Trial 3}};
  \node[anchor=west] at (0,1.54){Cubes $\rightarrow$ basket};
  \node[anchor=west] at (0,1.12){Cylinders $\rightarrow$ tray};
  \begin{scope}[shift={({3.09+3.22*0},0)}]
    \node[anchor=south west] at (0,0){\includegraphics[width=3.12cm,trim=278 92 254 28,clip]{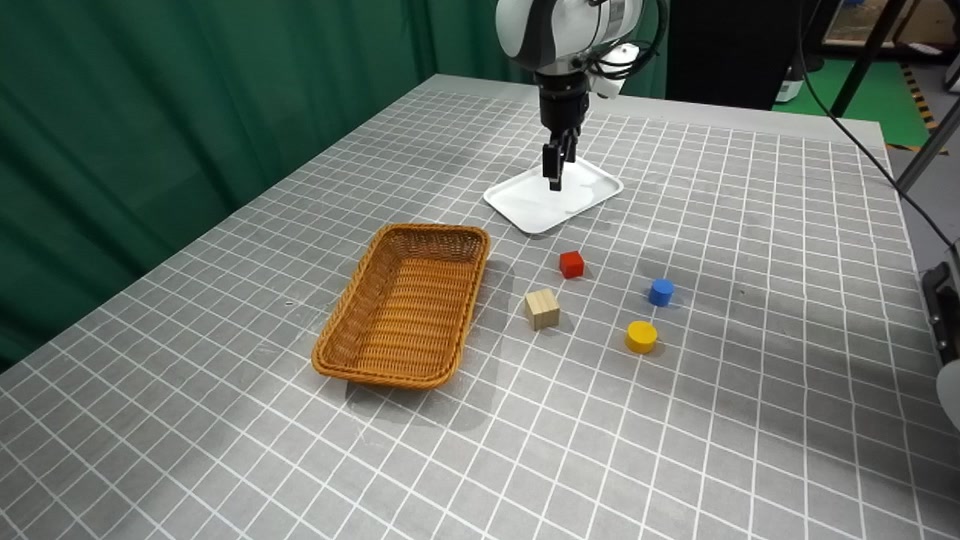}};
    \node at (1.56,-.24){Start};
    \draw[white,line width=.75pt,preaction={draw=deep,line width=1.55pt,opacity=.8}] ({(572-278)*3.12/428},{(420-264+28)*3.12/428}) circle[radius=1.85mm];
  \end{scope}
  \begin{scope}[shift={({3.09+3.22*1},0)}]
    \node[anchor=south west] at (0,0){\includegraphics[width=3.12cm,trim=278 92 254 28,clip]{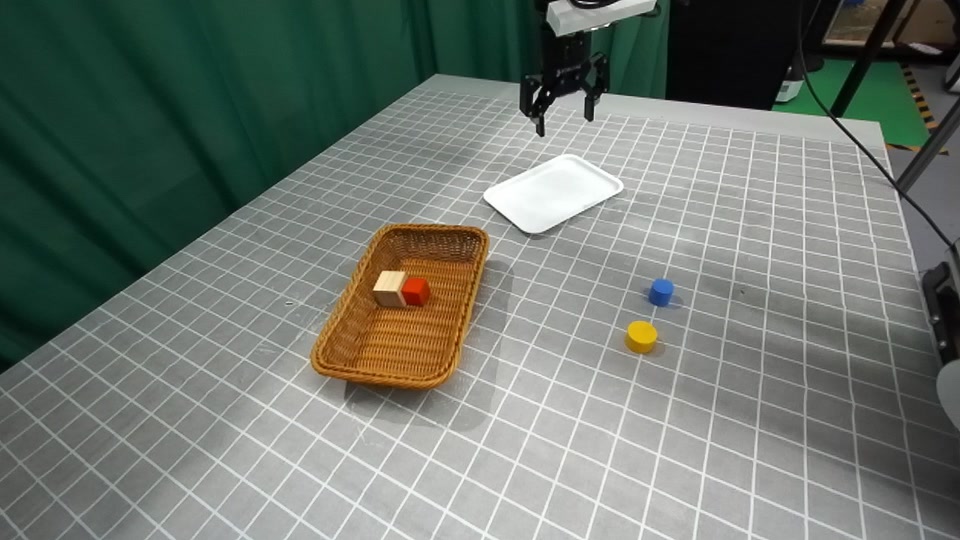}};
    \node at (1.56,-.24){\textbf{\color{tealink}Red cube: right place}};
    \draw[white,line width=.75pt,preaction={draw=deep,line width=1.55pt,opacity=.8}] ({(415-278)*3.12/428},{(420-291+28)*3.12/428}) circle[radius=1.85mm];
  \end{scope}
  \begin{scope}[shift={({3.09+3.22*2},0)}]
    \node[anchor=south west] at (0,0){\includegraphics[width=3.12cm,trim=278 92 254 28,clip]{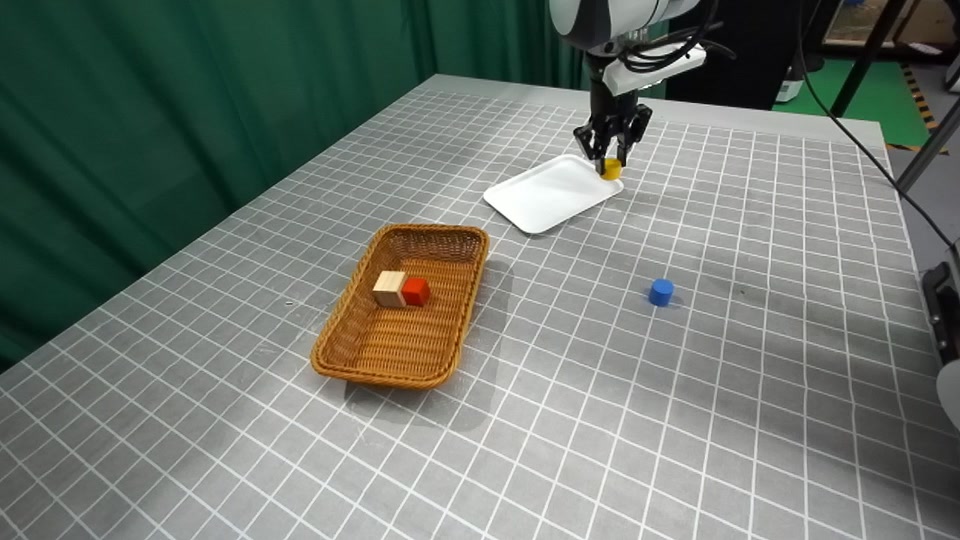}};
    \node at (1.56,-.24){Leaves it, moves on};
    \draw[white,line width=.75pt,preaction={draw=deep,line width=1.55pt,opacity=.8}] ({(415-278)*3.12/428},{(420-291+28)*3.12/428}) circle[radius=1.85mm];
  \end{scope}
  \begin{scope}[shift={({3.09+3.22*3},0)}]
    \node[anchor=south west] at (0,0){\includegraphics[width=3.12cm,trim=278 92 254 28,clip]{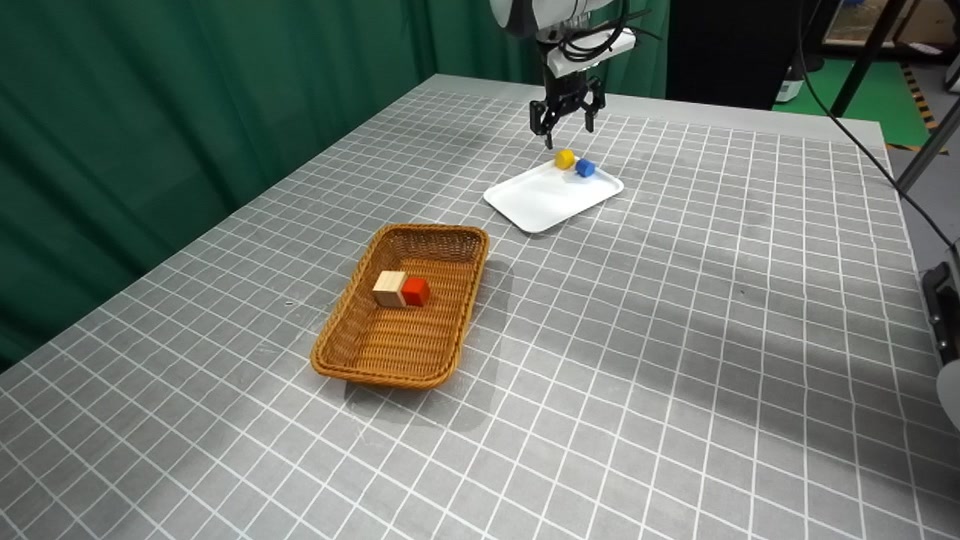}};
    \node at (1.56,-.24){\textbf{\color{tealink}All four sorted}};
    \draw[white,line width=.75pt,preaction={draw=deep,line width=1.55pt,opacity=.8}] ({(415-278)*3.12/428},{(420-291+28)*3.12/428}) circle[radius=1.85mm];
  \end{scope}
\end{scope}
\end{tikzpicture}
\caption{\textbf{Sorting the same objects under two instructions.}
In trial~2, \etamodel{} retrieves the red cube (circled) from the basket and places it in the tray.
In trial~3, the basket is the correct destination, so \etamodel{} leaves the cube there and moves on to the cylinders.}
\label{fig:sorting}
\end{figure}

%% file: figures__recovery-examples.tex
\begin{figure}[!ht]
\centering
\begin{tikzpicture}[font=\chartfont,text=ink,inner sep=0pt]
\begin{scope}[shift={(0,4.13)}]
  \node[anchor=west] at (0,3.53){\panel{a}\enspace\panelname{\etamodel, trial 3}};
  \node[anchor=south west] at (0,.39){\includegraphics[width=3.58cm,trim=555 182 275 178,clip]{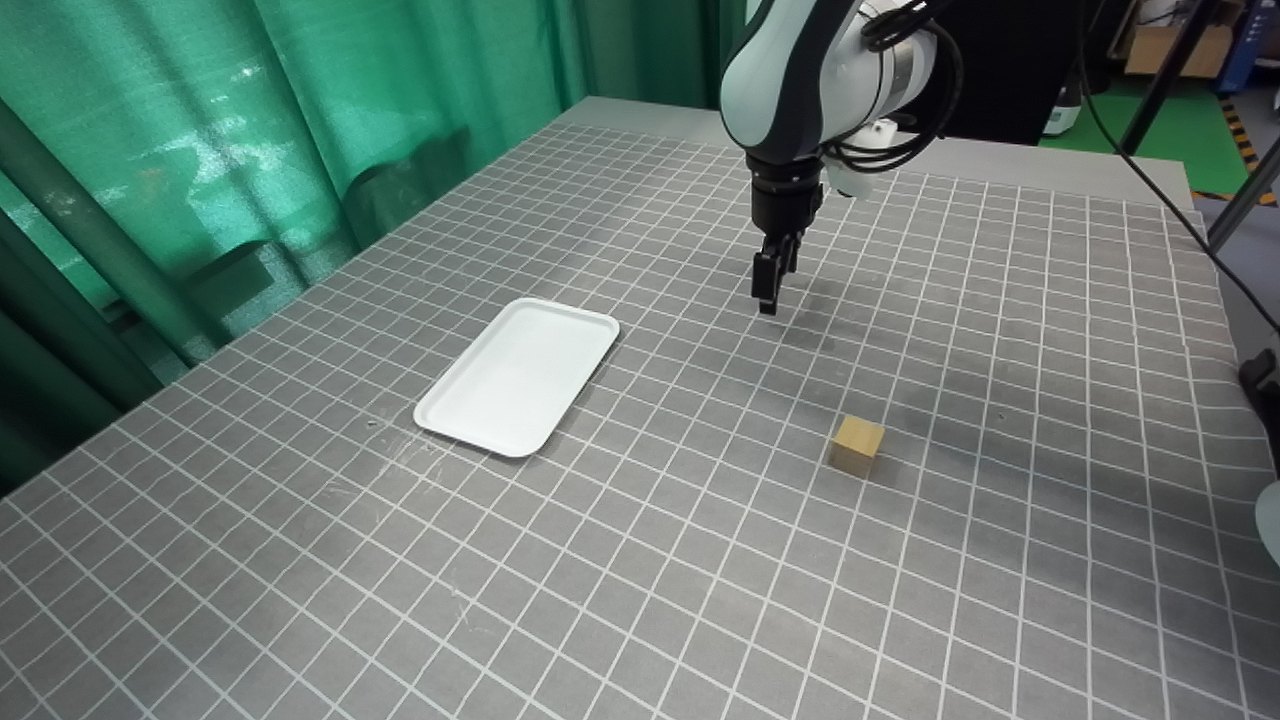}};
  \node[anchor=west] at (0,.12){After the pause};
  \node[anchor=south west] at (3.68,.39){\includegraphics[width=3.58cm,trim=555 182 275 178,clip]{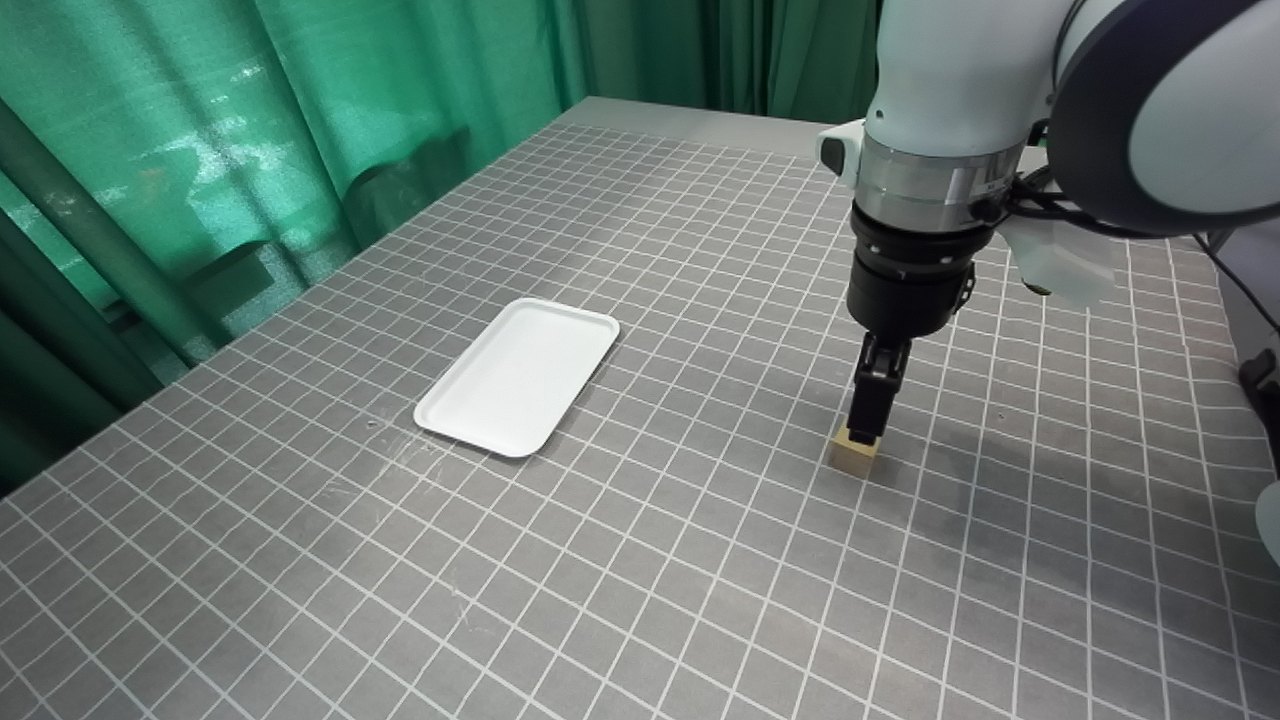}};
  \node[anchor=west] at (3.68,.12){Raised to 116\,mm};
  \node[anchor=south west] at (7.36,.39){\includegraphics[width=3.58cm,trim=555 182 275 178,clip]{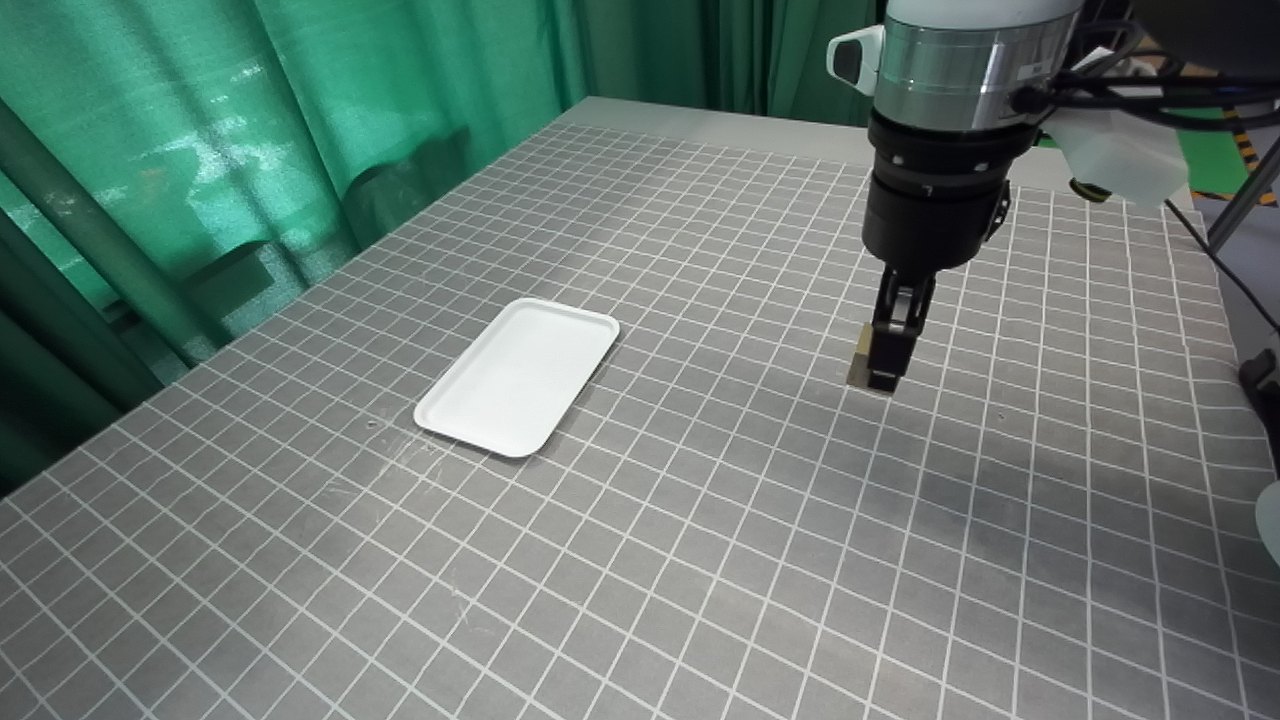}};
  \node[anchor=west] at (7.36,.12){Block lifted};
  \node[anchor=west,font=\chartfont\bfseries,text=tealink] at (11.36,3.53){First sideways move};
  \node[anchor=west,font=\tickfont,text=muted] at (11.36,3.01){Gripper height (mm)};
  \node[font=\tickfont,text=muted] at (13.87,.12){Horizontal travel (mm)};
\end{scope}
\begin{scope}[shift={(0,0)}]
  \node[anchor=west] at (0,3.53){\panel{b}\enspace\panelname{Stage 2 only, trial 2}};
  \node[anchor=south west] at (0,.39){\includegraphics[width=3.58cm,trim=470 65 360 295,clip]{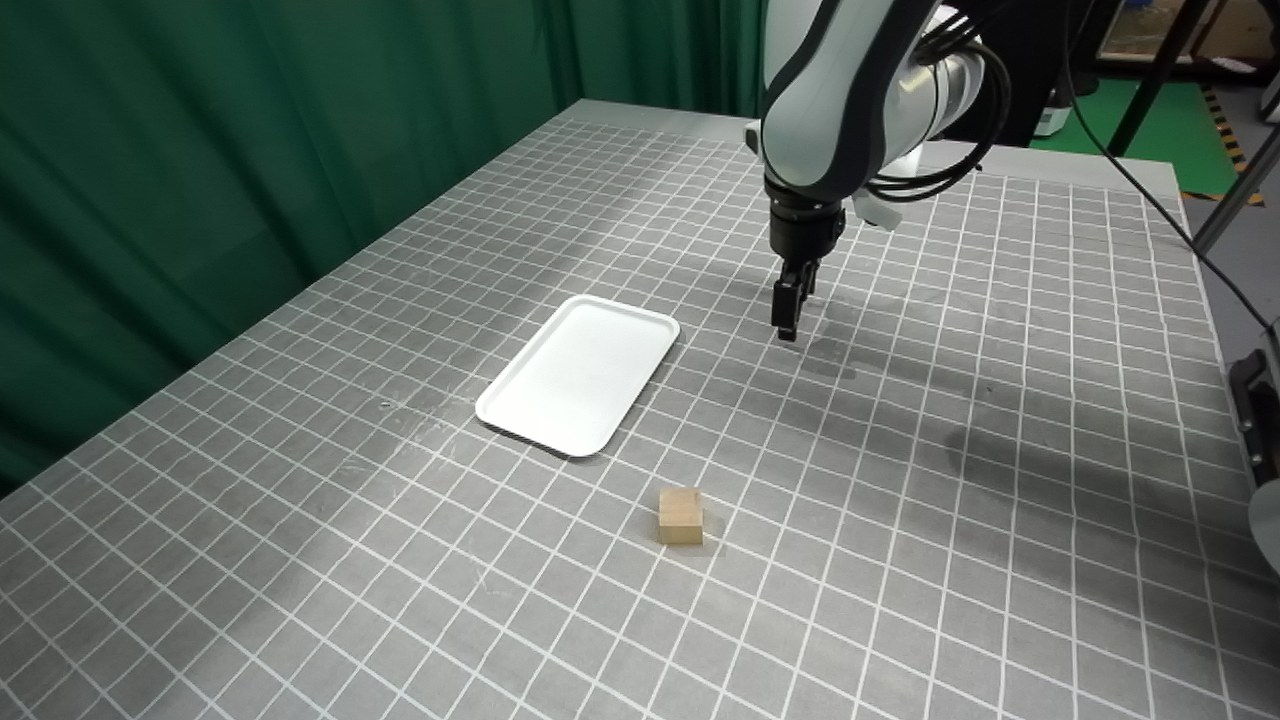}};
  \node[anchor=west] at (0,.12){After the pause};
  \begin{scope}[shift={(3.68,.39)}]
    \node[anchor=south west] at (0,0)
      {\includegraphics[width=3.58cm,trim=550 78 505 462,clip]{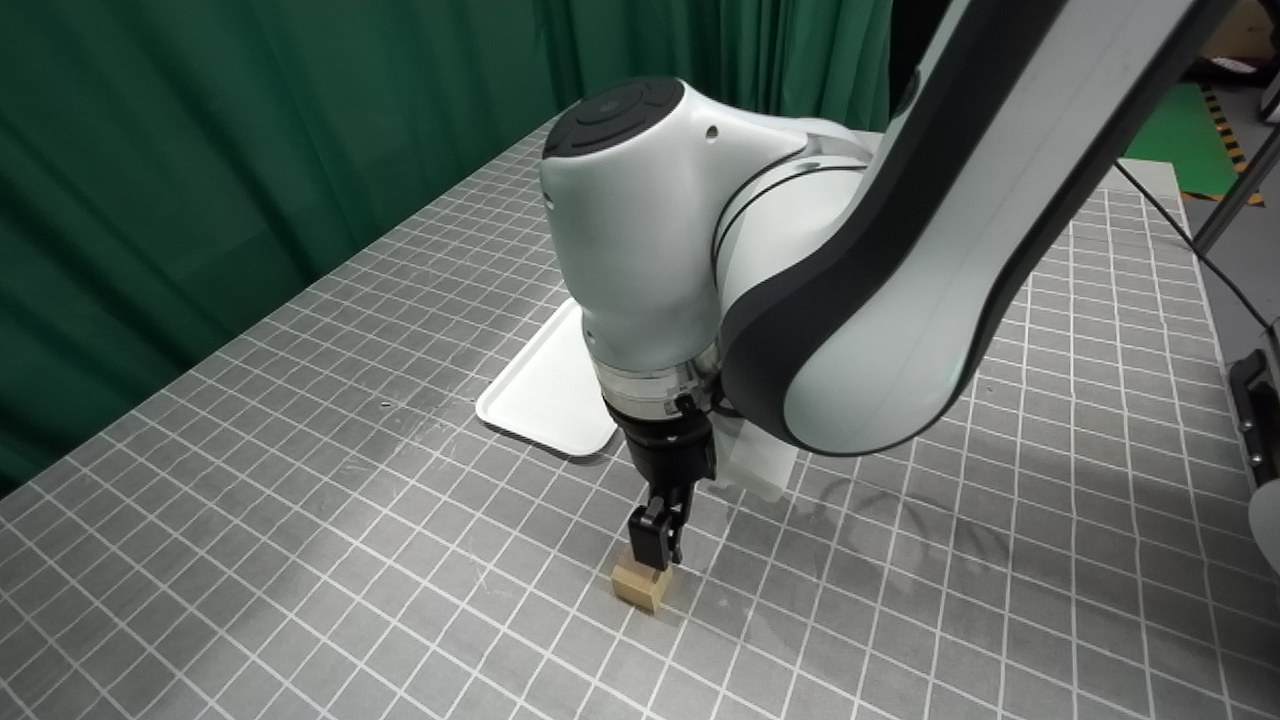}};
    \begin{scope}[x=.0159111cm,y=-.0159111cm,shift={(0,-180)}]
      \begin{scope}
        \clip[rounded corners=1pt] (109,26) rectangle (152,83);
        \node[anchor=north west,opacity=.32] at (0,0)
          {\includegraphics[width=3.58cm,trim=550 78 505 462,clip]{figures__recovery__stage2-r02-f002.jpg}};
      \end{scope}
      \draw[white,dash pattern=on 2.3pt off 1.5pt,line width=.85pt,
         rounded corners=1pt,preaction={draw=deep,line width=1.55pt,opacity=.65}]
         (109,26) rectangle (152,83);
      \draw[draw=white,line width=1.25pt,-{Stealth[length=5.2pt,width=5.6pt]},
         preaction={draw=deep,line width=2.8pt,-{Stealth[length=6.4pt,width=7.6pt]}}]
         (162,55) to[out=-65,in=12] (123,128);
    \end{scope}
  \end{scope}
  \node[anchor=west] at (3.68,.12){Block shifted};
  \node[anchor=south west] at (7.36,.39){\includegraphics[width=3.58cm,trim=470 65 360 295,clip]{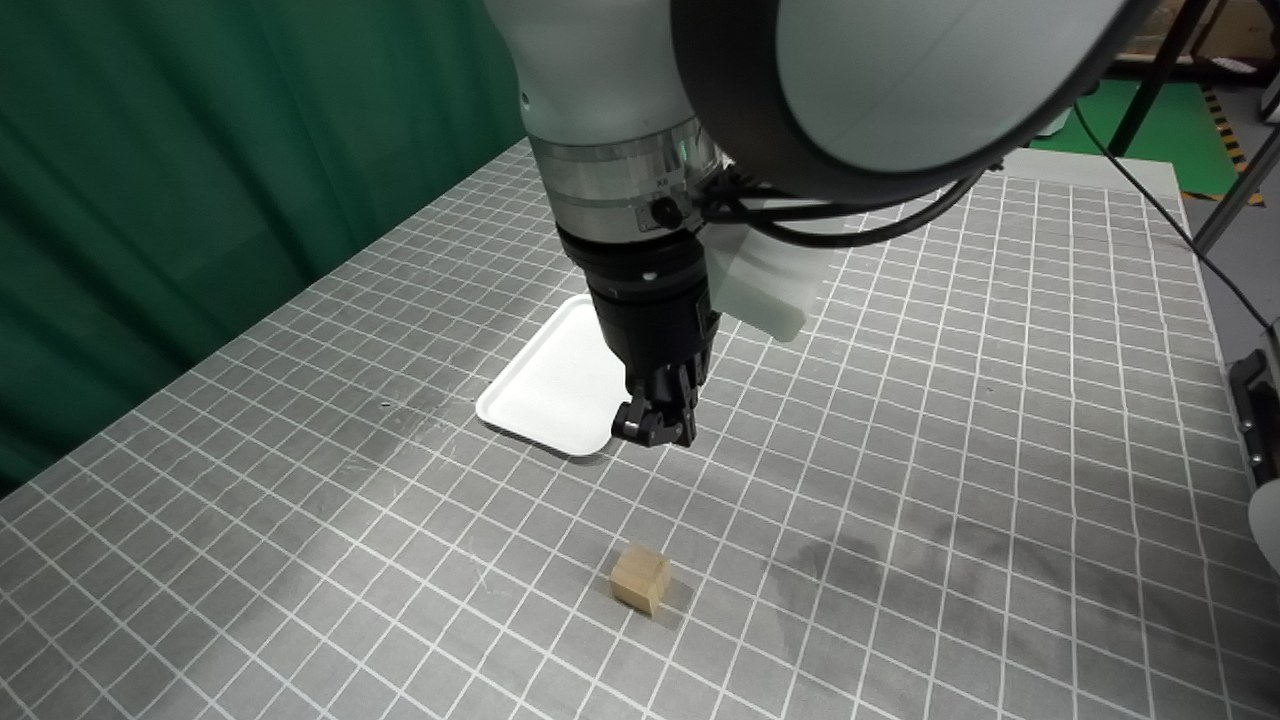}};
  \node[anchor=west] at (7.36,.12){Empty on first lift};
  \node[anchor=west,font=\chartfont\bfseries,text=ochre] at (11.36,3.53){First sideways move};
  \node[anchor=west,font=\tickfont,text=muted] at (11.36,3.01){Gripper height (mm)};
  \node[font=\tickfont,text=muted] at (13.87,.12){Horizontal travel (mm)};
\end{scope}
\newcommand{\examplepath}[3]{%
  \begin{scope}[shift={(12.02,#1)},x=.01125cm,y=.013cm]
  \foreach \z in {0,60,120}{
    \draw[grid] (0,\z)--(320,\z);
    \node[left=3pt,font=\tickfont,text=muted] at (0,\z){\z};}
  \draw[muted!70] (0,144)--(0,0)--(320,0);
  \foreach \d in {0,160,320}{
    \draw[muted!70] (\d,0)--(\d,-4);
    \node[below=3pt,font=\tickfont,text=muted] at (\d,0){\d};}
  \draw[#2,line width=1.65pt,line join=round,line cap=round] plot coordinates {#3};
  \end{scope}}
\newcommand{\recovery}[8]{%
  \ifnum#1=0 \ifnum#2=3 \examplepath{4.94}{tealink}{#6}\fi
  \else \ifnum#2=2 \examplepath{.81}{ochre}{#6}\fi \fi}
\input{figures__recovery-data}
\end{tikzpicture}
\caption{\textbf{Two approaches to a displaced block.}
The plots track gripper height during the first sideways move.
\etamodel{} raises the gripper as it moves toward the block (\textbf{a}). The Stage~2--only model keeps it at grasp height (\textbf{b}).
In the $2\times$ close-up, the arrow runs from the original outline to the block about 20 seconds later.}
\label{fig:recovery}
\end{figure}

%% file: figures__recovery.tex
\begin{figure}[!ht]
\centering
\begin{tikzpicture}[font=\chartfont,text=ink]
\newcommand{\recovery}[8]{%
\def\pathcolor{tealink}%
\ifnum#1=1 \def\pathcolor{ochre}\fi
\begin{scope}[shift={({2.96*(#2-1)},{-3.67*#1})},x=.00502cm,y=.0105cm]
\fill[paperblue] (0,0) rectangle (500,100);
\draw[grid] (0,250)--(500,250);
\draw[muted!35] (0,200)--(500,200);
\draw[muted!75,densely dashed] (0,100)--(500,100);
\draw[muted!65] (0,260)--(0,0)--(500,0);
\ifnum#2=1
 \foreach \h in {0,100,200}{\node[left,inner sep=2pt,text=muted] at (0,\h) {\h};}
\fi
\ifnum#1=0
 \node[above,font=\chartfont] at (250,265) {Trial #2};
\else
 \foreach \d in {0,200,400}{\draw[muted!65] (\d,0)--(\d,-8); \node[below,inner sep=2pt,text=muted] at (\d,-8){\d};}
\fi
\if\relax\detokenize{#5}\relax\else
  \draw[slate,line width=1pt,line join=round] plot coordinates {#5};
\fi
\draw[slate,line width=1pt,line join=round] plot coordinates {#7};
\draw[\pathcolor,line width=1.5pt,line join=round] plot coordinates {#6} coordinate (sideend);
\ifnum#8<100
  \node[above,inner sep=2.5pt] at ($#3!.5!(sideend)$) {\textbf{#8}};
\else
  \node[anchor=south west,inner sep=1.5pt] at (sideend) {\textbf{#8}};
\fi
\draw[deep,fill=white,line width=.85pt] #3 circle[radius=1.8pt];
\fill[deep] #4 circle[radius=2pt];
\end{scope}}
\node[anchor=west,font=\chartfont\bfseries] at (-.55,3.66) {\etamodel};
\node[anchor=west,font=\chartfont\bfseries] at (-.55,-.47) {Stage~2 only};
\begin{scope}[shift={(0,3.66)},inner sep=0pt]
\draw[tealink,line width=1.5pt] (1.4,0)--(1.76,0);
\draw[ochre,line width=1.5pt] (1.82,0)--(2.18,0);
\node[anchor=west] at (2.3,0) {First sideways move};
\draw[slate,line width=1pt] (5.5,0)--(5.86,0);
\node[anchor=west] at (5.98,0) {Other motions};
\draw[deep,fill=white,line width=.85pt] (8.45,0) circle[radius=1.8pt];
\node[anchor=west] at (8.62,0) {Start};
\draw[ink,line width=1.1pt] (9.73,-.07)--(9.87,.07) (9.73,.07)--(9.87,-.07);
\node[anchor=west] at (9.99,0) {Empty grasp};
\fill[deep] (12.2,0) circle[radius=2pt];
\node[anchor=west] at (12.37,0) {Successful grasp};
\end{scope}
\node[rotate=90] at (-1.14,-.46) {Gripper height $z$ (mm)};
\node at (7.17,-4.51) {Horizontal displacement from the starting position (mm)};
\input{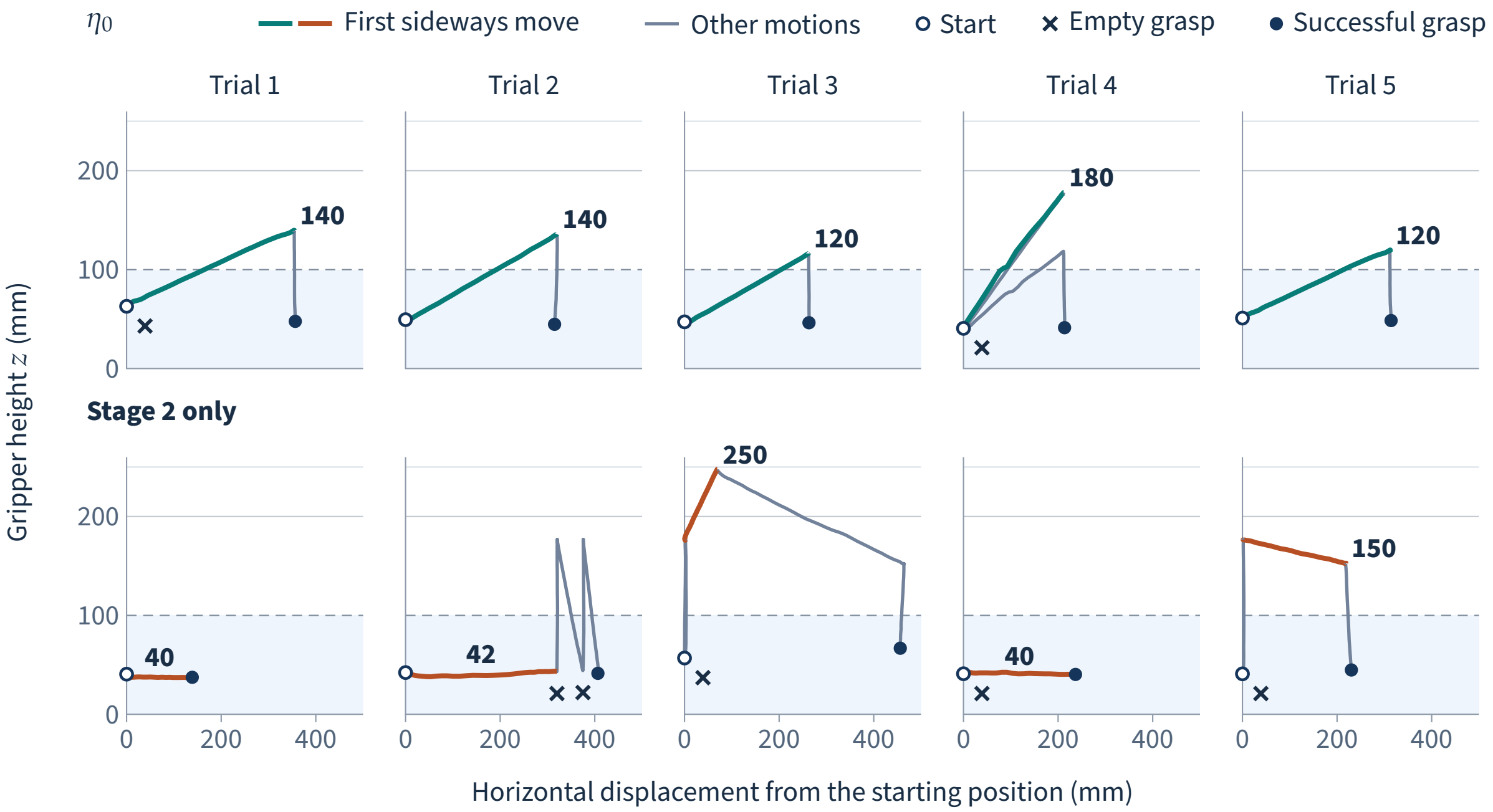}
\foreach \m/\t/\px/\pz in {0/1/39/43,0/4/39/21,1/2/320/21,1/2/375/22,1/3/39/37,1/4/39/21,1/5/39/21}{
  \begin{scope}[shift={({2.96*(\t-1)+.00502*\px},{-3.67*\m+.0105*\pz})}]
    \draw[ink,line width=1.1pt] (-.07,-.07)--(.07,.07) (-.07,.07)--(.07,-.07);
  \end{scope}}
\end{tikzpicture}
\caption{\textbf{Gripper paths after the block was moved.}
Teal (\etamodel) and orange (Stage~2 only) highlight the first sideways move, labeled
with its target height in mm. The open circle marks the first observation after
the pause, crosses mark empty grasps and the filled circle marks
the successful grasp. The horizontal axis measures planar distance from
the gripper's starting position. Shading indicates $z<100$\,mm in the robot base frame.
The two rows show separate trials with different block displacements.}
\label{fig:all_recovery}
\end{figure}

%% file: drafts__piper_deployment.tex
\subsection{Zero-shot transfer to an unseen dual-arm embodiment}
\label{sec:piper-zero-shot}
The Piper tasks
cover long-horizon bimanual coordination, deformable-object manipulation
and articulated-object manipulation.

\textbf{Long-horizon cooking task.}
We asked \etamodel{} to lift two objects together and place them in a shared
tray in a specified order (\cref{fig:piper-cooking}). The left arm held
the bone-shaped toy while the right arm placed the purple sweet potato
replica in the tray and withdrew. The left arm then placed the toy
beside it. The execution log spans 879.7 seconds and records 32 model
calls, 15 actions and 14 visual queries.

\textbf{Garment folding.}
We asked the robot to bring both cuffs to the hem, fold the lower half
of the shirt upward with both arms and then fold the shirt from left to
right. The right arm lifted one cuff and laid it across the shirt
(\cref{fig:piper-cuff}). A later grasp shifted the shirt before the
robot could place the second cuff or begin the upward fold.

\textbf{Drawer storage.}
We asked the robot to open the top drawer, put a pen inside and close
the drawer. The left arm grasped the handle and pulled the drawer open
along its rails (\cref{fig:piper-drawer}). In subsequent attempts, the
right gripper failed to lift the pen. The drawer remained open.
Appendix~\ref{app:piper-failures} examines these failures alongside
two further cases involving sleeve removal and disc insertion.

\input{drafts__piper_demos}

%% file: drafts__piper_demos.tex
\definecolor{markyellow}{HTML}{FFD84D}
\begin{figure}[!ht]
\centering
\begin{tikzpicture}[font=\chartfont,text=ink,inner sep=0pt,
  photo ring/.style={draw=#1,line width=.75pt,preaction={draw=deep,line width=1.55pt,opacity=.8}}]
\draw[deep,line width=.9pt] (.1,.26) circle[radius=.09];
\node[anchor=west] at (.3,.26){bone-shaped toy, left arm};
\draw[photo ring=markyellow] (4.1,.26) circle[radius=.09];
\node[anchor=west] at (4.3,.26){sweet potato, right arm};
\begin{scope}[shift={({5.37*mod(1-1,3)},{-2.92*floor((1-1)/3)})}]
  \node[anchor=north west] at (0,0){\includegraphics[trim=102 114 38 228,clip,width=5.26cm]{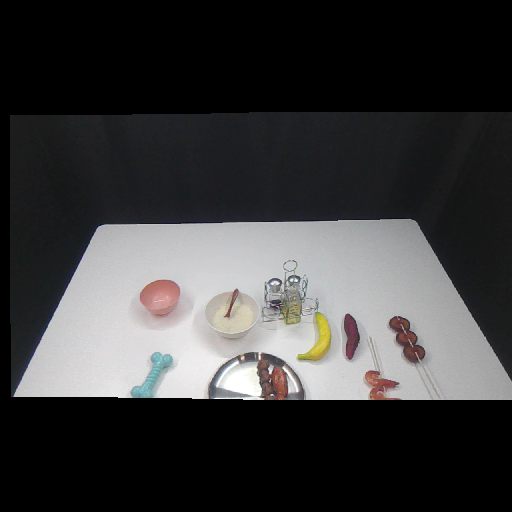}};
  \node at (2.63,-2.65){\panel{1}\enspace Start};
\end{scope}
\begin{scope}[shift={({5.37*mod(2-1,3)},{-2.92*floor((2-1)/3)})}]
  \node[anchor=north west] at (0,0){\includegraphics[trim=102 114 38 228,clip,width=5.26cm]{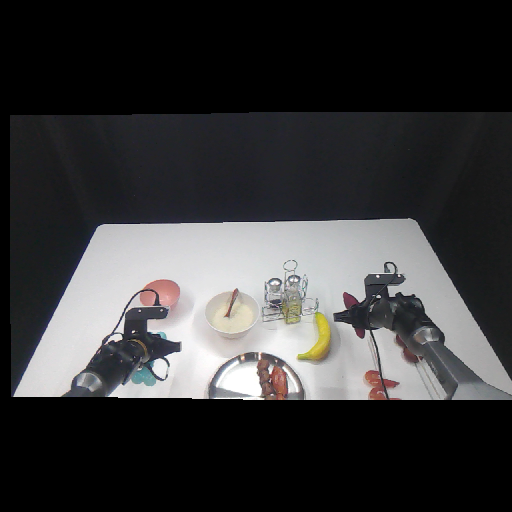}};
  \node at (2.63,-2.65){\panel{2}\enspace Both arms lift};
\end{scope}
\begin{scope}[shift={({5.37*mod(3-1,3)},{-2.92*floor((3-1)/3)})}]
  \node[anchor=north west] at (0,0){\includegraphics[trim=102 114 38 228,clip,width=5.26cm]{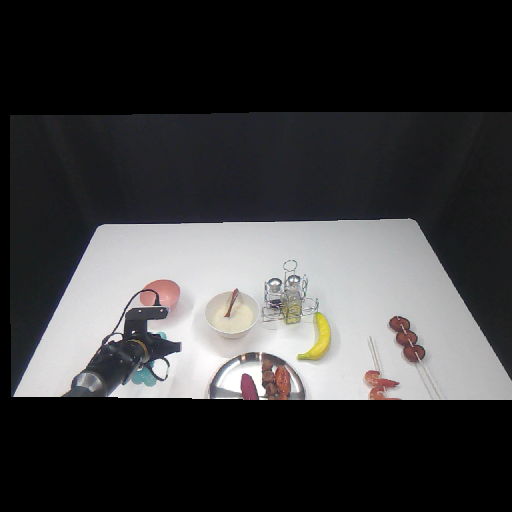}};
  \node at (2.63,-2.65){\panel{3}\enspace Right arm places first};
\end{scope}
\begin{scope}[shift={({5.37*mod(4-1,3)},{-2.92*floor((4-1)/3)})}]
  \node[anchor=north west] at (0,0){\includegraphics[trim=102 114 38 228,clip,width=5.26cm]{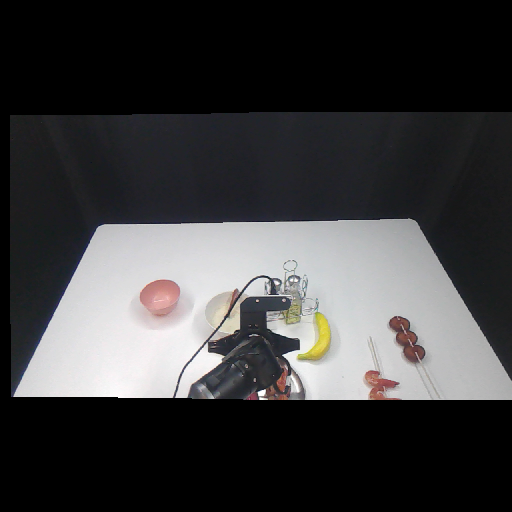}};
  \node at (2.63,-2.65){\panel{4}\enspace Left arm moves in};
\end{scope}
\begin{scope}[shift={({5.37*mod(5-1,3)},{-2.92*floor((5-1)/3)})}]
  \node[anchor=north west] at (0,0){\includegraphics[trim=102 114 38 228,clip,width=5.26cm]{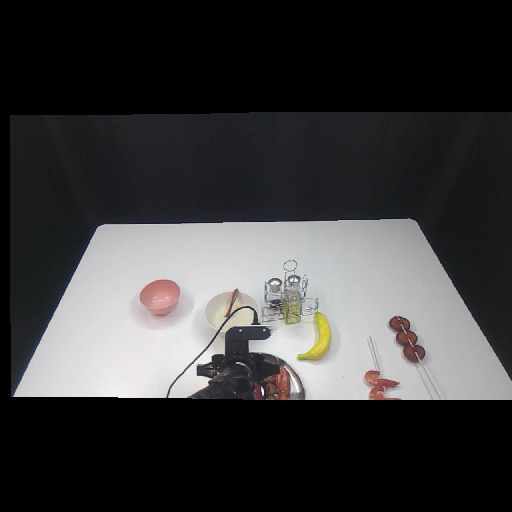}};
  \node at (2.63,-2.65){\panel{5}\enspace Left arm releases};
\end{scope}
\begin{scope}[shift={({5.37*mod(6-1,3)},{-2.92*floor((6-1)/3)})}]
  \node[anchor=north west] at (0,0){\includegraphics[trim=102 114 38 228,clip,width=5.26cm]{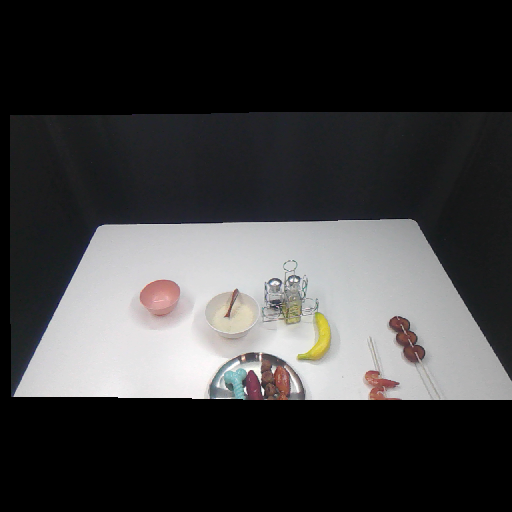}};
  \node at (2.63,-2.65){\panel{6}\enspace Both toys in the tray};
\end{scope}
\foreach \k/\px/\py/\r/\tone in {1/154/374/22/white,1/352/336/18/markyellow,2/146/372/19/white,2/350/312/19/markyellow,
  3/145/372/19/white,3/247/387/11/markyellow,6/231/382/15/white,6/247/387/11/markyellow}{
  \draw[photo ring=\tone] ({5.37*mod(\k-1,3)+(\px-102)*5.26/372},{-2.92*floor((\k-1)/3)+(228-\py)*5.26/372}) circle[radius={\r*5.26/372}];}
\end{tikzpicture}
\caption{\textbf{Long-horizon cooking task.} Both arms lift their objects together. The right arm places the sweet potato (yellow) and clears the tray. The left arm waits, then places the bone-shaped toy (white).}
\label{fig:piper-cooking}
\par\medskip\nextfloat
\begin{tikzpicture}[font=\chartfont,text=ink,inner sep=0pt,
  photo ring/.style={draw=#1,line width=.75pt,preaction={draw=deep,line width=1.55pt,opacity=.8}}]
\begin{scope}[shift={({4.03*(1-1)},0)}]
  \node[anchor=north west] at (0,0){\includegraphics[trim=96 114 0 122,clip,width=3.91cm]{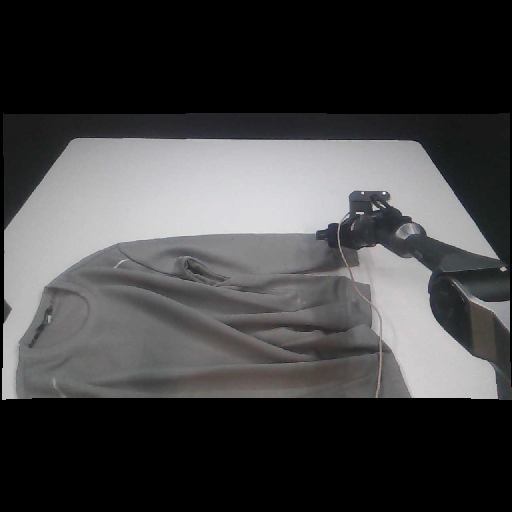}};
  \node at (1.955,-2.84){Reaches the cuff};
\end{scope}
\begin{scope}[shift={({4.03*(2-1)},0)}]
  \node[anchor=north west] at (0,0){\includegraphics[trim=96 114 0 122,clip,width=3.91cm]{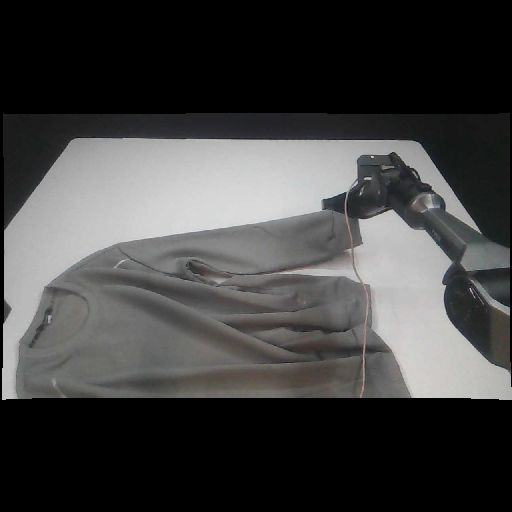}};
  \node at (1.955,-2.84){Lifts it};
\end{scope}
\begin{scope}[shift={({4.03*(3-1)},0)}]
  \node[anchor=north west] at (0,0){\includegraphics[trim=96 114 0 122,clip,width=3.91cm]{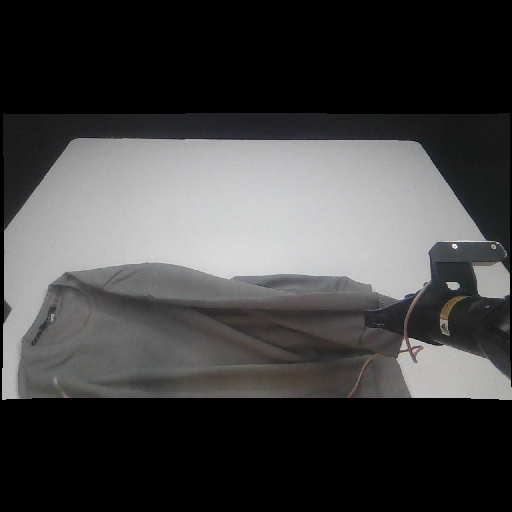}};
  \node at (1.955,-2.84){Lays it across the shirt};
\end{scope}
\begin{scope}[shift={({4.03*(4-1)},0)}]
  \node[anchor=north west] at (0,0){\includegraphics[trim=96 114 0 122,clip,width=3.91cm]{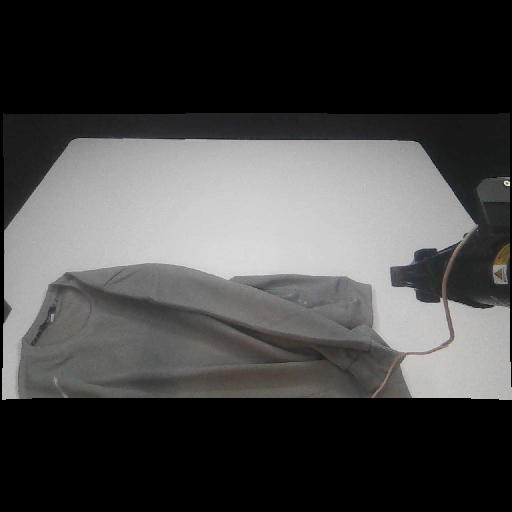}};
  \node at (1.955,-2.84){\textbf{\color{tealink}First cuff stays in place}};
\end{scope}
\foreach \k/\px/\py/\r/\tone in {1/334/236/23/white,2/345/222/25/white,3/366/306/25/white,4/350/300/26/white}{
  \draw[photo ring=\tone] ({4.03*(\k-1)+(\px-96)*3.91/416},{(122-\py)*3.91/416}) circle[radius={\r*3.91/416}];}
\end{tikzpicture}
\caption{\textbf{Folding a sleeve.} The right arm lifts the cuff (circled) and lays it across the shirt. The cuff stays there after the gripper releases it and withdraws.}
\label{fig:piper-cuff}
\par\medskip\nextfloat
\begin{tikzpicture}[font=\chartfont,text=ink,inner sep=0pt,
  photo ring/.style={draw=#1,line width=.75pt,preaction={draw=deep,line width=1.55pt,opacity=.8}}]
\begin{scope}[shift={({4.03*(1-1)},0)}]
  \node[anchor=north west] at (0,0){\includegraphics[trim=96 114 0 122,clip,width=3.91cm]{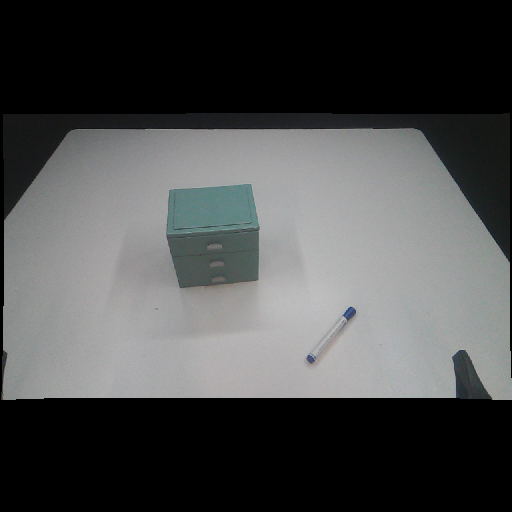}};
  \node at (1.955,-2.84){Drawer closed};
\end{scope}
\begin{scope}[shift={({4.03*(2-1)},0)}]
  \node[anchor=north west] at (0,0){\includegraphics[trim=96 114 0 122,clip,width=3.91cm]{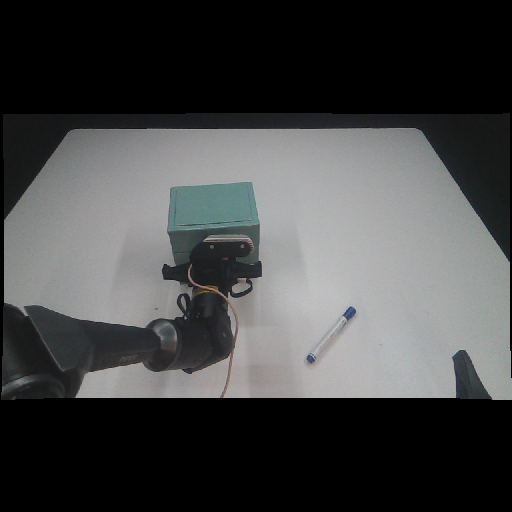}};
  \node at (1.955,-2.84){Left arm grips handle};
\end{scope}
\begin{scope}[shift={({4.03*(3-1)},0)}]
  \node[anchor=north west] at (0,0){\includegraphics[trim=96 114 0 122,clip,width=3.91cm]{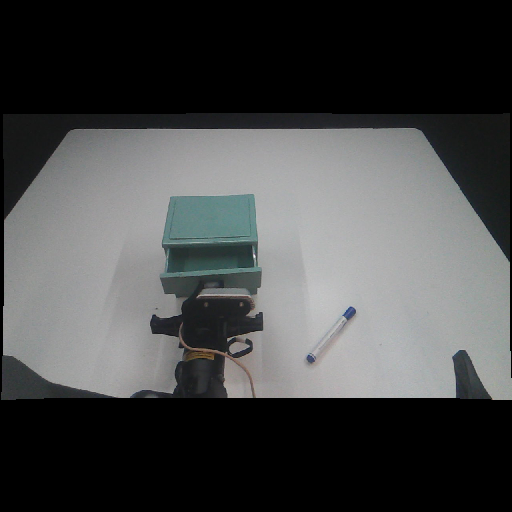}};
  \node at (1.955,-2.84){\textbf{\color{tealink}Drawer open}};
\end{scope}
\begin{scope}[shift={({4.03*(4-1)},0)}]
  \node[anchor=north west] at (0,0){\includegraphics[trim=96 114 0 122,clip,width=3.91cm]{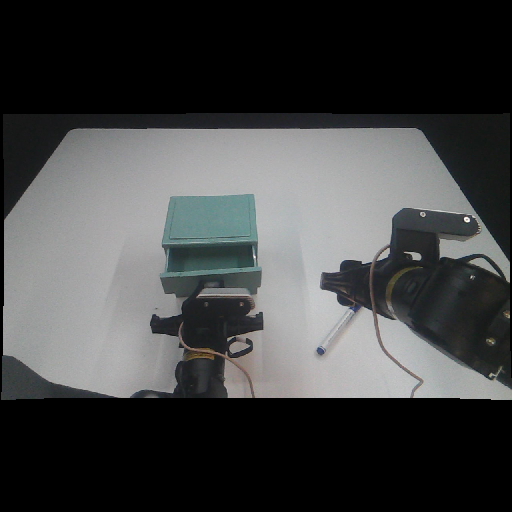}};
  \node at (1.955,-2.84){Right arm nears the pen};
\end{scope}
\foreach \k/\px/\py/\r/\tone in {1/216/243/18/white,1/330/336/28/markyellow,2/208/250/25/white,3/211/262/32/white,4/335/334/24/markyellow}{
  \draw[photo ring=\tone] ({4.03*(\k-1)+(\px-96)*3.91/416},{(122-\py)*3.91/416}) circle[radius={\r*3.91/416}];}
\end{tikzpicture}
\caption{\textbf{Opening the top drawer.} The left arm pulls the drawer (white) open. The pen (yellow) remains on the table as the right arm approaches.}
\label{fig:piper-drawer}
\end{figure}

%% file: extended__context.tex
\subsection{One-shot skill transfer on a physical robot}\label{sec:context}
Flower arrangement and whiteboard writing were rare in our robot training
data. To test one-shot skill transfer, we gave \etamodel{}
images and the action trajectory from one demonstration per task and kept its weights
fixed (\cref{fig:oneshot}). We ran these experiments separately from the
30 trials in \cref{tab:hardware}.

\input{figures__oneshot}

When we first asked \etamodel{} to put a flower in a vase, it laid the
flower across the opening. We then showed it a demonstration in which
the gripper held a flower by a thick white sleeve and lowered the stem
into the vase. The flower in the test scene had no sleeve, so \etamodel{}
grasped the bare stem just below the bloom, turned the stem downward
and guided its tip into the vase before releasing it.

For the writing task, we showed \etamodel{} how the arm wrote the digit 2
and asked it to write \textsc{ETA}. The demonstration showed how to
bring the marker into contact with the board and move its tip along
the surface. To form the three letters, \etamodel{} had to lift the marker
between letters and position each one relative to the last. After
drawing the E, the T and both sloping strokes of the A, the arm
returned to the A to add the crossbar.

Writing offers the clearest evidence of transfer because none of the
requested letters appeared in the example. We think \etamodel{} combined its
prior knowledge of letter shapes with the demonstration of how to move
a marker across this particular board.

%% file: figures__oneshot.tex
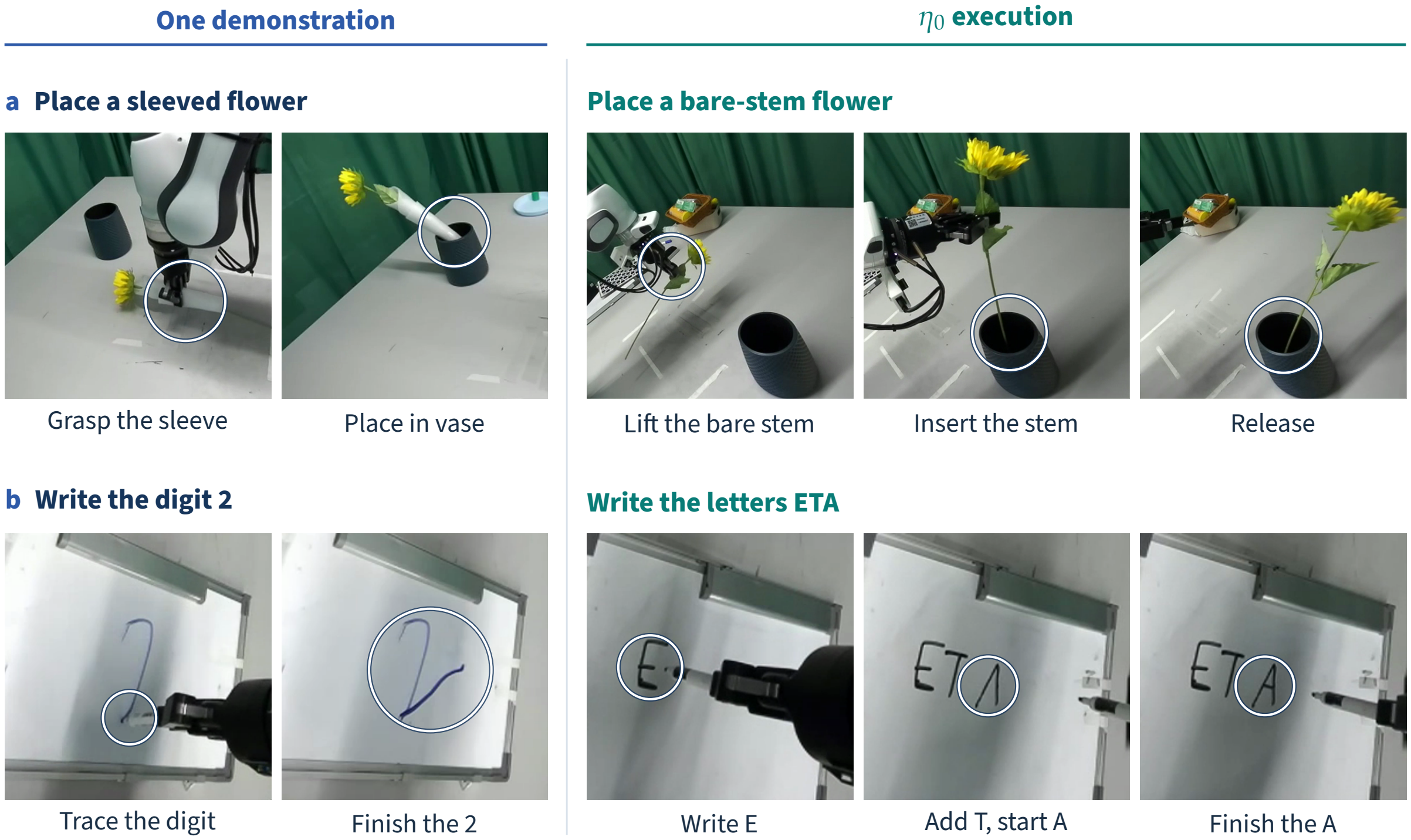
\begin{figure}[!ht]
\centering
\begin{tikzpicture}[font=\chartfont,text=ink,inner sep=0pt]
\foreach \x/\rightedge/\tone/\heading in {
  0/6.12/mosiblue/One demonstration,
  6.56/15.80/tealink/\etamodel{} execution}{
  \node[font=\tabfont\bfseries,text=\tone] at ({(\x+\rightedge)/2},8.81){\heading};
  \draw[\tone,line width=.85pt] (\x,8.52)--(\rightedge,8.52);
}
\draw[grid,line width=.55pt] (6.34,8.36)--(6.34,-.39);
\begin{scope}[shift={(0,4.52)}]
  \node[anchor=west,font=\tabfont] at (0,3.37){\panel{a}\enspace\panelname{Place a sleeved flower}};
  \node[anchor=west,font=\tabfont\bfseries,text=tealink] at (6.56,3.37){Place a bare-stem flower};
  \node[anchor=south west] at (0,0){\includegraphics[width=3cm]{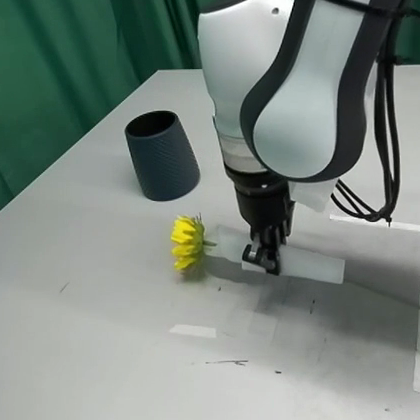}};
  \node at ({0+1.5},-.26){Grasp the sleeve};
  \node[anchor=south west] at (3.12,0){\includegraphics[width=3cm]{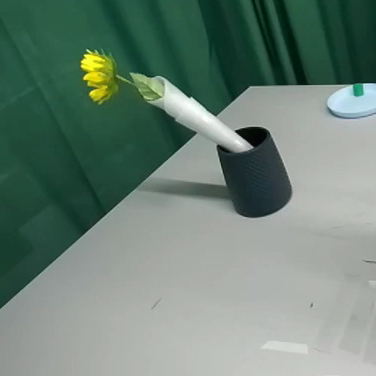}};
  \node at ({3.12+1.5},-.26){Place in vase};
  \node[anchor=south west] at (6.56,0){\includegraphics[width=3cm]{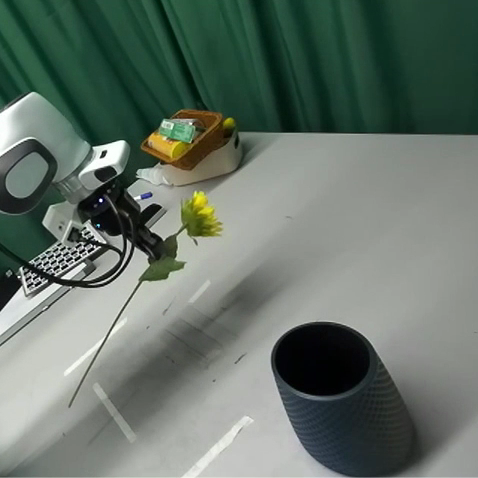}};
  \node at ({6.56+1.5},-.26){Lift the bare stem};
  \node[anchor=south west] at (9.68,0){\includegraphics[width=3cm]{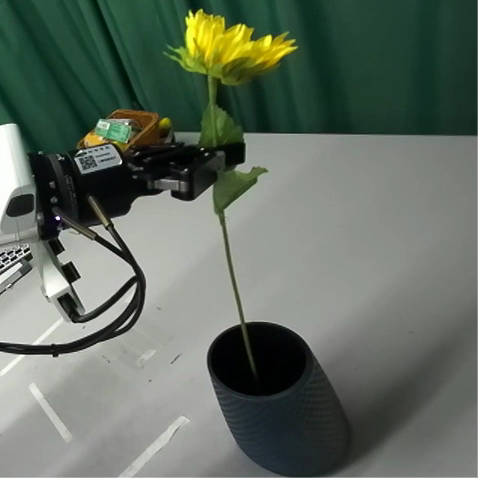}};
  \node at ({9.68+1.5},-.26){Insert the stem};
  \node[anchor=south west] at (12.80,0){\includegraphics[width=3cm]{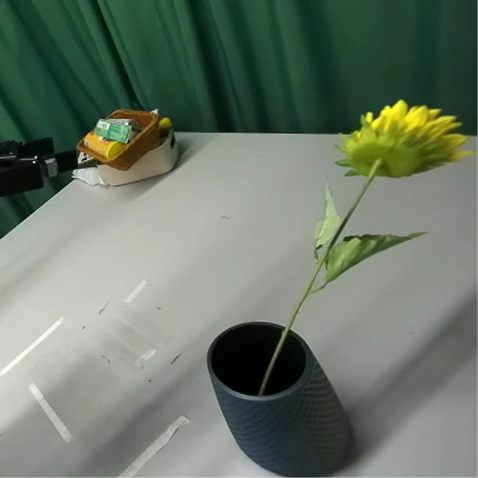}};
  \node at ({12.80+1.5},-.26){Release};
\end{scope}
\begin{scope}[shift={(0,0)}]
  \node[anchor=west,font=\tabfont] at (0,3.37){\panel{b}\enspace\panelname{Write the digit 2}};
  \node[anchor=west,font=\tabfont\bfseries,text=tealink] at (6.56,3.37){Write the letters ETA};
  \node[anchor=south west] at (0,0){\includegraphics[width=3cm]{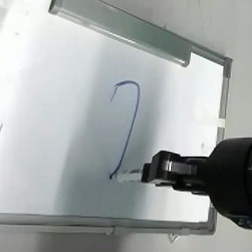}};
  \node at ({0+1.5},-.26){Trace the digit};
  \node[anchor=south west] at (3.12,0){\includegraphics[width=3cm]{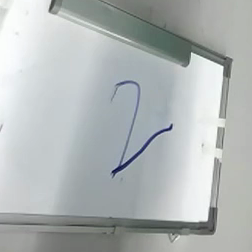}};
  \node at ({3.12+1.5},-.26){Finish the 2};
  \node[anchor=south west] at (6.56,0){\includegraphics[width=3cm]{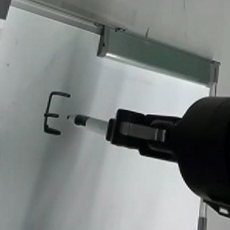}};
  \node at ({6.56+1.5},-.26){Write E};
  \node[anchor=south west] at (9.68,0){\includegraphics[width=3cm]{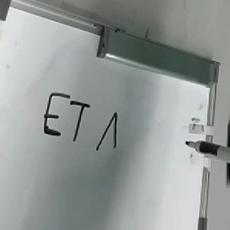}};
  \node at ({9.68+1.5},-.26){Add T, start A};
  \node[anchor=south west] at (12.80,0){\includegraphics[width=3cm]{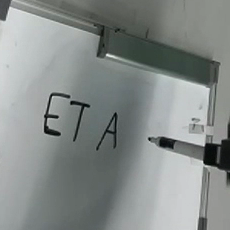}};
  \node at ({12.80+1.5},-.26){Finish the A};
\end{scope}
\foreach \row/\x/\px/\py/\r in {
  4.52/0/68/63/15,
  4.52/3.12/65/37/13,
  4.52/6.56/32/50/12,
  4.52/9.68/55/75/14,
  4.52/12.8/54/76/14,
  0/0/47/69/10,
  0/3.12/56/51/23,
  0/6.56/24/50/12,
  0/9.68/47/57/11,
  0/12.8/47/57/11}{
  \draw[white,line width=.75pt,preaction={draw=deep,line width=1.55pt,opacity=.8}]
    ({\x+.03*\px},{\row+3-.03*\py}) circle[radius={.03*\r}];
}
\end{tikzpicture}
\caption{\textbf{One-shot skill transfer.}
Each row shows a single demonstration (left) and how \etamodel{} performs the
new task (right). \textbf{(a)} The robot picks up the flower by its bare stem.
\textbf{(b)} After seeing the digit 2 written once, the robot writes
the letters \textsc{ETA} on the whiteboard.}
\label{fig:oneshot}
\end{figure}

%% file: extended__discussion.tex
\section{Discussion}\label{sec:discussion}
\subsection{What transfers from simulated interactions?}
The two strongest tests of transfer answer different questions. In
RoboCasa, the initial model and the directly distilled model differ by 61
successful starts out of 240. The intervention is a change to the weights,
with the interface fixed. In the displaced-block experiment, the directly
distilled model succeeds on all five physical trials. Here the intervention
is a change to the scene during execution, with the weights fixed. Together
these observations show that a policy trained on simulated interactions
can use a common interface outside the collection environment.

Two explanations remain compatible with these results. A policy may learn
when to query depth and when to revisit a grasp. It may also become better
at expressing a plan in the command format the harness accepts. The high
rejection rate for Qwen Base on the physical arm makes the second explanation
particularly relevant. A comparison with constrained output for all
checkpoints would help separate these effects.

Our evidence for the emergence of robot use comes from behaviors
that go beyond the demonstrations. For example, the model can combine
a demonstrated writing technique with its own knowledge of letter
shapes (\cref{sec:context}). Our checkpoints share a pretrained VLM,
so the comparisons leave open which skills predate robot supervision
and whether any appeared abruptly during training.

\subsection{What does retaining a failed grasp teach?}
The teacher corpus includes missed grasps inside successful episodes.
The Franka sequences show that a student can act after a miss. The missing
comparison is a student trained on comparable demonstrations without the
recovery exchanges. Simply deleting a failed close while leaving its result
in the history would produce an observation with no preceding cause. A
more informative experiment would match tasks and supervision budgets
across successful runs with and without retries, then impose the same
displacements at evaluation.

\subsection{Context management design}
We ablated 4-Block prefix-stable compaction strides ($K\in\{6,24\}$),
extraneous execution-guidance prompt injections, and extra initial
reference images (both unmarked and point-marked) across standard
LIBERO-40 tasks and repeated-scene transfer. The optimal runtime
configuration keeps a KV-cacheable static prompt prefix (Block~1) with
stride $K=24$ and no extraneous prompt injections or static initial
images (\texttt{K24N}), leaving short and medium trajectories
uncompacted while triggering stage rollovers to bound long-horizon
prompts under 100K tokens (Appendices~\ref{sec:coord},
\ref{app:coordination}, and~\ref{sec:notes}).

\subsection{Multi-level system coordination}
We systematically ablated System~2 handoff channels (distilled text
vs.\ raw Q\&A transcripts, object-centroid marks, coordinate hints, and
part-level grasp affordances) alongside System~0 safety modes
(transparent rejection, silent detours, and repair-first checks with
bounded depth warnings). The optimal deployment design keeps standalone
\texttt{K24N} System~1 lean by default, invokes System~2 solely through
concise distilled language under genuine referential ambiguity or hard
part-level affordances, and caps repeated per-task inverse-kinematics
rejections whenever System~0 is active (Appendices~\ref{sec:coord}
and~\ref{app:coordination}).

\subsection{Scope of the physical evidence}
We test one arm and five displacements per model. The absence of recorded
contact flags in these trials does not establish safety. Even successful
placements remain slow: a typical block takes about two minutes and a food
item about three.

\Needspace{16\baselineskip}
\input{sections__related_work}

Our checkpoint comparisons hold OpenETA's text interface fixed so that
we can study how training changes the model's decisions. Comparing that
interface with a continuous action head would require training both
policies on matched data.

\Needspace{6\baselineskip}
\section{Conclusion}
\markboth{Related Work and Conclusion}{}
Our results suggest that an agentic model can learn to use a robot
from a relatively small set of simulated interactions. Fine-tuning on
38 LIBERO tasks more than doubled success in a different kitchen
simulator. On a physical Franka arm, the simulation-only model and
\etamodel{} both recovered the displaced block in all five trials,
although they approached it at different heights.
On a dual-arm Piper platform unseen during training, \etamodel{}
coordinated both arms to place two objects in a shared tray.
We also found that a single demonstration at deployment could extend
the range of tasks the robot performed. After watching the arm write
the digit 2, \etamodel{} used the same marker to write three new letters
without a weight update.

%% file: sections__related_work.tex
\section{Related Work}\label{sec:related}
\textbf{Predicting actions.}
Vision--language--action models (VLAs) map observations and instructions
to robot actions. RT-1~\citep{rt1}, RT-2~\citep{rt2} and
OpenVLA~\citep{openvla} represent actions as discrete tokens, which can
also be planned hierarchically before execution~\citep{coarse2control}.
For continuous control, $\pi_0$ generates motion sequences by flow
matching~\citep{pi0}, while $\pi_{0.5}$ also predicts
subtasks~\citep{pi05}. CoRE-VLA~\citep{corevla} selects experts
according to the task and available sensors.

\textbf{Anticipating the result.}
World action models (WAMs) use predictions of how the scene will
change. GR-1~\citep{gr1} and DreamZero~\citep{dreamzero} jointly
predict actions and future images. Cosmos Policy~\citep{cosmospolicy}
ranks candidate plans by their predicted outcomes, while
Fast-WAM~\citep{fastwam} uses video prediction only during training.

\textbf{Acting on feedback.}
Robot agents can express a plan as a sequence of skills
(SayCan~\citep{saycan}), a program (Code as Policies~\citep{code}),
a spatial value map (VoxPoser~\citep{voxposer}) or a set of keypoint
constraints (ReKep~\citep{rekep}).
Following ReAct and Inner Monologue~\citep{react,inner}, ETA~\citep{eta}
uses feedback to decide what to measure next.
Tactile-ETA~\citep{tactileeta} gives a frozen agent demonstrations
that link touch, vision and motion. PEAR~\citep{pear} predicts end-effector
commands from visual observations. We train \etamodel{} to choose between
gathering more information and moving the arm at each step.

%% file: sections__contributions.tex
\newcommand{\projectLeads}{Yifei~Zhang, Zezheng~Huai}
\newcommand{\dataTeam}{%
  Sixian~Li, Yitong~Chen, Haozhe~Zhang,
  Yifei~Zhang, Yubang~Wang, Jinhao~Wu, Yang~Wang,
  Changyi~Li, Haocheng~Xu, Zezheng~Huai, Xuyang~Ge, Lei~Xiao, Pengfang~Qian, Qiming~Fan, Yuhao~Xu, Yikang~Zhou}
\newcommand{\supervisedTeam}{Yifei~Zhang, Jinhao~Wu}
\newcommand{\roboticsTeam}{%
  Zezheng~Huai, Yitong~Chen, Yubang~Wang, Jinhao~Wu, Yang~Wang,\newline
  Changyi~Li, Yuhao~Xu, Haocheng~Xu, Yifei~Zhang, Jiahao~Lu, Shicheng~Fang}
\newcommand{\researchAdvisors}{%
  Jingjing~Gong, Yang~Gao, Jing~Huo, Jie~Tang, Hechang~Chen, Yuxin~Wang, Kai~Lv, Xipeng~Qiu}
\newcommand{\affiliations}{Shanghai Innovation Institute, Fudan University, Nanjing University, Jilin University, Zhejiang University}
\newcommand{\correspondence}{%
  \contact{Yifei Zhang}{253108120138@sii.edu.cn} & \contact{Zezheng Huai}{253208540294@sii.edu.cn} \\
  \contact{Sixian Li}{253308120308@sii.edu.cn} & \contact{Jinhao Wu}{652025330032@smail.nju.edu.cn} \\
  \contact{Yitong Chen}{260108540210@sii.edu.cn} & \contact{Changyi Li}{260108390200@sii.edu.cn} \\
  \contact{Haocheng Xu}{260114050274@sii.edu.cn} & \contact{Yang Wang}{26213050369@m.fudan.edu.cn} \\
  \contact{Haozhe Zhang}{zhanghaozhe@sii.edu.cn} & \contact{Yubang Wang}{260108120150@sii.edu.cn} \\
  \contact{Jingjing Gong}{jjgongjj@gmail.com} & \contact{Xipeng Qiu}{xpqiu@fudan.edu.cn}%
}

\clearpage
\phantomsection
\section*{Authors and Contributions}
\label{sec:credits}
\addcontentsline{toc}{section}{Authors and Contributions}
\markboth{Authors and Contributions}{}

\begingroup
\setlength{\parskip}{0pt}
\raggedright
\vspace{6pt}
\newcommand{\creditheading}[1]{{\large\bfseries\color{mosiblue}#1\par}}
\creditheading{\reportteam}
\medskip
\newcommand{\creditgroup}[3]{%
  \par\vspace{12pt plus 1fil minus 5pt}%
  \begin{minipage}{\linewidth}
    \raggedright
    {\color{grid}\hrule height .55pt}\vspace{12pt}%
    {\fontsize{12}{14}\selectfont\bfseries\color{deep}#1\par}%
    \ifdefempty{#2}{}{\vspace{4pt}{\color{mosiblue}#2\par}}%
    \vspace{4pt}{\color{ink}#3\par}%
  \end{minipage}\par
}
\newcommand{\contact}[2]{%
  \makebox[7.3em][l]{#1}%
  \ifstrempty{#2}{}{\href{mailto:#2}{\nolinkurl{#2}}}}

\creditgroup{Model and Supervised Learning}{\supervisedTeam}{%
Trained \etamodel{} in \hyperref[sec:sft]{two stages} and measured how distilling
complete episodes affected task success and execution time.}

\creditgroup{Robot Systems and Evaluation}{\roboticsTeam}{%
Developed OpenETA System, ran the \hyperref[sec:simulation]{simulation benchmarks} and \hyperref[sec:hardware]{Franka experiments},
and studied how robots use \hyperref[sec:coord]{human guidance and motion feedback} as well as
\hyperref[sec:notes]{notes from earlier attempts}.}

\creditgroup{Data Curation and Processing}{\dataTeam}{%
Aligned camera views with robot states and actions, then turned the
demonstrations into \hyperref[tab:mix]{training examples} for visual grounding,
waypoint prediction and planning.}

\creditgroup{Project Leads}{\projectLeads}{%
Set the research direction, coordinated data preparation, training and evaluation,
and brought the experimental results together in this report.}

\creditgroup{Research Advisors}{\researchAdvisors}{%
Advised on the experimental design, reviewed the evidence for
generalization and recovery, and helped interpret the results.}

\ifdefempty{\correspondence}{}{%
  \par\bigskip
  {\color{grid}\hrule height .55pt}\medskip
  {\bfseries\color{deep}Contacts\par}\smallskip
  \begingroup
  \arrayrulecolor{grid}
  \setlength{\tabcolsep}{1em}
  \newlength{\contactwidth}
  \setlength{\contactwidth}{\dimexpr.5\linewidth-\tabcolsep-.5\arrayrulewidth\relax}
  \begin{tabular}{@{}p{\contactwidth}|p{\contactwidth}@{}}
    \correspondence
  \end{tabular}\par
  \endgroup
}

\bigskip
{\color{grid}\hrule height .55pt}\medskip
\creditheading{Affiliations}
\smallskip
{\color{ink}\affiliations\par}
\vspace*{0pt plus 1fil}
\endgroup

%% file: sections__implementation.tex
\section{\etamodel{} Training and Evaluation Details}
\label{app:implementation}
\subsection{Observations and control}
LIBERO~\citep{libero} provides $512\times512$ external and wrist views.
The wrist view marks the base axes at the measured tool center point
with 10\,mm ticks. OpenETA rejects stale observation identifiers.
Given the measured pose $(p_t,R_t)$, a relative move specifies a translation
$d$ (mm) and an axis--angle vector $u$ (degrees) in the robot base frame.
\[
  p^\star=p_t+d,\qquad R^\star=\exp\!\left(\tfrac{\pi}{180}[u]_\times\right)R_t ,
  \qquad [u]_\times v=u\times v.
\]
We use linear position interpolation and spherical interpolation of
unit quaternions. Each segment lasts 1--60 ticks at 20\,Hz with one
gripper command. Separate closing and lifting segments allow a grasp
check in between. At 200,000 of 262,144 tokens, \etamodel{} summarizes the goal,
progress, poses and open questions in about 4,096 tokens and resumes
with fresh images.

\subsection{Supervised training}
We train the vision encoder, visual projection and language model
jointly to predict the next token in visual queries and motion commands.

\textbf{Stage 1.} We draw from 3,924,369 examples across 17 sources,
sampling with replacement within pools and packing by length after
image processing. We mask missing pose components. Each of 6,000
updates uses 16 packs of up to 262,144 tokens. We train all parameters
in BF16 on 128 H200 GPUs using Megatron tensor parallelism~\citep{megatron}
and Adam with weight decay 0.01. The learning rate warms up to
$5\times10^{-6}$ over 300 steps and decays to $10^{-6}$ on a cosine schedule.

\textbf{Stage 2.} The teacher episodes cover 38 of the 40 standard
LIBERO tasks, with 51--60 episodes per represented task. Splitting
produces 2,279 fragments with 55,076 valid assistant turns. Mean and
maximum fragment lengths are 64,001 and 129,560 tokens. We reset the
optimizer and train all parameters at $2\times10^{-6}$ on 16 H200 GPUs.
Each group of eight GPUs processes one fragment padded to a multiple
of 128 up to 131,072 tokens. We concatenate two independently shuffled
passes and batch two fragments per update. \etamodel{} and Stage~2 only both
use the final checkpoint at step 2,279.

\subsection{Simulation protocol}
Stage~1 includes 617 LIBERO-Pro records. We evaluate ten starts per
standard LIBERO task, five per LIBERO-Pro variant and ten per task
on the 24 RoboCasa tasks used in Cosmos Policy. Qwen Base and the
three supervised checkpoints use OpenETA with one hour per trial.
We serve them in BF16 on two H200s using vLLM~\citep{vllm} and
DFlash2 ($K=7$), with temperature 0.8, top-$p$ 0.95, top-$k$ 20,
repetition penalty 1.08 and at most 49,152 generated tokens per call.
Model calls include visual queries and context compression.
\etamodel{} averages 40.47 motions over all LIBERO-Pro starts. Of its 180
failures, 174 time out and six occur during context compression.

\textbf{Motion feedback.} The checker tests reachability, joint limits,
self-collision, table clearance and obstacles estimated from depth.
In \cref{fig:rejected_lift} the proposed 144.6\,mm lift left 7.33\,mm
of clearance at the hand, below the required 8\,mm. \etamodel{} revised the
motion to 15\,mm sideways and 79.6\,mm up. The combined study allowed
15 minutes per task and the separate reference image study allowed
22.5 minutes (Appendix~\ref{app:coordination}).

\subsection{Franka trials and command rejections}\label{app:franka-rejections}
The Franka trials in \cref{tab:hardware} ran on December 12--17, 2026.
Both models had 120 calls and 80 actions per trial. They received identical
food instructions, while block shapes and destinations varied. In displacement
trial~4, the image at \texttt{finish} (\texttt{observation-011}) shows the block in the tray.

\begin{table}[!ht]
\centering\tabfont
\caption{\textbf{Single-object placements on Franka.} Accepted calls include queries, motions and termination commands. The last column counts trials with more than half of calls rejected.}
\label{tab:call_accounting}
\begin{tabular*}{\linewidth}{@{\extracolsep{\fill}}lrrrrrr@{}}
\toprule
Model & Success & Calls & Rejected & Accepted & Mean calls/trial & Majority rejected\\
\midrule
Qwen Base & 1/20 & 2,090 & 1,570 (75.1\%) & 520 & 104.5 & 20/20\\
\etamodel{} & 20/20 & 285 & 12 (4.2\%) & 273 & 14.25 & 0/20\\
\bottomrule
\end{tabular*}
\end{table}

The JSON parser rejected 1,538 Qwen Base replies at the first character,
often because they began with prose (\cref{tab:call_accounting}). In one trial,
only two of 120 calls moved the arm. Of the 19 Qwen Base failures, 15 exhausted
the call budget, two triggered protective stops and two ended with
\texttt{finish} while the object was outside the container.

%% file: sections__coordination.tex
\section{Multi-Level Coordination and Context Efficiency}
\label{sec:coord}

A strong closed-loop embodied policy does not operate in isolation. To
study how generalist manipulation scales in real deployments, we
organize the \textbf{ETA System} into a modular \textbf{three-tier
architecture} around the minimal OpenETA tool interface, coupled with
\textbf{4-Block prefix-stable context management}
(\cref{fig:system_arch}):
\begin{itemize}
  \item \textbf{System~2 (Upper Coordinator):} an optional, gated
  frontier vision-language model (e.g., GPT-6.3~Astra) or human user
  that clarifies ambiguous requests or provides high-level manipulation
  strategies from raw external RGB observations without simulator
  privilege.
  \item \textbf{System~1 (Closed-Loop Executor):} our 27B embodied model
  (\texttt{ETA0-27B} or the earlier XML release
  \texttt{ETA0-preview-27B-1204}) running iterative dual-camera
  perception, reasoning, and OpenETA tool calls inside a 4-Block context
  layout that keeps the static prompt prefix KV-cacheable (Block~1)
  while rolling older trajectory turns into a compact stage summary
  ledger (Block~2) whenever the active verbatim tail (Block~3) exceeds
  compaction stride $K$, ahead of the live observation and feedback turn
  (Block~4).
  \item \textbf{System~0 (Pre-Execution Safety Layer):} an optional
  low-level kinematic and collision checker that screens every proposed
  motion for inverse-kinematics (IK) reachability, joint/workspace
  limits, and swept-volume collisions before actuation, supporting
  repair-first local adjustments and explicit geometric feedback to
  System~1.
\end{itemize}

Rather than assuming that enabling every tier or appending extra visual
context always helps, we systematically investigate \emph{the optimal
coordination interface across System~2, System~1, and System~0}---isolating
where external structure genuinely expands emergent generalization,
where it improves physical safety, and where it merely adds token and
latency overhead (full protocols, definitions, and statistical tables in
Appendix~\ref{app:coordination}).

\input{figures__system_architecture}

\subsection{System~2 to System~1 handoff: distilled language beats raw dialogue and static centroid marks}
When user intent is genuinely ambiguous between two visible objects,
System~2 clarification is decisive. Across 80 paired LIBERO target
assignments (\cref{fig:checks}a), unguided System~1 execution satisfies
only 38 of 80 intents against the 40/80 ambiguity ceiling, whereas
passing \emph{only} the distilled answer raises strict post-release
placement (simulator goal held stably for 1.5\,s after gripper release)
to 72 of 80 ($+42.5$ percentage points, pp). Passing the full
question-and-answer (Q\&A) transcript drops performance to 66 of 80
while increasing model calls, and reconfirming already-explicit requests
adds only two placements (68 to 70 of 80).

Once the target object is named, however, System~1's emergent visual
grounding largely saturates whole-object selection. In a confirmatory
4,096-rollout study crossing eight new and eight legacy objects (zero
technical errors, zero timeouts; Appendix~\ref{app:coordination}),
concise text alone achieves 96.7\%--98.0\% first-touch accuracy on the
intended object, and adding static initial-view centroid marks---whether
from System~2 (GPT-6.3~Astra) or a privileged mask oracle---produces zero
systematic gain in either strict success (69.3\%--72.5\%) or
environment-native reward (80.7\%--85.6\%, all four Holm-adjusted
primary contrasts $p_{\text{Holm}}=1.00$).

\input{figures__checks}

\subsection{Where System~2 genuinely helps: part-level manipulation affordances}
Stratifying the 4,096-rollout study by object geometry exposes why
strict success still lags object recognition: on mugs (768 trials) and
bowls (512 trials), System~1 identifies and touches the intended object
first in 100.0\% of trials, yet strict success falls to 41.8\% on mugs
(35.3\% empty basket, 22.8\% release failure) and 54.3\% on bowls
(41.4\% release failure), with centroid marks \emph{hurting} bowls by up
to $-15.6$\,pp because the geometric center lies in hollow space rather
than on the graspable rim.

To test whether a frontier System~2 model can bridge this
\emph{part-level affordance gap} without simulator privilege, we
evaluated 64 hard geometry scenarios (16 mugs, 16 bowls, 16 standing
flat boxes, and 16 articulated cabinet-drawer and stove-knob tasks)
across five paired arms (320 rollouts;
Appendix~\ref{app:reference_image}). Offline geometric auditing confirms
that GPT-6.3~Astra locates functional grasp parts from raw
$512\times 512$ RGB alone with 4.0\,px median error (1.4\,px on drawer
handles and stove knobs, 2.5\,px on bowl rims). Crucially, passing
System~2's concise part-level advice as \emph{pure text} raises
environment-native completion from 54.7\% to 75.0\% ($+20.3$\,pp,
$p=0.019$) and strict completion from 34.4\% to 50.0\% ($+15.6$\,pp)
while cutting System~1 calls from 34.8 to 29.8 ($-14.4\%$), with the
largest gains on flat boxes ($+37.5$\,pp native) and articulated
fixtures ($+31.2$\,pp native). Yet attaching Astra's 4.0\,px-accurate
marked initial image alongside the exact same text \emph{reduces} native
success back to 62.5\% (strict 40.6\%)---mirroring our standard LIBERO-40
isolation where an extra static initial image cuts strict completions
from 22/40 to 15/40 (16/40 marked; Appendix~\ref{app:reference_image}).
Across both object-level and part-level tasks, concise distilled
language is therefore the most compute- and accuracy-efficient
System~2-to-System~1 channel.

\subsection{System~0 safety integration}
\label{sec:coord_sys0}
At the System~1--System~0 boundary (\cref{fig:checks}b), adding
pre-execution kinematic and collision checks across 72 matched LIBERO
scenarios on \texttt{ETA0-preview-27B-1204} cuts episodes with non-table
arm contact from 13 to 5 ($-64\%$ contact ticks) while keeping native
completions unchanged (20/72) and lifting strict 1.5\,s stability from
17 to 19. Transparent rejection with explicit geometric reasons (19/72)
outperforms silent local detours (15/72) because System~1 can reason
over the violation and replan from the same view
(\cref{fig:rejected_lift}). Checking itself is nearly free
($\approx 47$\,ms per proposal), whereas replanning adds a 19.0\,s
median delay. In a 135-rollout paired three-tier study on the aligned
\texttt{ETA0-27B} ($K=24$) baseline (Appendix~\ref{app:sys0}),
upgrading System~0 to repair-first local adjustments with bounded
one-retry soft depth warnings recovers strict success over anchored
execution from 57.5\% to 70.0\% ($+12.5$\,pp) and cuts arm-contact ticks
by 54.2\% (1,596 to 731) at just $+0.3\%$ extra calls and $-6.0\%$
reasoning tokens per episode. Nevertheless, relative to the clean
aligned standalone System~1 executor (87.5\% native, 77.5\% strict, 6
contact episodes, 1,932 calls), always-on three-tier scaffolding still
trails (82.5\% native, 70.0\% strict, 6 contact episodes, 2,627 calls),
with 95.7\% of its net extra reasoning tokens concentrated in just two
tasks trapped in repeated IK-unreachable rejections. Keeping standalone
System~1 lean by default---and activating System~2 or bounded System~0
only when triggered---therefore wins on both accuracy and compute.

\input{figures__lift}

\subsection{4-Block prefix-stable context compaction}
\label{sec:coord_compaction}
Independently of System~0 safety gating, long-horizon execution
efficiency depends on preserving trajectory memory inside System~1
without breaking KV-cache prefix stability. On the 40 standard LIBERO
tasks (LIBERO-40, spanning LIBERO-Spatial, LIBERO-Object, LIBERO-Goal,
and LIBERO-10), aligning 4-Block stage compaction with
\texttt{ETA0-27B}'s 128K training context (expanding compaction stride
from $K=6$ to $K=24$ recent turns retained verbatim in Block~3 before
rolling older turns into Block~2) and removing out-of-distribution
execution-guidance prompt text raises native success from 77.5\% to
92.5\% (strict 65.0\% to 80.0\%, paired native $p=0.031$) while cutting
total calls by 40.4\% and reasoning tokens per episode by 49.7\%
(Appendix~\ref{app:compaction}). Importantly, $K=24$ is not equivalent
to disabling compaction: short- and medium-horizon tasks complete inside
the native context without premature truncation, while long-horizon
tasks still genuinely trigger 24--44 stage rollovers across 7--13 of 40
episodes, bounding peak prompts below 100K tokens.

%% file: figures__system_architecture.tex
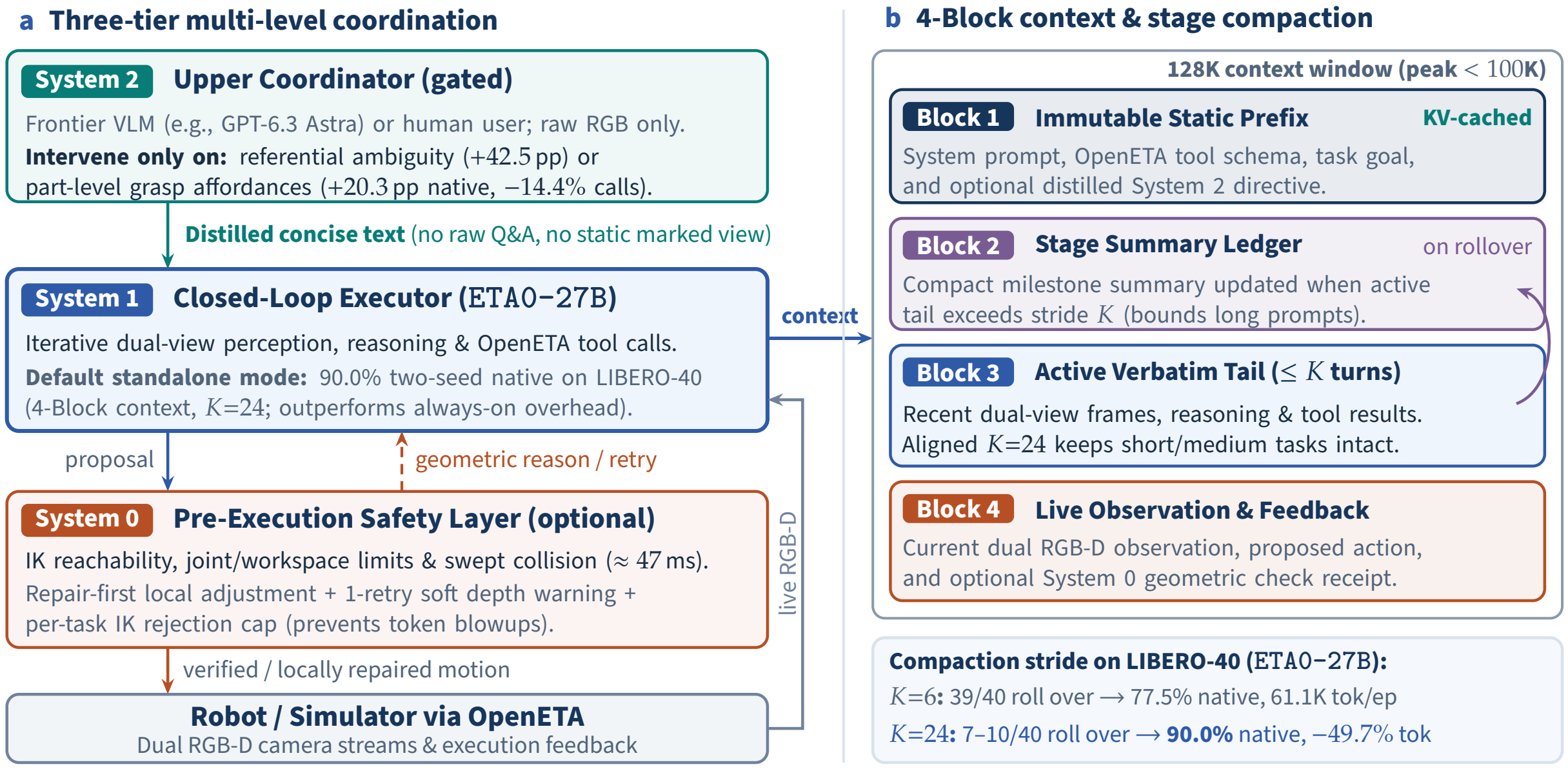
\begin{figure}[ht]
\centering
\begin{tikzpicture}[
  x=1cm, y=1cm,
  font=\chartfont,
  text=ink,
  box/.style={draw=#1, fill=#1!6, rounded corners=3.5pt, line width=.85pt, inner sep=0pt},
  badge/.style={fill=#1, text=white, font=\tickfont\bfseries, rounded corners=2pt, inner xsep=4pt, inner ysep=1.5pt},
  sub/.style={font=\sffamily\fontsize{7.3}{8.8}\selectfont, align=left, inner sep=0pt},
  arr/.style={-{Stealth[length=4.5pt,width=3.6pt]}, line width=.85pt, color=#1},
  darr/.style={-{Stealth[length=4.5pt,width=3.6pt]}, line width=.8pt, densely dashed, color=#1},
]

\node[anchor=west] at (0.00, 7.62) {\panel{a}\enspace\panelname{Three-tier multi-level coordination}};

\draw[box=tealink] (0.00, 5.75) rectangle (7.80, 7.30);
\node[badge=tealink, anchor=north west] at (0.14, 7.16) {System 2};
\node[anchor=west, font=\chartfont\bfseries, text=deep] at (1.58, 6.99) {Upper Coordinator (gated)};
\node[sub, anchor=north west, text=muted, text width=7.42cm] at (0.18, 6.66)
  {Frontier VLM (e.g., GPT-6.3~Astra) or human user; raw RGB only.};
\node[sub, anchor=north west, text=ink, text width=7.42cm] at (0.18, 6.32)
  {\textbf{Intervene only on:} referential ambiguity ($+42.5$\,pp) or\\part-level grasp affordances ($+20.3$\,pp native, $-14.4\%$ calls).};

\draw[arr=tealink] (1.65, 5.75) -- (1.65, 5.06);
\node[sub, anchor=west, text=tealink] at (1.82, 5.41)
  {\textbf{Distilled concise text} (no raw Q\&A, no static marked view)};

\draw[box=mosiblue, line width=1.15pt, fill=paperblue] (0.00, 3.40) rectangle (7.80, 5.06);
\node[badge=mosiblue, anchor=north west] at (0.14, 4.92) {System 1};
\node[anchor=west, font=\chartfont\bfseries, text=deep] at (1.58, 4.75) {Closed-Loop Executor (\texttt{ETA0-27B})};
\node[sub, anchor=north west, text=ink, text width=7.42cm] at (0.18, 4.40)
  {Iterative dual-view perception, reasoning \& OpenETA tool calls.};
\node[sub, anchor=north west, text=muted, text width=7.42cm] at (0.18, 4.05)
  {\textbf{Default standalone mode:} 90.0\% two-seed native on LIBERO-40\\(4-Block context, $K{=}24$; outperforms always-on overhead).};

\draw[arr=mosiblue, line width=1.0pt] (7.80, 4.35) -- (8.88, 4.35);
\node[sub, anchor=center, fill=white, inner xsep=2pt, inner ysep=1pt,
      font=\sffamily\bfseries\fontsize{7.0}{8.0}\selectfont, text=mosiblue]
  at (8.34, 4.58) {context};

\draw[arr=mosiblue] (1.65, 3.40) -- (1.65, 2.78);
\node[sub, anchor=east, text=muted] at (1.52, 3.09) {proposal};
\draw[darr=ochre] (4.05, 2.78) -- (4.05, 3.40);
\node[sub, anchor=west, text=ochre] at (4.18, 3.09) {geometric reason / retry};

\draw[box=ochre] (0.00, 1.18) rectangle (7.80, 2.78);
\node[badge=ochre, anchor=north west] at (0.14, 2.66) {System 0};
\node[anchor=west, font=\chartfont\bfseries, text=deep] at (1.58, 2.49) {Pre-Execution Safety Layer (optional)};
\node[sub, anchor=north west, text=ink, text width=7.42cm] at (0.18, 2.18)
  {IK reachability, joint/workspace limits \& swept collision ($\approx 47$\,ms).};
\node[sub, anchor=north west, text=muted, text width=7.42cm] at (0.18, 1.84)
  {Repair-first local adjustment + 1-retry soft depth warning +\\per-task IK rejection cap (prevents token blowups).};

\draw[arr=ochre] (1.65, 1.18) -- (1.65, 0.70);
\node[sub, anchor=west, text=muted] at (1.80, 0.94) {verified / locally repaired motion};

\draw[box=slate, fill=grid!35] (0.00, 0.00) rectangle (7.80, 0.70);
\node[anchor=center, font=\chartfont\bfseries, text=deep] at (3.90, 0.46)
  {Robot / Simulator via OpenETA};
\node[sub, anchor=center, text=muted] at (3.90, 0.19)
  {Dual RGB-D camera streams \& execution feedback};

\draw[arr=slate] (7.80, 0.35) -- (8.16, 0.35) -- (8.16, 3.72) -- (7.80, 3.72);
\node[sub, anchor=south, text=slate, rotate=90] at (8.10, 2.04) {live RGB-D};

\draw[grid, line width=.7pt] (8.58, 0.00) -- (8.58, 7.72);

\node[anchor=west] at (8.88, 7.62) {\panel{b}\enspace\panelname{4-Block context \& stage compaction}};

\draw[draw=deep!50, fill=white, rounded corners=3.5pt, line width=.75pt] (8.88, 1.48) rectangle (15.95, 7.30);
\node[sub, anchor=east, font=\sffamily\bfseries\fontsize{7.2}{8.4}\selectfont, text=muted]
  at (15.80, 7.10) {128K context window (peak $<100$K)};

\draw[box=deep, fill=deep!10] (9.06, 5.74) rectangle (15.77, 6.90);
\node[badge=deep, anchor=north west] at (9.18, 6.78) {Block 1};
\node[anchor=west, font=\tickfont\bfseries, text=deep] at (10.42, 6.62) {Immutable Static Prefix};
\node[sub, anchor=east, font=\sffamily\bfseries\fontsize{7.2}{8.4}\selectfont, text=tealink]
  at (15.65, 6.62) {KV-cached};
\node[sub, anchor=north west, text=muted, text width=6.42cm] at (9.18, 6.32)
  {System prompt, OpenETA tool schema, task goal,\\and optional distilled System~2 directive.};

\draw[box=lavender, fill=lavender!9] (9.06, 4.44) rectangle (15.77, 5.58);
\node[badge=lavender, anchor=north west] at (9.18, 5.46) {Block 2};
\node[anchor=west, font=\tickfont\bfseries, text=deep] at (10.42, 5.30) {Stage Summary Ledger};
\node[sub, anchor=east, text=lavender] at (15.65, 5.30) {on rollover};
\node[sub, anchor=north west, text=muted, text width=6.10cm] at (9.18, 5.00)
  {Compact milestone summary updated when active\\tail exceeds stride $K$ (bounds long prompts).};

\draw[box=mosiblue, fill=paperblue] (9.06, 3.04) rectangle (15.77, 4.28);
\node[badge=mosiblue, anchor=north west] at (9.18, 4.16) {Block 3};
\node[anchor=west, font=\tickfont\bfseries, text=deep] at (10.42, 4.00) {Active Verbatim Tail ($\le K$ turns)};
\node[sub, anchor=north west, text=ink, text width=6.10cm] at (9.18, 3.68)
  {Recent dual-view frames, reasoning \& tool results.\\Aligned $K{=}24$ keeps short/medium tasks intact.};

\draw[arr=lavender, line width=.85pt] (15.48, 3.68) to[out=20, in=-20] (15.48, 4.86);

\draw[box=ochre, fill=ochre!8] (9.06, 1.66) rectangle (15.77, 2.88);
\node[badge=ochre, anchor=north west] at (9.18, 2.76) {Block 4};
\node[anchor=west, font=\tickfont\bfseries, text=deep] at (10.42, 2.60) {Live Observation \& Feedback};
\node[sub, anchor=north west, text=muted, text width=6.42cm] at (9.18, 2.30)
  {Current dual RGB-D observation, proposed action,\\and optional System~0 geometric check receipt.};

\draw[box=grid, fill=paperblue!65] (8.88, 0.00) rectangle (15.95, 1.28);
\node[sub, anchor=north west, font=\sffamily\bfseries\fontsize{7.4}{8.8}\selectfont, text=deep]
  at (9.04, 1.15) {Compaction stride on LIBERO-40 (\texttt{ETA0-27B}):};
\node[sub, anchor=north west, text=muted] at (9.04, 0.78)
  {\textbf{$K{=}6$:} 39/40 roll over $\rightarrow$ 77.5\% native, 61.1K tok/ep};
\node[sub, anchor=north west, text=mosiblue] at (9.04, 0.40)
  {\textbf{$K{=}24$:} 7--10/40 roll over $\rightarrow$ \textbf{90.0\%} native, \textbf{$-49.7\%$} tok};

\end{tikzpicture}
\caption{\textbf{Multi-level coordination architecture and 4-Block context management.}
\textbf{a}~System~2 intervenes only under referential ambiguity or hard part-level affordances via distilled language; System~1 (\texttt{ETA0-27B}) executes closed-loop perception and manipulation; System~0 optionally screens motions for inverse-kinematics (IK) reachability and swept-volume collisions with repair-first adjustment and bounded retries.
\textbf{b}~Inside System~1, a 4-Block layout keeps the static prefix KV-cacheable while adaptively compacting older turns into a stage summary ledger once a rollout exceeds stride $K{=}24$, avoiding premature $K{=}6$ truncation while bounding long-horizon prompt length under 100K tokens.}
\label{fig:system_arch}
\end{figure}

%% file: figures__checks.tex
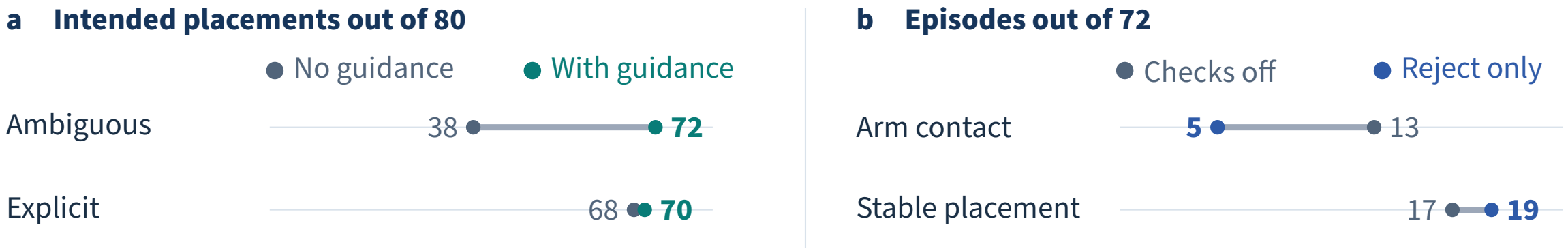
\begin{figure}[ht]
\centering
\begin{tikzpicture}[font=\chartfont,text=ink,inner sep=1pt]
\foreach \x/\titletext/\scaleval/\swatch/\beforetext/\aftertext in {
0/{a\quad Intended placements out of 80}/.052/tealink/{No guidance}/{With guidance},
8.25/{b\quad Episodes out of 72}/.19/mosiblue/{Checks off}/{Reject only}}{
\begin{scope}[shift={(\x,0)}]
\node[anchor=west,font=\chartfont\bfseries,text=deep] at (0,2.35){\titletext};
\foreach \pos/\col/\txt in {2.65/muted/\beforetext,5.15/\swatch/\aftertext}{
\draw[\col,fill=\col,line width=.8pt] (\pos,1.87) circle (2pt);
\node[anchor=west,text=\col] at (\pos+.14,1.87){\txt};}
\begin{scope}[shift={(2.6,0)},x=\scaleval cm]
\ifdim\x pt=0pt
\def\pairs{Ambiguous/38/72/1.32,Explicit/68/70/.52}
\else
\def\pairs{Arm contact/13/5/1.32,Stable placement/17/19/.52}
\fi
\foreach \lab/\a/\b/\y in \pairs{
\node[anchor=west,xshift=-2.6cm] at (0,\y){\lab};
\draw[grid] (0,\y)--++(4.3cm,0);
\draw[slate!70,line width=1.7pt] (\a,\y)--(\b,\y);
\fill[muted] (\a,\y) circle (2pt);
\fill[\swatch] (\b,\y) circle (2pt);
\ifnum\a<\b \def\lhs{east}\def\rhs{west}\else\def\lhs{west}\def\rhs{east}\fi
\node[anchor=\lhs,text=muted,inner sep=4pt] at (\a,\y){\a};
\node[anchor=\rhs,text=\swatch,font=\chartfont\bfseries,inner sep=4pt] at (\b,\y){\b};}
\end{scope}
\end{scope}}
\draw[grid] (7.8,.15)--(7.8,2.48);
\end{tikzpicture}
\caption{\textbf{Feedback experiments with the earlier XML controller.}
\textbf{a} For ambiguous instructions, scoring each of 40 unguided attempts
against both targets caps success at 40/80. \textbf{b} The motion study uses 72 separate scenarios.
Stable placement requires the goal to hold for 1.5 seconds after release.}
\label{fig:checks}
\end{figure}

%% file: figures__lift.tex
\begin{figure}[htbp]
  \centering
  \setlength{\tabcolsep}{0pt}
  \chartfont
  \begin{tabular*}{\linewidth}{@{\extracolsep{\fill}}ccccc@{}}
    \includegraphics[width=.193\linewidth]{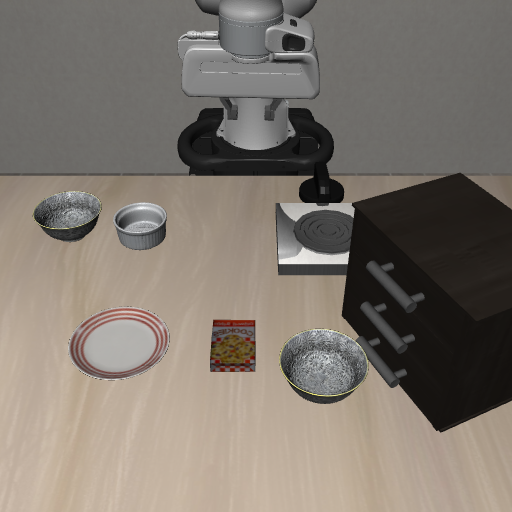} &
    \includegraphics[width=.193\linewidth]{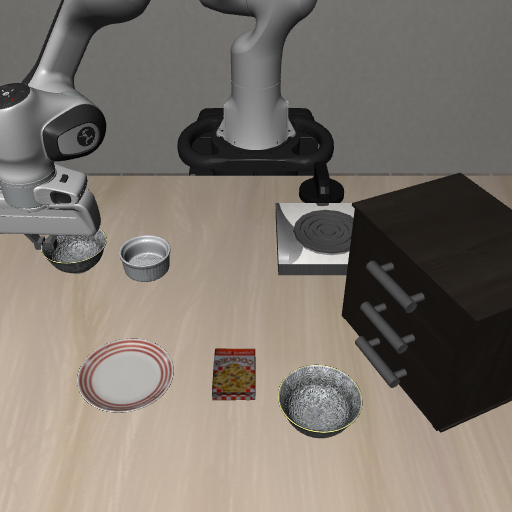} &
    \includegraphics[width=.193\linewidth]{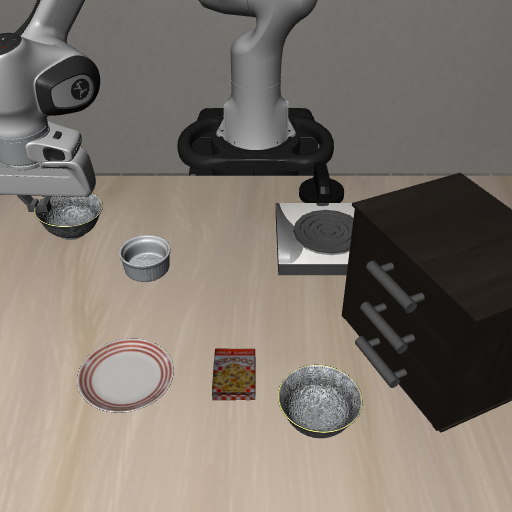} &
    \includegraphics[width=.193\linewidth]{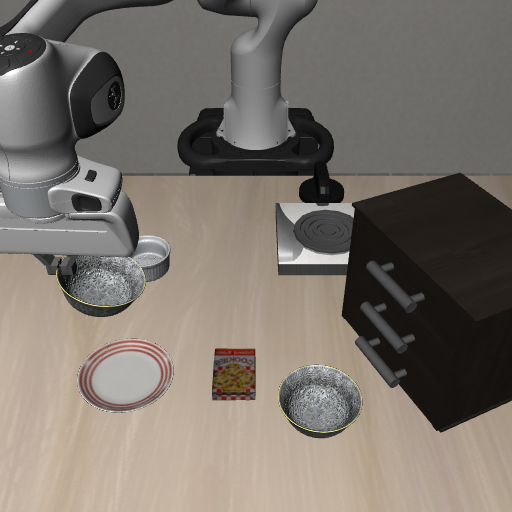} &
    \includegraphics[width=.193\linewidth]{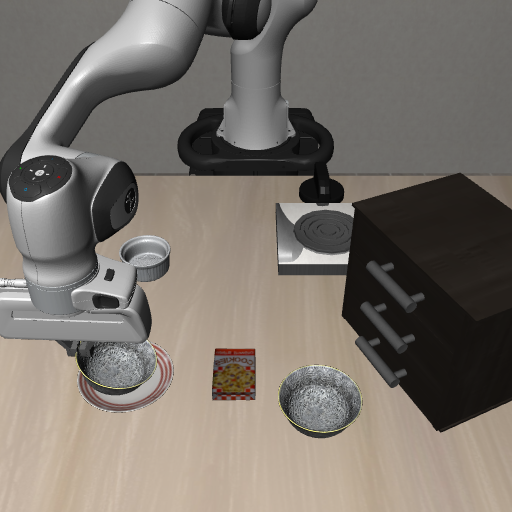} \\
    Initial scene & Grasp & Revised lift & Transfer & Before release \\
    \tickfont\color{muted} Tick 0 & \tickfont\color{muted} Tick 125 & \tickfont\color{muted} Tick 150 & \tickfont\color{muted} Tick 245 & \tickfont\color{muted} Tick 290 \\
  \end{tabular*}
  \caption{\textbf{System~1 (\texttt{ETA0-27B}) revises a lift after a System~0 clearance check.}
System~0 rejects a 144.6\,mm vertical lift with an explicit geometric reason;
System~1 replans from the same view, moving 15\,mm sideways and 79.6\,mm up
(from the 15-minute diagnostic study in Appendix~\ref{app:coordination}).}
\label{fig:rejected_lift}
\end{figure}

%% file: sections__coordination_details.tex
\section{Investigating Optimal Multi-Level Coordination: Protocols and Ablations}
\label{app:coordination}

This appendix details the controlled LIBERO protocols supporting
Appendix~\ref{sec:coord}. Throughout, \emph{native success} denotes
satisfying the simulator's task predicate, whereas \emph{strict success}
additionally requires the goal predicate to remain satisfied for 1.5\,s
after gripper release; \emph{pp} denotes percentage points. We organize
our investigation around five questions: (i)~how System~2 semantic
clarification should cross into System~1 (\cref{tab:target_guidance}),
(ii)~whether object-level visual marks improve over concise text at
large scale (\cref{tab:cross19_scale}), (iii)~how System~0 safety
verification and three-tier integration affect contact safety and
compute (Appendix~\ref{app:sys0}, \cref{tab:motion_feedback,tab:pair_v2}),
(iv)~how 4-Block context compaction stride and prompt alignment impact
long-horizon execution (Appendix~\ref{app:compaction}, \cref{tab:align_v2}),
and (v)~whether zero-privilege System~2 guidance unlocks part-level
manipulation affordances without static-image overhead
(Appendix~\ref{app:reference_image},
\cref{tab:affordance,tab:reference_image}).

\subsection{System~2 clarification distillation, ambiguity gating, and 3D fallback}
Each study in \cref{tab:target_guidance} crosses ten object pairs with
two layouts, two intended targets, and two seeds (80 scored placements
per condition). System~1 (\texttt{ETA0-preview-27B-1204}, XML action
interface with speculative decoding and compact history stride $K=6$)
stops when either object enters the basket or upon reaching 32 motions,
80 model calls, or 850\,s. Four of 360 clarification runs and nine of
320 cue runs failed for technical reasons and are counted as failures.

\input{tables__guidance}

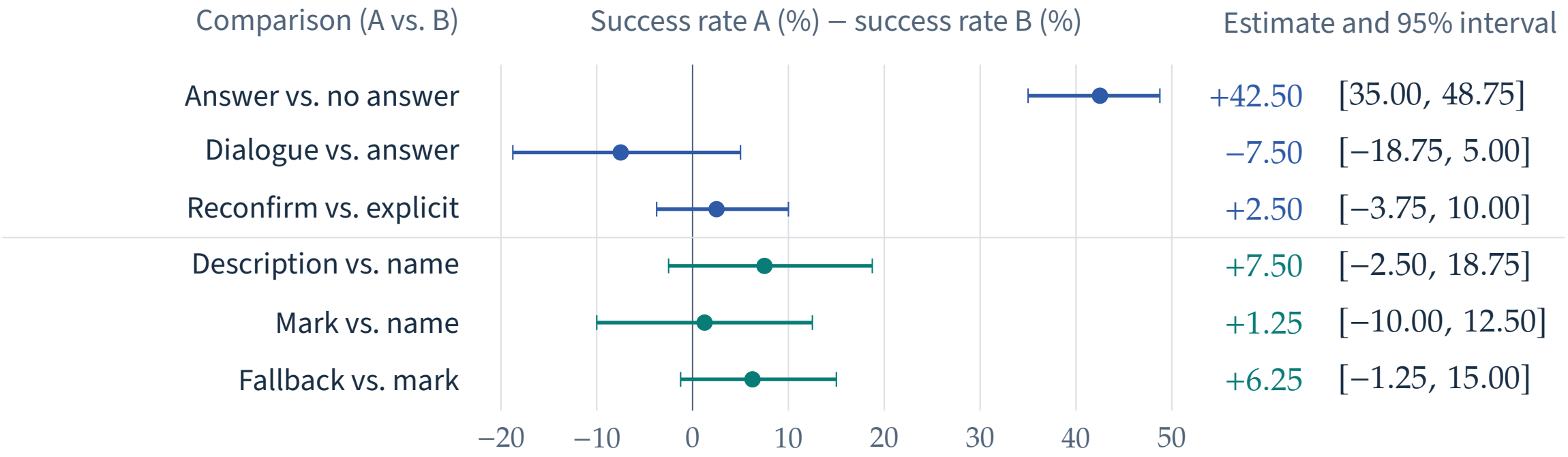
\begin{figure}[ht]
\centering
\input{figures__guidance}
\caption{Paired differences in strict placement success (first condition
minus second) across System~2 clarification and target-cue contrasts. We
average eight paired differences per object pair and resample ten pairs
with replacement (10,000 draws, seed 12161575; bars show 95\% percentile
intervals).}
\label{fig:guidance_contrasts}
\end{figure}

On ambiguous requests, passing only the simulated user's distilled
answer lifts strict placement success from 47.5\% (38/80) to 90.0\%
(72/80; 79/79 verifiable first touches). Including the full
question-and-answer (Q\&A) transcript drops success to 66/80
($-7.5$\,pp) while raising calls from 1,432 to 1,625, and reconfirming
already-explicit requests adds only two successes (68 to 70 of 80;
\cref{fig:guidance_contrasts}). On ten new pairs
(\cref{tab:target_guidance}b), System~2 (GPT-6.3~Astra) generated ten
text descriptions from object names and 40 point marks from names and
initial RGB views (37/40 on target). Unconditional marked views
increased calls (1,572 vs.\ 1,465) for only one extra placement (64 vs.\
63 of 80), whereas adding a 3D-consistency fallback---reverting to text
when System~1's first marked-view query lay at least 66.37\,mm from the
mark (11 trials) or lacked valid depth (3 trials)---recovered strict
success to 69/80. Concise \emph{name~+~appearance} text matched 69/80
while consuming 136 fewer calls (1,330 vs.\ 1,466).

\subsection{Large-scale confirmatory replication: object-level pointing saturates (4,096 rollouts)}
An earlier 15-pair exploratory pilot (900 trials across a service
restart) showed a non-significant upward fluctuation when adding Astra
point marks ($45/60 \to 53/60$, uncorrected sign-flip $p=0.098$,
Holm-adjusted $p=1.00$). To settle whether object-level visual marks
offer any systematic advantage over concise text under uniform serving,
we ran a pre-registered, zero-dropout confirmatory study on an
$8\times 8$ crossed grid of eight new assets (three mugs, two bowls,
cookies, popcorn, macaroni box) paired with eight legacy assets (two
layouts $\times$ two target choices $\times$ two executor seed waves =
512 paired blocks $\times$ 8 arms = 4,096 rollouts). All 4,096 episodes
ran \texttt{ETA0-preview-27B-1204} (XML with speculative decoding,
32-motion / 80-call / 850\,s limits) using cached, uncorrected System~2
(GPT-6.3~Astra) versus privileged mask-centroid oracle cues. Each arm
uses a two-letter code \texttt{<view><text>}: the first letter indicates
the initial-view attachment (\texttt{T} = text only, no extra view;
\texttt{U} = unmarked initial view; \texttt{A} = Astra centroid dot;
\texttt{O} = oracle centroid dot), and the second letter indicates the
text-cue source (\texttt{A} = Astra; \texttt{O} = oracle). Every episode
completed cleanly: 0 unverified outcomes, 0 technical errors, and 0
wall-time timeouts (median 171.8\,s, P95 553.8\,s, max 832.7\,s).

\input{tables__cross19_scale}

\Cref{tab:cross19_scale} establishes a decisive null across both strict
1.5\,s release success and environment-native target reward. All four
pre-registered primary contrasts---(1)~Astra point effect over an unmarked
view, $A=\text{AA}-\text{UA}$ ($-2.15$\,pp strict, $[-5.66,+1.37]$;
$-0.39$\,pp native, $[-3.12,+2.34]$); (2)~source-matched point
difference-in-differences, $M=(\text{AA}-\text{UA})-(\text{OO}-\text{UO})$
($+0.20$\,pp strict; $-1.37$\,pp native); (3)~total marked-view contrast
over text alone, $G=(\text{AA}-\text{TA})-(\text{OO}-\text{TO})$
($-1.95$\,pp strict; $-2.54$\,pp native); and (4)~text--point
interaction, $I=(\text{AA}-\text{AO})-(\text{OA}-\text{OO})$
($-3.32$\,pp strict; $-1.76$\,pp native)---yield Holm-adjusted exact pair
sign-flip $p_{\text{Holm}}=1.00$. First-touch accuracy explains why:
concise text alone already reaches 96.7\% (\texttt{TA}) and 97.9\%
(\texttt{TO}), leaving virtually no whole-object identification
headroom. Stratifying by geometry instead isolates the true physical
failure modes: mugs (768 trials, 100.0\% first touch) drop to 41.8\%
strict (35.3\% empty basket, 22.8\% release failure), bowls (512 trials,
100.0\% first touch, 95.7\% native) drop to 54.3\% strict (41.4\%
release failure, with centroid dots hurting up to $-15.6$\,pp), and the
standing macaroni box drops to 48.0\% strict (46.1\% empty), whereas
narrow bottles and cans reach 88.4\% strict with only 1.4\% release
failures.

\subsection{System~0 safety verification and paired three-tier integration}
\label{app:sys0}
\paragraph{1. Transparent System~0 rejection vs.\ silent detours (216 trials).}
In \emph{reject-only} mode, System~0 blocks unsafe motion proposals with
explicit geometric reasons so System~1 replans from the same image; in
\emph{detour} mode, System~0 silently modifies intermediate waypoints
while preserving the commanded endpoint (after two depth-only rejections
on the same observation, further depth conflicts emit a soft warning).
Across 72 matched LIBERO scenarios per mode (12 tasks $\times$ 2 initial
states $\times$ seeds 1234, 2027, 4096; counterbalanced order; 14
interrupted runs replaced; 48 motions, 120 calls, 900\,s on
\texttt{ETA0-preview-27B-1204} without System~2 cues), detours altered
65 paths across 43 episodes, while 32 reject-only and 25 detour
proposals proceeded with depth warnings.

\input{tables__motion}

\Cref{tab:motion_feedback} shows that reject-only System~0 cuts
non-table arm-contact episodes from 13 to 5 and reduces contact ticks
per 1,000 execution ticks by 64\% (13.86 to 4.98; one drawer trial
accounts for 153 of 212 ticks) while lifting strict post-release
placement from 23.6\% to 26.4\% (3 task wins, 3 losses, 6 ties). Silent
detours lower strict success to 20.8\% (15/72). Checking 3,827 proposals
takes only 179\,s total ($\approx 47$\,ms each), whereas System~1
replanning after a rejection takes a median of 19.0\,s---making recovery
latency, not checking speed, the main systems bottleneck.

\paragraph{2. Paired three-tier verification on the aligned \texttt{K24N} baseline (135 trials).}
To test whether always-on three-tier integration improves upon the
aligned standalone System~1 baseline (\texttt{K24N}, ablated separately
in Appendix~\ref{app:compaction}), we ran a fresh paired study across
LIBERO-40 using an independent decoding seed (seed~2027, 120 motions,
360 calls, 3,600\,s, 0 errors or timeouts across 135 episodes and 8,155
verified System~1 calls; \cref{tab:pair_v2}):
(i)~\textbf{Arm~A (Standalone System~1)}: \texttt{ETA0-27B} with
\texttt{K24N} context alone (40 tasks);
(ii)~\textbf{Arm~C (System~1 + Gated System~2 Anchor)}: \texttt{K24N}
plus cached GPT-6.3~Astra initial-frame pixel-coordinate hints
\texttt{[x,y]} (no dot drawn on the image) gated to 15 ambiguous tasks
(40 tasks);
(iii)~\textbf{Arm~D (Full Three-Tier)}: Arm~\texttt{C} plus
repair-first System~0 with bounded one-retry soft depth warnings (40
tasks); and
(iv)~\textbf{Arm~T (System~1 + System~2 Text)}: concise target
name~+~appearance text on the same 15 ambiguous tasks.

\input{tables__pair_v2}

\Cref{tab:pair_v2} establishes three concrete systems conclusions.
First, \emph{aligned standalone System~1 (\texttt{A}) is both the
strongest and most compute-efficient default on standard LIBERO-40}:
\texttt{A} reaches 87.5\% native (35/40; \textbf{90.0\%} combined across
both independent seeds, 72/80: 10/10 on LIBERO-Object and
LIBERO-Spatial, 9/10 on LIBERO-Goal, 6/10 on LIBERO-10, with 33/40
finishing within 600\,s) and 77.5\% strict (31/40) using 1,932 total
calls (48.3/episode, 490\,s mean) and 6 arm-contact episodes (395
ticks), triggering 29 stage rollovers and 22 Block~2 summaries across
10/40 long-horizon tasks (0 on LIBERO-Spatial, 1 on LIBERO-Object, 8 on
LIBERO-Goal, 20 on LIBERO-10; max prompt 99.6K). On the 15 ambiguous
tasks alone, raw \texttt{A} (12/15 native, 11/15 strict, 3 contacts, 729
calls) already matches or exceeds \texttt{T} (11/15 native, 10/15
strict, 8 contacts, 1,087 calls), \texttt{C} (11/15 native, 8/15
strict, 3 contacts, 983 calls), and \texttt{D} (11/15 native, 10/15
strict, 4 contacts, 1,128 calls).
Second, \emph{repair-first System~0 rescues \texttt{C} at virtually
zero call overhead}: across 1,746 checks (271 local repairs across 37
episodes, 9 short-step passes, 87 IK hard rejections, 119 bounded soft
depth warnings), \texttt{D} lifts strict completion from 57.5\%
(23/40) to 70.0\% (28/40; 6 wins vs.\ 1 loss, McNemar $p=0.125$), cuts
total arm-contact ticks by 54.2\% (1,596 to 731), and lowers reasoning
tokens per episode by 6.0\% (43,607 to 40,971; lowest per-response
reasoning at 632 tokens) while adding only $+0.3\%$ calls (2,627 vs.\
2,620).
Third, \emph{always-on \texttt{D} does not clear the deployment bar
against clean \texttt{A}}, trailing by 2 native and 3 strict tasks with
equal contact episodes (6 vs.\ 6) and $+36.0\%$ calls. Forensic
breakdown pinpoints why: \textbf{95.7\%} of \texttt{D}'s net extra
reasoning tokens vs.\ \texttt{A} (328,279 of 343,017) and
\textbf{60.9\%} of net extra calls (423 of 695) came from just
\emph{two} tasks (LIBERO-10~\#3 black bowl into bottom drawer and
LIBERO-Goal~\#9 wine bottle onto rack) trapped in repeated
IK-unreachable hard rejections (11 and 26 hard rejects; 78/87 hard
rejections occurred in the 7 failed episodes). Methodologically, on the
25 ungated tasks, \texttt{A} and \texttt{C} still differed (23/25
vs.\ 20/25 native) and 23/25 matched pairs diverged in first-turn text
despite identical seeds, prompt hashes, and dual-camera hashes due to
serving-side numerical non-determinism; multi-seed replication is
therefore required before attributing single-seed drops on ungated tasks
solely to coordinate hints. Nonetheless, the engineering verdict is
clear: retain standalone \texttt{K24N} System~1 as the default, invoke
System~2 only via distilled language under genuine ambiguity or hard
part affordances, and cap per-task IK rejections whenever System~0 is
active.

\subsection{4-Block context compaction and prompt alignment on LIBERO-40 (160 trials)}
\label{app:compaction}
An initial 15-minute, 48-motion, stride-$K=6$ three-tier diagnostic on
\texttt{ETA0-27B} (JSON interface) confirmed clean single-observation
recovery from System~0 rejections (171 of 239 rejection follow-ups
yielded an immediate valid motion, 12/12 native completions passed
1.5\,s release, only 3/21,341 arm-contact ticks), but timed out on 28/40
tasks because tight budgets and aggressive $K=6$ compaction conflicted
with \texttt{ETA0-27B}'s 128K full-context training distribution. To
isolate compaction stride and prompt drift cleanly across all 40 tasks
of LIBERO-40 (120 motions, 360 calls, 3,600\,s, native reasoning effort,
System~0 off; 160 rollouts, 0 errors), we ran a $2\times 2$ factorial
ablation (\cref{tab:align_v2}) over compaction stride $K\in\{6,24\}$
(number of recent turns retained verbatim in Block~3 before rolling
older turns into Block~2) and extraneous execution-guidance prompt text
(\texttt{G} = guidance text on; \texttt{N} = guidance text off), denoted
\texttt{K6G}, \texttt{K6N}, \texttt{K24G}, and \texttt{K24N}.

\input{tables__align_v2}

\Cref{tab:align_v2} shows that aligning compaction to $K=24$ and
removing extraneous prompt text (\texttt{K24N}) lifts LIBERO-40 native
success from 77.5\% (31/40) to \textbf{92.5\%} (37/40; paired
\texttt{K24N} vs.\ \texttt{K6N}: 6 wins, 0 losses, exact two-sided
McNemar $p=0.0313$) and strict 1.5\,s release success from 65.0\%
(26/40) to \textbf{80.0\%} (32/40; 8 wins, 2 losses, $p=0.109$), while
cutting arm-contact episodes from 8 to 3, total calls by \textbf{40.4\%}
(3,264 to 1,945), and reasoning tokens per episode by \textbf{49.7\%}
(61,078 to 30,716; mean duration 770\,s to 434\,s). Crucially, all six
additional native wins occurred between action steps 9 and 43 rather
than merely from the 120-action budget, and $K=24$ \emph{did} genuinely
exercise stage compaction rather than acting as a no-op: whereas $K=6$
rolled over prematurely on 39/40 tasks (250--270 rollovers),
\texttt{K24N} triggered 24 stage rollovers and 24 LLM-generated Block~2
summaries across 7/40 long-horizon tasks (\texttt{K24G}: 40 rollovers /
39 summaries across 14/40 tasks), keeping peak prompt length safely
bounded at 99.6K inside the 128K window while leaving short- and
medium-horizon trajectories completely uncompacted.

\input{sections__reference_images}

%% file: tables__guidance.tex
\begin{table}[htbp]
  \centering
  \caption{Target selection in 680 LIBERO rollouts. Each row scores 80 intended placements. The two experiments use different object pairs.}
\label{tab:target_guidance}
  \small
  \setlength{\tabcolsep}{3pt}
\begin{tabular*}{\linewidth}{@{\extracolsep{\fill}}llrcrr@{}}
    \toprule
    \textbf{Instruction} & \textbf{Guidance} & \textbf{Rollouts} & \textbf{Strict success} & \textbf{First touch} & \textbf{Calls} \\
    \midrule
    \multicolumn{6}{l}{\emph{(a) Clarification with the original object pairs}} \\
    Ambiguous & None & 40 & 38/80 & 40/80 & 683 \\
        Ambiguous & Answer only & 80 & \textbf{72/80} & 79/79 & 1,432 \\
    Ambiguous & Question and answer & 80 & 66/80 & 78/79 & 1,625 \\
    Explicit & None & 80 & 68/80 & 77/78 & 1,563 \\
    Explicit & Reconfirmation & 80 & 70/80 & 80/80 & 1,531 \\
    \midrule
    \multicolumn{6}{l}{\emph{(b) Target cues with new object pairs}} \\
    Confirmed & Name & 80 & 63/80 & 72/76 & 1,465 \\
        Confirmed & Name + appearance & 80 & \textbf{69/80} & 72/77 & 1,330 \\
    Confirmed & Name + marked view & 80 & 64/80 & 76/79 & 1,572 \\
    Confirmed & Mark with fallback & 80 & \textbf{69/80} & 77/79 & 1,466 \\
    \bottomrule
  \end{tabular*}
\par\smallskip
\begin{minipage}{\linewidth}\footnotesize
First touch counts contact with the intended item alone at first contact with either object, among verifiable trials. Calls include initial probes. We count each unguided rollout once for calls and twice for scoring.
\end{minipage}
\end{table}

%% file: figures__guidance.tex
\begin{tikzpicture}[x=.093cm,y=.55cm,font=\chartfont,text=ink]
  \foreach \x in {-20,-10,10,20,30,40,50}{
    \draw[muted!20] (\x,-.55)--(\x,5.55);
  }
  \draw[muted,thin] (0,-.55)--(0,5.55);
  \foreach \x in {-20,-10,0,10,20,30,40,50}{
    \node[anchor=north,font=\tickfont,text=muted] at (\x,-.62) {$\x$};
  }
  \node[anchor=east,text=muted] at (-23,6.3) {Comparison (A vs.\ B)};
  \node[text=muted] at (15,6.3) {Success rate A (\%) $-$ success rate B (\%)};
  \node[anchor=west,text=muted] at (54,6.3) {Estimate and 95\% interval};
  \draw[muted!20] (-72,2.5)--(91,2.5);
  \foreach \y/\c/\name/\effect/\lo/\hi/\sign in {
    5/mosiblue/{Answer vs.\ no answer}/42.50/35.00/48.75/+,
    4/mosiblue/{Dialogue vs.\ answer}/-7.50/-18.75/5.00/{},
    3/mosiblue/{Reconfirm vs.\ explicit}/2.50/-3.75/10.00/+,
    2/tealink/{Description vs.\ name}/7.50/-2.50/18.75/+,
    1/tealink/{Mark vs.\ name}/1.25/-10.00/12.50/+,
    0/tealink/{Fallback vs.\ mark}/6.25/-1.25/15.00/+}{
      \node[anchor=east] at (-23,\y) {\name};
      \draw[\c,line width=1pt] (\lo,\y)--(\hi,\y);
      \draw[\c] (\lo,\y-.13)--(\lo,\y+.13) (\hi,\y-.13)--(\hi,\y+.13);
      \fill[\c] (\effect,\y) circle(2.25pt);
      \node[anchor=east,text=\c] at (65,\y) {$\sign\effect$};
      \node[anchor=west] at (66,\y) {$[\lo,\,\hi]$};
  }
\end{tikzpicture}

%% file: tables__cross19_scale.tex
\begin{table}[ht]
\centering\tabfont
\setlength{\tabcolsep}{3.5pt}
\caption{\textbf{Confirmatory object-level cue replication across 4,096 rollouts.}
Each row covers 512 paired blocks ($8\times 8$ new-vs.-legacy object grid,
two layouts, two targets, two seed waves; \texttt{ETA0-preview-27B-1204};
0 technical errors, 0 timeouts). Arm codes combine initial-view condition
(\texttt{T}=none, \texttt{U}=unmarked, \texttt{A}=Astra dot,
\texttt{O}=oracle dot) with text source (\texttt{A}=Astra, \texttt{O}=oracle).}
\label{tab:cross19_scale}
\begin{tabular*}{\linewidth}{@{\extracolsep{\fill}}lllrrrrr@{}}
\toprule
Arm & Text source & Initial view & Strict (/512) & Native (/512) & 1st touch & Empty & Rel.\ fail\\
\midrule
TA & Astra & None & 71.7\% (367) & 81.6\% (418) & 96.7\% & 78 & 51 \\
UA & Astra & Unmarked & 71.9\% (368) & 81.6\% (418) & 96.5\% & 77 & 50 \\
AA & Astra & Astra dot & 69.7\% (357) & 81.2\% (416) & 96.7\% & 81 & 59 \\
TO & Oracle & None & 69.3\% (355) & 81.1\% (415) & 97.9\% & 84 & 60 \\
UO & Oracle & Unmarked & 71.7\% (367) & 82.2\% (421) & 98.0\% & 83 & 54 \\
OO & Oracle & Oracle dot & 69.3\% (355) & 83.2\% (426) & 98.0\% & 79 & 70 \\
AO & Astra & Oracle dot & 69.9\% (358) & 80.7\% (413) & 96.7\% & 84 & 55 \\
OA & Oracle & Astra dot & \textbf{72.5\%} (371) & \textbf{85.5\%} (438) & 98.6\% & 68 & 67 \\
\bottomrule
\end{tabular*}
\par\smallskip
\begin{minipage}{\linewidth}\footnotesize
Primary contrasts (strict / native): Astra point effect $A=\text{AA}-\text{UA}$ ($-2.15$ / $-0.39$\,pp),
source-matched difference-in-differences $M=(\text{AA}-\text{UA})-(\text{OO}-\text{UO})$ ($+0.20$ / $-1.37$\,pp),
marked-view vs.\ text-only contrast $G=(\text{AA}-\text{TA})-(\text{OO}-\text{TO})$ ($-1.95$ / $-2.54$\,pp),
and text--point interaction $I=(\text{AA}-\text{AO})-(\text{OA}-\text{OO})$ ($-3.32$ / $-1.76$\,pp).
All four Holm-adjusted exact pair sign-flip $p$-values equal 1.00.
\end{minipage}
\end{table}

%% file: tables__motion.tex
\begin{table}[htbp]
  \centering
  \caption{Checks on 72 LIBERO scenarios per mode. Native success uses the simulator predicate. Strict success also requires the task to remain solved for 1.5\,s after release.}
\label{tab:motion_feedback}
  \small
  \setlength{\tabcolsep}{3pt}
\begin{tabular*}{\linewidth}{@{\extracolsep{\fill}}lcrrrr@{}}
    \toprule
    \textbf{Mode} & \textbf{Strict success} & \textbf{Native} & \textbf{Timeouts} & \multicolumn{2}{c}{\textbf{Arm contact}} \\
    \cmidrule(l){5-6}
    & & & & Episodes & Ticks / 1,000 \\
    \midrule
    Off & 23.6\% (17/72) & 20 & 52 & 13 & 13.86 \\
        Reject only & \textbf{26.4\%} (19/72) & 20 & 52 & 5 & 4.98 \\
    Detour & 20.8\% (15/72) & 19 & 53 & 7 & 4.16 \\
    \bottomrule
  \end{tabular*}
\par\smallskip
\begin{minipage}{\linewidth}\footnotesize
Contact counts arm links touching objects other than the table. The final column reports contact ticks per 1,000 execution ticks.
\end{minipage}
\end{table}

%% file: tables__pair_v2.tex
\begin{table}[ht]
\centering\smalltab
\setlength{\tabcolsep}{3pt}
\caption{\textbf{Paired three-tier verification on the aligned \texttt{K24N} LIBERO-40 baseline (135 rollouts).}
All arms run \texttt{ETA0-27B} (JSON interface, stride $K=24$, independent seed~2027,
120 motions, 360 calls, 3,600\,s, 0 errors). Upper block covers all 40 tasks;
lower block isolates the 15 ambiguity-gated tasks.}
\label{tab:pair_v2}
\begin{tabular*}{\linewidth}{@{\extracolsep{\fill}}lrrrrrrr@{}}
\toprule
Arm & Native & Strict & Contact eps & Ticks & Calls & Tok/ep & s/ep\\
\midrule
\multicolumn{8}{l}{\emph{All 40 LIBERO tasks}}\\
\textbf{A (Standalone System~1, K24N)} & \textbf{87.5\%} (35/40) & \textbf{77.5\%} (31/40) & \textbf{6} & \textbf{395} & \textbf{1,932} & \textbf{32,396} & \textbf{490} \\
C (System~1 + gated S2 \texttt{[x,y]}) & 77.5\% (31/40) & 57.5\% (23/40) & 8 & 1,596 & 2,620 & 43,607 & 659 \\
D (C + repair-first System~0) & 82.5\% (33/40) & 70.0\% (28/40) & \textbf{6} & 731 & 2,627 & 40,971 & 625 \\
\midrule
\multicolumn{8}{l}{\emph{15 ambiguity-gated tasks only}}\\
\textbf{A (Raw LIBERO prompt)} & \textbf{80.0\%} (12/15) & \textbf{73.3\%} (11/15) & \textbf{3} & \textbf{347} & \textbf{729} & \textbf{31,697} & \textbf{519} \\
T (System~2 name + appearance text) & 73.3\% (11/15) & 66.7\% (10/15) & 8 & 1,727 & 1,087 & 51,200 & 829 \\
C (System~2 \texttt{[x,y]} hint) & 73.3\% (11/15) & 53.3\% (8/15) & \textbf{3} & 643 & 983 & 49,517 & 754 \\
D (C + repair-first System~0) & 73.3\% (11/15) & 66.7\% (10/15) & 4 & 479 & 1,128 & 46,336 & 740 \\
\bottomrule
\end{tabular*}
\par\smallskip
\begin{minipage}{\linewidth}\footnotesize
Calls include Block~2 compaction summaries (22/38/34 across 29/44/37 rollovers on 40 tasks;
10/17/18/19 on 15 tasks); Tok/ep reports mean reasoning tokens per episode. Paired \texttt{C} $\to$ \texttt{D} recovers $+12.5$\,pp strict
(6 wins / 1 loss, McNemar $p=0.125$) and cuts contact ticks by 54.2\% at $+0.3\%$ calls and $-6.0\%$
reasoning tokens/ep (lowest per-response reasoning: 632 vs.\ 678 for \texttt{A}), whereas 95.7\% of
\texttt{D}'s net extra reasoning tokens vs.\ \texttt{A} come from two tasks trapped in repeated IK
rejections (LIBERO-10~\#3 and LIBERO-Goal~\#9). Combined two-seed standalone \texttt{K24N} System~1
reaches 90.0\% native (72/80) and 78.8\% strict (63/80).
\end{minipage}
\end{table}

%% file: tables__align_v2.tex
\begin{table}[ht]
\centering\smalltab
\setlength{\tabcolsep}{3pt}
\caption{\textbf{4-Block compaction stride and prompt drift on LIBERO-40 (160 rollouts).}
All four arms run standalone System~1 (\texttt{ETA0-27B}, JSON interface, 120 motions,
360 calls, 3,600\,s, System~0 off, 0 errors). Config codes combine stride $K\in\{6,24\}$
with extra execution-guidance prompt text (\texttt{G}=on, \texttt{N}=off).}
\label{tab:align_v2}
\begin{tabular*}{\linewidth}{@{\extracolsep{\fill}}lcrrrrrr@{}}
\toprule
Config & $K$ / Guidance & Native (/40) & Strict (/40) & Rollovers (eps) & Total calls & Tok/ep & Mean s/ep\\
\midrule
K6N & 6 / Off & 77.5\% (31) & 65.0\% (26) & 250 (39) & 3,264 & 61,078 & 770 \\
K6G & 6 / On & 77.5\% (31) & 72.5\% (29) & 270 (39) & 2,789 & 64,196 & 796 \\
K24G & 24 / On & 80.0\% (32) & 65.0\% (26) & 40 (14) & 2,292 & 40,733 & 590 \\
\textbf{K24N} & \textbf{24 / Off} & \textbf{92.5\%} (37) & \textbf{80.0\%} (32) & \textbf{24 (7)} & \textbf{1,945} & \textbf{30,716} & \textbf{434} \\
\bottomrule
\end{tabular*}
\par\smallskip
\begin{minipage}{\linewidth}\footnotesize
Total calls include Block~2 compaction summaries (0/0/39/24 for K6N/K6G/K24G/K24N); Tok/ep reports mean reasoning tokens per episode.
Aligned \texttt{K24N} beats \texttt{K6N} by $+15.0$\,pp native (6 wins / 0 losses, exact McNemar $p=0.0313$)
while cutting total calls by 40.4\% and reasoning tokens per episode by 49.7\%, still triggering
24 real stage rollovers across 7 long-horizon tasks (peak prompt 99.6K $<$ 128K).
\end{minipage}
\end{table}

%% file: sections__reference_images.tex
\subsection{Part-Level Affordances vs.\ the Static Reference Image Tax}
\label{app:reference_image}

\paragraph{1. Five-arm part-level affordance study (320 rollouts).}
Because \cref{tab:cross19_scale} showed that mugs, bowls, standing flat
boxes, and articulated fixtures fail during grasping and actuation
rather than whole-object identification, we assembled 64 targeted
scenarios (16 mugs, 16 bowls, 16 standing macaroni boxes from our
audited scenes, plus 16 articulated LIBERO cabinet-drawer, stove-knob,
and bowl-in-drawer initial states) and ran five strictly paired arms on
\texttt{ETA0-preview-27B-1204} (XML with speculative decoding, 32
motions, 80 calls, 850\,s; four 850\,s timeouts counted as failures
under intention-to-treat, ITT, across all $N=64$ scenarios):
(i)~\emph{Base-Text}: confirmed target instruction only;
(ii)~\emph{Centroid-Dot}: object centroid mark on the initial view;
(iii)~\emph{Astra-Affordance-Text}: zero-privilege System~2
(GPT-6.3~Astra given only the raw $512\times 512$ RGB frame and public
goal, with no manual edits) outputting a concise part-level grasp
strategy as pure text with no extra image;
(iv)~\emph{Astra-Affordance-Point}: the exact same System~2 text advice
plus Astra's predicted functional grasp-part dot on the initial view;
and
(v)~\emph{Oracle-Affordance-Point}: privileged simulator 3D-to-2D
projected part truth (mug rim/handle, bowl rim wall, box narrow top
edge, drawer handle bar, stove rotary knob) plus canonical part text.

Offline auditing against 3D simulator ground truth proves that
uncorrected GPT-6.3~Astra locates functional grasp parts accurately from
raw RGB alone: 100\% valid outputs and mask hits, 98.4\% within 22\,px
(100.0\% within 30\,px), and \textbf{4.0\,px overall median error}
(1.4\,px on articulated handles/knobs, 2.5\,px on bowl rims, 9.7\,px on
mug rims/handles, 10.0\,px on flat-box top edges).

\input{tables__affordance}

\Cref{tab:affordance} reveals two decisive findings. First, \emph{real
part-level language guidance from System~2 unlocks large,
compute-efficient gains}: \emph{Astra-Affordance-Text} lifts
environment-native success from 54.7\% (35/64) to \textbf{75.0\%}
(48/64; $+20.31$\,pp, 95\% bootstrap CI $[+4.69,+34.38]$, 20 wins / 37
ties / 7 losses, exact two-sided $p=0.0187$) and strict 1.5\,s success
from 34.4\% (22/64) to \textbf{50.0\%} (32/64; $+15.62$\,pp, CI
$[0.00,+31.25]$, $p=0.0874$), with zero timeouts and the \emph{lowest}
System~1 call count of all five arms (29.8 vs.\ 34.8 calls/episode,
$-14.4\%$). Gains concentrate on standing flat boxes ($37.5\% \to
75.0\%$ native, $+37.5$\,pp) and articulated fixtures ($43.8\% \to
75.0\%$ native, $+31.2$\,pp; strict $18.8\% \to 43.8\%$). Second,
\emph{attaching the static marked image degrades the exact same advice}:
despite 4.0\,px marking accuracy, \emph{Astra-Affordance-Point} drops
back to 62.5\% native ($-12.50$\,pp vs.\ \emph{Astra-Affordance-Text})
and 40.6\% strict ($-9.38$\,pp), trailing pure-text Astra on bowls
($68.8\%$ vs.\ $93.8\%$ native) and fixtures ($56.2\%$ vs.\ $75.0\%$
native). Even privileged \emph{Oracle-Affordance-Point} (68.8\% native,
48.4\% strict) does not surpass zero-privilege
\emph{Astra-Affordance-Text} overall, although it reaches 100.0\% native
on bowls while still losing 7/16 at release---showing that residual bowl
release failures require low-level control rather than better
perception.

\paragraph{2. Isolating the static reference image on LIBERO-40 (120 trials).}
To verify the mechanism behind the static-image penalty directly on
\texttt{ETA0-27B} (JSON interface with reject-only System~0, 22.5~min,
48 motions, 120 calls, initial state~0, seed~1234), we held all 50
cached System~2 target descriptions identical across three arms while
toggling only an additional persisted copy of the initial external view:
none, unmarked plain image, or magenta-marked image.

\input{tables__reference_image}

\Cref{tab:reference_image} confirms the static-image tax directly:
simply appending an unmarked initial image drops strict completions from
\textbf{22/40} to 15/40 (slowing median duration from 1,111\,s to
1,204\,s), and adding magenta marks recovers only one task (16/40; eight
gains, seven losses; median paired reasoning shift $+7.2$ tokens/call,
95\% CI $[-70.8,+62.9]$; Holm-adjusted McNemar and sign tests both
$p=1.00$).

\subsection{Design Principles for Optimal Multi-Level Coordination}
Synthesizing all six studies yields four concise principles aligning
System~2, System~1, and System~0 with generalization, safety, and
compute efficiency:
\begin{enumerate}
  \item \textbf{Gate and distill System~2 handoffs.} Intervene when user
  intent is ambiguous ($+42.5$\,pp) or manipulation requires non-obvious
  part affordances ($+20.3$\,pp native, $-14.4\%$ calls), passing
  concise directives rather than raw Q\&A transcripts ($-7.5$\,pp) or
  redundant confirmations.
  \item \textbf{Prefer concise language over persistent static images.}
  Because System~1 already achieves 97\%--100\% whole-object first touch
  from text and persistent static reference views compete with live
  observations ($-7$ tasks on LIBERO-40; $-12.5$\,pp native even with
  4.0\,px-accurate part marks), pure language is the leanest and
  strongest System~2-to-System~1 interface.
  \item \textbf{Match 4-Block compaction stride to training context.}
  Avoid over-aggressive compaction ($K=6$, rolling over on 39/40 tasks)
  and out-of-distribution prompt injections; aligned $K=24$ compaction
  leaves short/medium trajectories intact while still compacting
  long-horizon tasks under 100K tokens, lifting LIBERO-40 native success
  from 77.5\% to 92.5\% (90.0\% two-seed mean) and cutting reasoning
  tokens by 49.7\%.
  \item \textbf{Keep System~0 repair-first, transparent, and retry-bounded.}
  Explicit geometric rejections cut arm contact by 64\% on
  \texttt{ETA0-preview-27B-1204} and outperform silent detours, while
  repair-first checks with bounded soft depth warnings recover
  $+12.5$\,pp strict success and cut contact ticks by 54.2\% over
  anchored execution at $+0.3\%$ call overhead. Because repeated IK hard
  rejections on just two tasks generated 95.7\% of Arm~\texttt{D}'s net
  extra reasoning tokens against standalone \texttt{K24N} System~1
  (87.5\% native, 1,932 calls), System~0 must cap per-task IK retries
  and remain gated rather than always-on when standalone System~1
  already excels.
\end{enumerate}

%% file: tables__affordance.tex
\begin{table}[ht]
\centering\tabfont
\setlength{\tabcolsep}{3.5pt}
\caption{\textbf{Part-level affordance study across 64 hard-geometry scenarios (320 rollouts).}
All arms run \texttt{ETA0-preview-27B-1204} under intention-to-treat (ITT, $N=64$ per arm;
four 850\,s timeouts counted as failures). Category columns report strict / environment-native
success out of 16.}
\label{tab:affordance}
\begin{tabular*}{\linewidth}{@{\extracolsep{\fill}}lrrrrrrr@{}}
\toprule
Arm & Strict & Native & Mugs & Bowls & Flat box & Fixtures & Calls\\
\midrule
Base-Text & 34.4\% (22) & 54.7\% (35) & 6/8 & 7/14 & 6/6 & 3/7 & 34.8 \\
Centroid-Dot & 40.6\% (26) & 60.9\% (39) & 7/10 & 8/14 & 9/9 & 2/6 & 32.6 \\
\textbf{Astra-Affordance-Text} & \textbf{50.0\%} (32) & \textbf{75.0\%} (48) & 7/9 & 8/15 & 10/12 & \textbf{7/12} & \textbf{29.8} \\
Astra-Affordance-Point & 40.6\% (26) & 62.5\% (40) & 6/8 & 5/11 & 9/12 & 6/9 & 31.7 \\
Oracle-Affordance-Point & 48.4\% (31) & 68.8\% (44) & 7/9 & \textbf{9/16} & \textbf{11/11} & 4/8 & 31.0 \\
\bottomrule
\end{tabular*}
\par\smallskip
\begin{minipage}{\linewidth}\footnotesize
Zero-privilege System~2 \emph{Astra-Affordance-Text} beats \emph{Base-Text} by $+20.31$\,pp native
(95\% bootstrap CI $[+4.69,+34.38]$, exact two-sided $p=0.0187$) and $+15.62$\,pp strict
(CI $[0.00,+31.25]$, $p=0.0874$) with zero timeouts and the fewest System~1 calls. Adding Astra's
4.0\,px-accurate marked initial image drops performance by $-12.50$\,pp native ($-9.38$\,pp strict).
\end{minipage}
\end{table}

%% file: tables__reference_image.tex
\begin{table}[ht]
\centering\tabfont
\caption{\textbf{Reference images on the same 40 LIBERO tasks.} All trials
use descriptions and live camera views. Strict success requires the
simulator goal and a 1.5\,s release check.}
\label{tab:reference_image}
\begin{tabular*}{\linewidth}{@{\extracolsep{\fill}}lrrrrrrr@{}}
\toprule
Extra image & Native & Strict & Timeouts & Replies & Tokens/call & s/call & s/task\\
\midrule
None & 23/40 & \textbf{22/40} & 16 & 1,984 & 679.9 & 16.80 & 1,111 \\
Plain & 20/40 & 15/40 & 19 & 2,141 & 685.2 & 16.72 & 1,204 \\
Marked & 21/40 & 16/40 & 17 & 2,107 & 664.4 & 16.27 & 1,139 \\
\bottomrule
\end{tabular*}
\par\smallskip
\begin{minipage}{\linewidth}\footnotesize
Replies exclude reviews and 44 calls cut short by the time limit.
For reasoning tokens and seconds per call, we average within tasks and
report the median across tasks. The last column gives median episode duration.
\end{minipage}
\end{table}

%% file: sections__experience.tex
\section{Reusing Notes Across Sessions}
\label{sec:notes}

\subsection{Experimental protocol and memory mechanism}
The main paper examines adaptation through weight updates and online multi-tier coordination.
Here we test a complementary question: when the weights of \texttt{ETA0-27B} stay completely frozen, can natural-language notes accumulated from past episodes improve manipulation across sessions, and where does this approach break down?
Our controlled simulation study gives a bounded answer: written notes raise success and trim redundant actions on repeated tasks where the model already has partial competence, yet introduce non-monotonic fluctuations, fail to rescue zero-baseline tasks, and do not transfer to new tasks under exact-name retrieval.

\begin{figure}[ht]
\centering
\includegraphics[width=\linewidth]{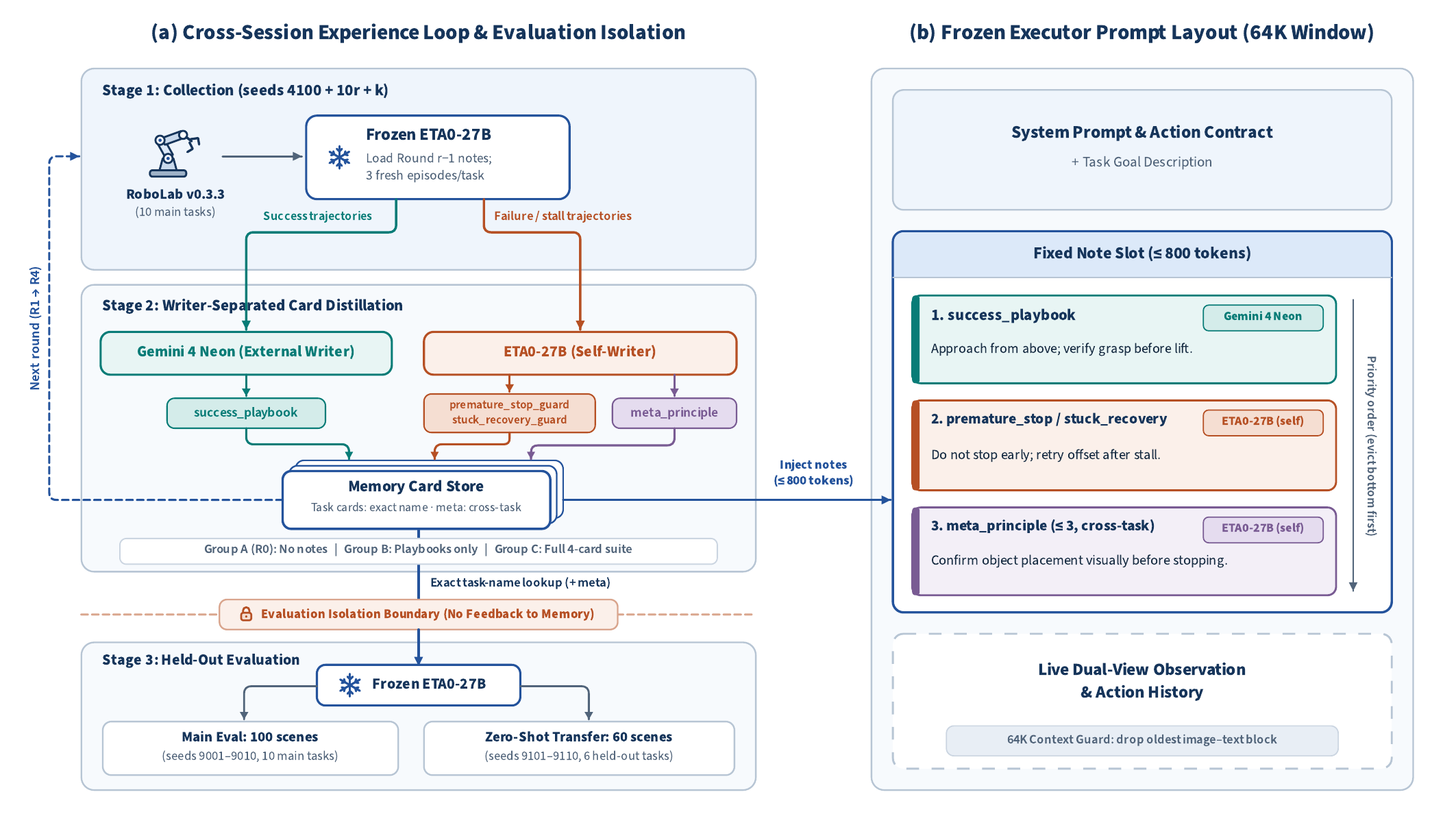}
\caption{\textbf{Cross-session experience accumulation protocol and frozen-executor prompt layout.}
\textbf{a}~Across four rounds (R1--R4), a weight-frozen \texttt{ETA0-27B} collects three fresh episodes per task on 10 RoboLab~v0.3.3 main tasks using disjoint seeds ($4100 + 10r + k$, $k \in \{0,1,2\}$).
Writer roles are separated: Gemini~4~Neon distills \texttt{success\_playbook} cards from successful trajectories, whereas \texttt{ETA0-27B} writes \texttt{premature\_stop\_guard}, \texttt{stuck\_recovery\_guard}, and cross-task \texttt{meta\_principle} cards from failure and stall trajectories.
Each group updates only its own store; evaluation trajectories on the fixed 100-scene main split (\texttt{9001--9010}) and the 60-scene zero-shot transfer split (\texttt{9101--9110}) never feed back into memory.
\textbf{b}~At episode start, up to 800 tokens of notes are prepended to a fixed prompt slot in strict priority order (\texttt{success\_playbook} $\to$ guards $\to$ up to three \texttt{meta\_principle} cards, evicting trailing cards first when the cap fills), ahead of live dual-view observations managed by a shared 64,000-token context guard.
Single-line card texts shown in \textbf{b} are illustrative excerpts.}
\label{fig:notes_pipeline}
\end{figure}

The unit of memory is a short natural-language note (``card'', 100--300 tokens) prepended to a fixed slot at the start of an episode.
We organize cards into four types: \texttt{success\_playbook} (reusable steps distilled from successful trajectories), \texttt{premature\_stop\_guard} (conditions under which the agent should not stop early), \texttt{stuck\_recovery\_guard} (recovery actions for repeated stalls), and \texttt{meta\_principle} (up to three cross-task rules).
Authorship is deliberately separated: Gemini~4~Neon writes \texttt{success\_playbook} cards from successful trajectories, whereas \texttt{ETA0-27B} writes both guard types and \texttt{meta\_principle} cards; the frozen \texttt{ETA0-27B} checkpoint executes every rollout.
Each task receives at most 800 tokens of notes in fixed priority order (\texttt{success\_playbook} $\to$ \texttt{premature\_stop\_guard}/\texttt{stuck\_recovery\_guard} $\to$ \texttt{meta\_principle}), dropping trailing cards once the budget fills (\cref{fig:notes_pipeline}b).
Task-specific cards are retrieved by exact task-name match, while \texttt{meta\_principle} cards apply across tasks (\cref{fig:notes_pipeline}a).

All experiments run in Isaac Sim--based RoboLab~v0.3.3~\citep{robolab} with one episode per isolated process (6--8\,min wall-clock time) and a shared 64,000-token context guard that drops the oldest image--text observation block whenever the next turn is predicted to exceed the limit based on server-reported \texttt{prompt\_tokens}.
To select the task suite, we first pre-screened all 120 RoboLab tasks at three seeds each (344 scored episodes): only nine episodes succeeded natively across six tasks.
We form our 10 main tasks from all six non-zero tasks (\texttt{Cooking\-Clear\-Plate\-Task}, \texttt{Pick\-Glasses\-Task}, \texttt{Grab\-A\-Fruit\-Task}, \texttt{Reorient\-White\-Mugs\-Task}, \texttt{Take\-Measuring\-Spoon\-Out\-Task}, and \texttt{Unstack\-Rubiks\-Cube\-Task}) together with four hard tasks that scored 0/3 and ended exclusively via \texttt{user\_stopped} (\texttt{Bowl\-Stacking\-Left\-On\-Right\-Task}, \texttt{Mustard\-In\-Left\-Bin\-Task}, \texttt{Butter\-Above\-Raisin\-Task}, and \texttt{Pick\-Up\-Blue\-Pitcher\-Task}).
Six additional held-out tasks never enter memory construction and test zero-shot transfer after the final round: three near-transfer tasks changing direction or target container on familiar objects, and three far-transfer tasks with new objects.
We compare three conditions across four update rounds (R1--R4): Group~A (no notes, evaluated once at R0), Group~B (\texttt{success\_playbook} only), and Group~C (all four card types).
In each round $r$, Groups~B and~C load their round-$(r{-}1)$ cards (empty at R1), collect three fresh episodes per main task using disjoint seeds ($4100 + 10r + k$, $k \in \{0,1,2\}$), update only their own notes from their own collection trajectories, and evaluate on 100 fixed main scenes (10 tasks $\times$ seeds \texttt{9001--9010}).
Evaluation and transfer trajectories (seeds \texttt{9101--9110}) never feed back into memory.
We logged 1,317 of 1,320 planned episodes: 237 of 240 collection episodes, all 900 main evaluations, and all 180 transfer episodes.

\subsection{Repeated-task progression, scene flips, and capability floor}
On the fixed 100-scene main evaluation set (\cref{fig:notes_rounds}a, \cref{tab:notes_main}), reusing written notes yields a net gain over the no-notes baseline.
Group~A solves 15.0\% (15/100) of scenes at R0.
After four rounds, Group~B reaches 20.0\% (20/100, $+5.0$\,pp) and Group~C reaches 23.0\% (23/100, $+8.0$\,pp).
Because Group~B uses only Gemini-4-Neon-distilled playbooks while Group~C layers \texttt{ETA0-27B}-written guards and principles on top, external trajectory distillation accounts for most of the headline gain, with self-written reminders adding a modest $+3.0$\,pp margin.

\input{figures__notes_rounds}

\input{tables__notes_main}

Matching scenes by exact task and seed shows that these aggregate gains hide substantial policy churn.
Moving from R0 Group~A (15/100) to R4 Group~C (23/100) involves 18 scene-level flips: 13 failures turn into successes, while 5 previously solved scenes fail.
R4 Group~B exhibits even more churn relative to R0 Group~A, with 23 flips ($+14$ / $-9$), and directly comparing R4 Group~C against R4 Group~B yields 10 wins and 7 losses.
Self-written guard cards reduce regressions relative to playbooks alone, but prepending notes still alters rollout trajectories broadly rather than stacking strictly monotonic wins.

Stratifying the 10 main tasks by pre-screening competence exposes a sharp capability floor (\cref{tab:notes_main}, lower block).
On the six tasks with non-zero baseline success (60 scenes), performance rises from 15/60 (25.0\%) at R0 to 19/60 (31.7\%) in R4 Group~B and 21/60 (35.0\%) in R4 Group~C.
On the four zero-baseline tasks (40 scenes), Group~A scores 0/40 and four rounds of notes lift Group~C to only 2/40 (5.0\%, Group~B 1/40).
Termination records confirm the same boundary (\cref{fig:notes_rounds}b): across all rounds and conditions, voluntary premature stops (\texttt{user\_stopped}) remain the dominant failure outcome (56--69 of 100 episodes per round).
Textual reminders stabilize partially mastered behaviors, but rarely unlock tasks where the frozen policy lacks basic execution skill.

\subsection{Non-monotonic regression in round two}
Group~C does not climb smoothly: after jumping to 22/100 in R1, it drops back to 15/100 in R2 before recovering to 20/100 in R3 and 23/100 in R4 (\cref{tab:notes_main}).
A natural hypothesis is prompt overflow---as higher-priority playbooks accumulate, they saturate the 800-token cap and evict \texttt{meta\_principle} cards.
Auditing two individual tasks (10 scenes each) rules out token overflow as a sufficient explanation.
On \texttt{CookingClearPlateTask}, R2 notes indeed expand from 689 tokens (1 playbook, 2 stuck guards, 3 principles; 8/10 solved) to 798 tokens (2 playbooks, 2 stuck guards; all 3 principles evicted), coinciding with a drop to 5/10.
On \texttt{UnstackRubiksCubeTask}, however, adding a playbook in R2 brings the prompt to only 653 tokens---leaving all three \texttt{meta\_principle} cards intact---yet success plunges from 8/10 to 2/10.
In R3, once injected notes approach 800 tokens and evict the general principles, success on the cube task rebounds to 5/10 and reaches 7/10 in R4.

Prompt capacity alone therefore cannot explain the R2 dip.
Because newly distilled cards enter the prompt without pre-admission validation gating, lower-quality playbooks or phrasing conflicts between new steps and existing guards can destabilize a task from one round to the next, magnified by small per-task sample sizes (10 scenes).

\subsection{Execution efficiency and initialization-bias audit}
Measuring whether notes make successful rollouts faster requires separating pooled medians from matched-scene medians (\cref{tab:notes_efficiency}).
Pooled across all succeeded episodes, R4 Group~C reduces median action calls from 15.0 to 12.0 and median wall-clock time from 151.1\,s to 126.2\,s relative to R0 Group~A.
That wall-clock drop, however, is confounded by a changing set of solved scenes that includes newly solved short-horizon episodes.
Restricted to the 10 identical scenes solved by both R0 Group~A and R4 Group~C, median action calls still fall markedly from 22.5 to 15.5, confirming fewer wasted attempts, yet median wall-clock time rises slightly from 165.4\,s to 177.2\,s.
In-context notes trim redundant exploration but do not accelerate per-turn reasoning or environment latency.

\begingroup
\renewcommand{\arraystretch}{1.0}
\setlength{\intextsep}{7pt}
\setlength{\parskip}{3pt}
\input{tables__notes_efficiency}

Replaying trajectories also uncovered an initialization quirk in \texttt{UnstackRubiksCubeTask}: episodes sometimes begin with a single cube already resting unstacked on the table while the grader checks \texttt{pick\_and\_place\_on\_surface}, permitting 2--5 action completions (three of R0 Group~A's four cube successes; R4 Group~C solves 7/10).
To check whether this task drives our headline result, we exclude it and re-score the remaining 90 scenes (\cref{tab:notes_main}).
R0 Group~A achieves 11/90 (12.2\%) and R4 Group~C achieves 16/90 (17.8\%), narrowing the net gain from $+8.0$\,pp to $+5.6$\,pp ($+9$ / $-4$ paired flips).
The positive within-task trend survives the audit, but its margin is modest, underscoring the importance of auditing task initializations and graders directly.

\subsection{Zero-shot transfer to new tasks and design takeaways}
After freezing R4 notes, we evaluated all three conditions once on the six held-out tasks (60 scenes; \cref{tab:notes_transfer}).
Group~A solves 3/60 (5.0\%), Group~B solves 4/60 (6.7\%), and Group~C solves 1/60 (1.7\%: 0/30 on near-transfer, 1/30 on far-transfer).
Two diagnostic findings emerge.
First, because Group~B contains only task-specific playbooks retrieved by exact task name, it injects zero cards on all six held-out tasks and acts as a repeat no-notes run of Group~A.
Their aggregate difference (4/60 vs.\ 3/60) and opposite per-task swings---2 vs.\ 0 on \texttt{MustardAboveRaisinTask} and 0 vs.\ 2 on \texttt{GrabABagelTask}---directly calibrate baseline single-run variance.
Second, injecting all three \texttt{meta\_principle} cards (159 tokens) in Group~C yields no transfer benefit: exact task-name matching prevents near-transfer tasks from reusing concrete playbooks learned on mirrored, same-object main tasks, while abstract rules alone do not carry over zero-shot.

\input{tables__notes_transfer}

\Needspace{10\baselineskip}
Taken together, these measurements clarify three practical boundaries for cross-session textual memory on a frozen embodied policy (connecting back to Section~\ref{sec:discussion}):
\setlength{\leftmargini}{1.3em}
\begin{itemize}
  \setlength{\itemsep}{2pt}
  \setlength{\parskip}{0pt}
  \setlength{\parsep}{0pt}
  \item \textbf{Capability floor.} Natural-language notes raise success on partially mastered tasks (25.0\% to 35.0\%) and cut paired action counts (22.5 to 15.5), but rarely break through zero-baseline tasks (0/40 to 2/40).
  \item \textbf{Pre-admission gating.} Updating prompts without holdout or replay validation causes non-monotonic rounds (22\% $\to$ 15\% $\to$ 23\%) and substantial scene-level churn; candidate notes require verification before promotion.
  \item \textbf{Retrieval and representation.} Exact task-name lookup blocks near-transfer reuse, and generic textual principles do not generalize zero-shot. Overcoming this ceiling will require semantic or object-similarity retrieval and, ultimately, richer reusable abstractions than short prompt text alone.
\end{itemize}
\endgroup

%% file: figures__notes_rounds.tex
\begin{figure}[ht]
\centering
\resizebox{\linewidth}{!}{%
\begin{tikzpicture}[font=\chartfont,text=ink,inner sep=1pt]
\node[anchor=west] at (0, 5.25){\panel{a}\enspace\panelname{Repeated-task success (100 scenes)}};
\begin{scope}[shift={(0.55, 0.55)}, x=1.08cm, y=0.145cm]
  \foreach \y in {0,5,10,15,20,25,30}{
    \draw[grid,line width=.36pt] (0,\y)--(4.18,\y);
    \node[left=4pt,text=muted,font=\tickfont] at (0,\y){\y\%};
  }
  \foreach \x/\lab in {0/R0,1/R1,2/R2,3/R3,4/R4}{
    \node[below=5pt,text=muted,font=\tickfont] at (\x,0){\lab};
  }
  \node[below=17pt,text=muted,font=\chartfont] at (2,0){Collection round};

  \draw[muted!75,densely dashed,line width=.8pt] (0,15)--(4.18,15);
  \draw[grid!90!muted,densely dotted,line width=.6pt] (2,0)--(2,27.5);
  \node[above=1pt,text=muted,font=\tickfont] at (2,27.5){R2 dip};

  \draw[ochre,dashed,line width=1.15pt,line join=round]
    (0,15) -- (1,13) -- (2,14) -- (3,20) -- (4,20);
  \foreach \x/\y in {1/13,2/14,3/20,4/20}{
    \filldraw[fill=ochre,draw=white,line width=.55pt] (\x,\y) circle (2.2pt);
  }
  \node[below=4pt,text=ochre,font=\tickfont\bfseries] at (1,13){13};
  \node[below=4pt,text=ochre,font=\tickfont\bfseries] at (2,14){14};

  \draw[mosiblue,line width=1.6pt,line join=round]
    (0,15) -- (1,22) -- (2,15) -- (3,20) -- (4,23);
  \foreach \x/\y in {0/15,1/22,2/15,3/20,4/23}{
    \filldraw[fill=mosiblue,draw=white,line width=.6pt] (\x,\y) circle (2.5pt);
  }
  \filldraw[fill=muted,draw=white,line width=.6pt] (0,15) circle (2.4pt);

  \node[above=4pt,text=mosiblue,font=\tickfont\bfseries] at (1,22){22};
  \node[above=4pt,text=mosiblue,font=\tickfont\bfseries] at (2,15){15};
  \node[above=4pt,text=mosiblue,font=\tickfont\bfseries] at (3,20){20};

  \draw[mosiblue!70,line width=.5pt] (4.06,23) -- (4.30,23.8);
  \node[anchor=west,text=mosiblue,font=\tickfont\bfseries] at (4.34,23.8){Full suite (C)\enspace 23\%};
  \draw[ochre!70,line width=.5pt] (4.06,20) -- (4.30,19.2);
  \node[anchor=west,text=ochre,font=\tickfont\bfseries] at (4.34,19.2){Playbooks (B)\enspace 20\%};
  \node[anchor=west,text=muted,font=\tickfont] at (4.34,15){No notes (A)\enspace 15\%};
\end{scope}

\draw[grid,line width=.5pt] (7.65, 0.25)--(7.65, 5.35);

\node[anchor=west] at (8.05, 5.25){\panel{b}\enspace\panelname{Failure modes across rounds (100 scenes)}};
\begin{scope}[shift={(8.65, 0.55)}, x=1.08cm, y=0.0545cm]
  \foreach \y in {0,20,40,60,80}{
    \draw[grid,line width=.36pt] (0,\y)--(4.18,\y);
    \node[left=4pt,text=muted,font=\tickfont] at (0,\y){\y\%};
  }
  \foreach \x/\lab in {0/R0,1/R1,2/R2,3/R3,4/R4}{
    \node[below=5pt,text=muted,font=\tickfont] at (\x,0){\lab};
  }
  \node[below=17pt,text=muted,font=\chartfont] at (2,0){Collection round};

  \draw[ochre!60,dashed,line width=1.05pt,line join=round]
    (0,64) -- (1,69) -- (2,58) -- (3,60) -- (4,56);
  \foreach \x/\y in {1/69,2/58,3/60,4/56}{
    \filldraw[fill=ochre!65,draw=white,line width=.5pt] (\x,\y) circle (2.0pt);
  }
  \draw[ochre,line width=1.55pt,line join=round]
    (0,64) -- (1,67) -- (2,62) -- (3,59) -- (4,61);
  \foreach \x/\y in {0/64,1/67,2/62,3/59,4/61}{
    \filldraw[fill=ochre,draw=white,line width=.55pt] (\x,\y) circle (2.4pt);
  }
  \node[above=4pt,text=ochre,font=\tickfont\bfseries] at (0,64){64};
  \node[above=4pt,text=ochre!75,font=\tickfont] at (1,69){69};
  \node[below=4pt,text=ochre,font=\tickfont\bfseries] at (1,67){67};

  \draw[lavender!60,dashed,line width=1.05pt,line join=round]
    (0,22) -- (1,18) -- (2,28) -- (3,20) -- (4,24);
  \foreach \x/\y in {1/18,2/28,3/20,4/24}{
    \filldraw[fill=lavender!65,draw=white,line width=.5pt] (\x,\y) circle (2.0pt);
  }
  \draw[lavender,line width=1.55pt,line join=round]
    (0,22) -- (1,11) -- (2,23) -- (3,21) -- (4,16);
  \foreach \x/\y in {0/22,1/11,2/23,3/21,4/16}{
    \filldraw[fill=lavender,draw=white,line width=.55pt] (\x,\y) circle (2.4pt);
  }
  \node[below=4pt,text=lavender,font=\tickfont\bfseries] at (1,11){11};
  \node[above=4pt,text=lavender!85,font=\tickfont] at (2,28){28};

  \draw[ochre!70,line width=.5pt] (4.06,61) -- (4.30,65);
  \node[anchor=west,text=ochre,font=\tickfont\bfseries] at (4.34,65){Early stop (C)\enspace 61\%};
  \draw[ochre!55,line width=.5pt] (4.06,56) -- (4.30,52);
  \node[anchor=west,text=ochre!75,font=\tickfont] at (4.34,52){Early stop (B)\enspace 56\%};

  \draw[lavender!55,line width=.5pt] (4.06,24) -- (4.30,27);
  \node[anchor=west,text=lavender!80,font=\tickfont] at (4.34,27){Budget cap (B)\enspace 24\%};
  \draw[lavender!70,line width=.5pt] (4.06,16) -- (4.30,13);
  \node[anchor=west,text=lavender,font=\tickfont\bfseries] at (4.34,13){Budget cap (C)\enspace 16\%};
\end{scope}
\end{tikzpicture}}
\caption{\textbf{Multi-round repeated-task success and failure modes on 100 fixed RoboLab scenes.}
\textbf{a}~Native success rates across four collection rounds (R1--R4) branching from the shared R0 no-notes baseline (15\%, Group~A). Group~B (Gemini~4~Neon playbooks only) climbs steadily to 20\%, whereas Group~C (full four-card suite) jumps to 22\% at R1, dips to 15\% at R2, and recovers to 23\% at R4.
\textbf{b}~Episode termination breakdown on the same 100 scenes, plotting voluntary early stops (\texttt{user\_stopped}) and combined budget exhaustions (\texttt{action\_budget} $+$ \texttt{call\_budget}). Early stopping remains the dominant failure mode (56\%--69\%) across all rounds and conditions.}
\label{fig:notes_rounds}
\end{figure}
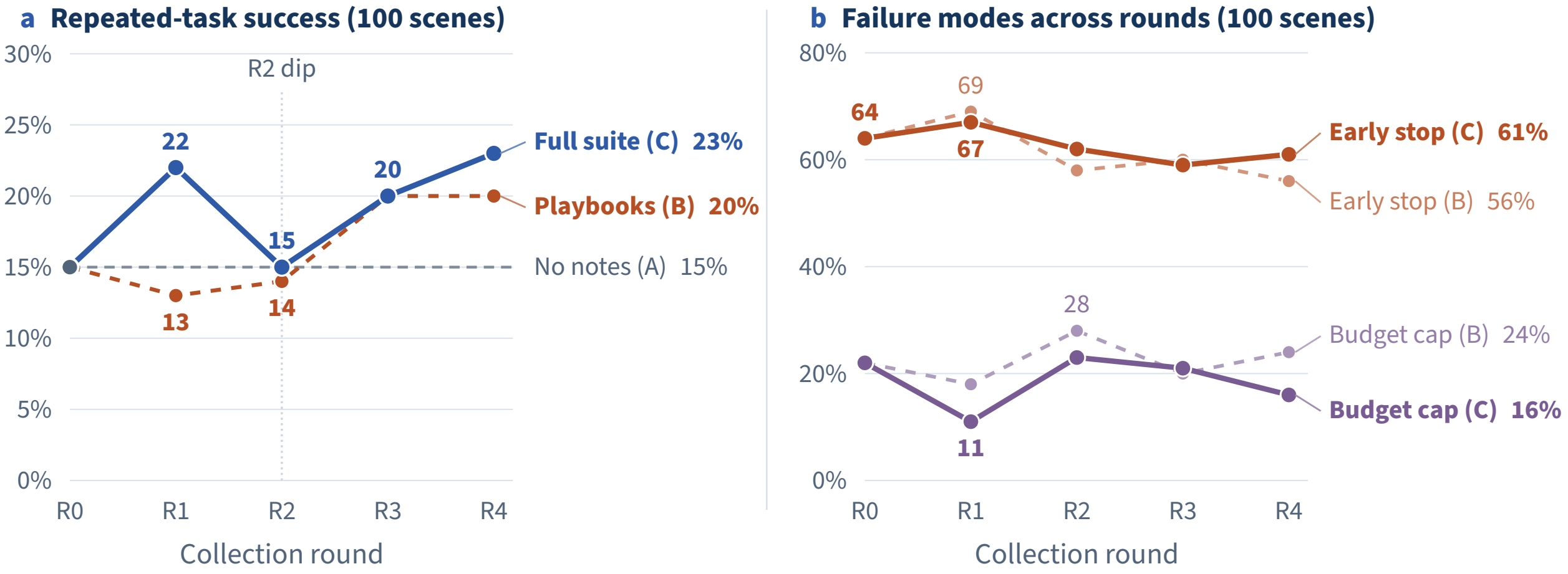

%% file: tables__notes_main.tex
\begin{table}[ht]
\centering\tabfont
\setlength{\tabcolsep}{4pt}
\caption{\textbf{Repeated-task success across four note-collection rounds on 100 fixed RoboLab scenes.}
All groups share the same 10 main tasks $\times$ 10 evaluation seeds (\texttt{9001--9010}) and start from the shared R0 no-notes baseline (Group~A).
The rightmost column reports paired same-scene flips of Group~C over Group~B (fail$\to$success / success$\to$fail).}
\label{tab:notes_main}
\begin{tabular*}{\linewidth}{@{\extracolsep{\fill}}lcccc@{}}
\toprule
Round & Group~A & Group~B & Group~C & C vs.\ B Flips \\
(100 scenes) & (No notes) & (Playbooks only) & (Full suite) & (+ / $-$) \\
\midrule
R0 & 15.0\% (15/100) & --- & --- & --- \\
R1 & --- & 13.0\% (13/100) & 22.0\% (22/100) & $+14$ / $-5$ \\
R2 & --- & 14.0\% (14/100) & 15.0\% (15/100) & $+10$ / $-9$ \\
R3 & --- & 20.0\% (20/100) & 20.0\% (20/100) & $+10$ / $-10$ \\
\keyrow
\textbf{R4} & --- & 20.0\% (20/100) & \textbf{23.0\% (23/100)} & $+10$ / $-7$ \\
\midrule
\multicolumn{5}{l}{\emph{Subgroup breakdown at R0 (Group~A) vs.\ R4 (Groups~B and~C)}}\\
6 non-zero-baseline tasks (60 scenes) & 25.0\% (15/60) & 31.7\% (19/60) & 35.0\% (21/60) & --- \\
4 zero-baseline tasks (40 scenes) & 0.0\% (0/40) & 2.5\% (1/40) & 5.0\% (2/40) & --- \\
9 tasks excl.\ cube bias (90 scenes) & 12.2\% (11/90) & --- & 17.8\% (16/90) & --- \\
\bottomrule
\end{tabular*}
\par\smallskip
\begin{minipage}{\linewidth}\footnotesize
Paired flips relative to R0 Group~A: R4 Group~C gains 13 scenes and loses 5 (18 flips; $+9/-4$ on the 90 non-cube scenes), while R4 Group~B gains 14 and loses 9 (23 flips).
Group~B injects only Gemini-4-Neon-distilled \texttt{success\_playbook} cards; Group~C adds \texttt{ETA0-27B}-written guards and \texttt{meta\_principle} cards under the same 800-token per-task budget.
\end{minipage}
\end{table}

%% file: tables__notes_efficiency.tex
\begin{table}[ht]
\centering\tabfont
\setlength{\tabcolsep}{4pt}
\caption{\textbf{Execution efficiency on succeeded main-evaluation episodes.}
Pooled medians aggregate all succeeded scenes in each condition and therefore shift with task composition.
The paired scope restricts R0 Group~A and R4 Group~C to the 10 identical scenes solved by both.}
\label{tab:notes_efficiency}
\begin{tabular*}{\linewidth}{@{\extracolsep{\fill}}llccc@{}}
\toprule
Scope & Condition & Succeeded ($n$) & Median actions ($\downarrow$) & Median wall-clock (s, $\downarrow$) \\
\midrule
All succeeded & R0 Group~A & 15 & 15.0 & 151.1 \\
All succeeded & R4 Group~B & 20 & 13.5 & 126.7 \\
All succeeded & R4 Group~C & 23 & 12.0 & 126.2 \\
\midrule
Common-success (paired) & R0 Group~A & 10 & 22.5 & 165.4 \\
\keyrow
\textbf{Common-success (paired)} & \textbf{R4 Group~C} & 10 & \textbf{15.5} & 177.2 \\
\bottomrule
\end{tabular*}
\end{table}

%% file: tables__notes_transfer.tex
\begin{table}[ht]
\centering\tabfont
\setlength{\tabcolsep}{4pt}
\caption{\textbf{Zero-shot transfer on six held-out RoboLab tasks (60 scenes) using frozen R4 notes.}
Under exact task-name lookup, Group~B injects zero cards on held-out tasks and acts as a no-notes replicate of Group~A.
Group~C injects three \texttt{meta\_principle} cards (159 tokens) on every scene.}
\label{tab:notes_transfer}
\begin{tabular*}{\linewidth}{@{\extracolsep{\fill}}llccc@{}}
\toprule
Transfer split & Task name & Group~A (/10) & Group~B (/10) & Group~C (/10) \\
\midrule
Near & \texttt{BowlStackingRightOnLeftTask} & 0 & 0 & 0 \\
Near & \texttt{MustardInRightBinTask} & 1 & 1 & 0 \\
Near & \texttt{MustardAboveRaisinTask} & 0 & 2 & 0 \\
\keyrow
\textbf{Near subtotal} & 30 scenes (familiar objects) & \textbf{1/30} & \textbf{3/30} & \textbf{0/30} \\
\midrule
Far & \texttt{GrabABagelTask} & 2 & 0 & 1 \\
Far & \texttt{RedDishesInBinTask} & 0 & 0 & 0 \\
Far & \texttt{RubiksCubeBehindBowlTask} & 0 & 1 & 0 \\
\keyrow
\textbf{Far subtotal} & 30 scenes (new objects) & \textbf{2/30} & \textbf{1/30} & \textbf{1/30} \\
\midrule
\textbf{Total} & \textbf{60 scenes} & \textbf{3/60 (5.0\%)} & \textbf{4/60 (6.7\%)} & \textbf{1/60 (1.7\%)} \\
\bottomrule
\end{tabular*}
\end{table}

%% file: drafts__piper_failure_cases.tex
\FloatBarrier
\Needspace{.68\textheight}
\section{Failure Cases on the Unseen Piper Embodiment}
\label{app:piper-failures}

\textbf{Sleeve replacement.}
The left gripper closed around the brown sleeve but released it before
it cleared the post. With the post still occupied, the right arm could
not fit the white tube over it.

\begin{figure}[!ht]
\centering
\begin{minipage}[t]{.323\linewidth}\centering
\includegraphics[trim=0 114 0 114,clip,width=\linewidth]{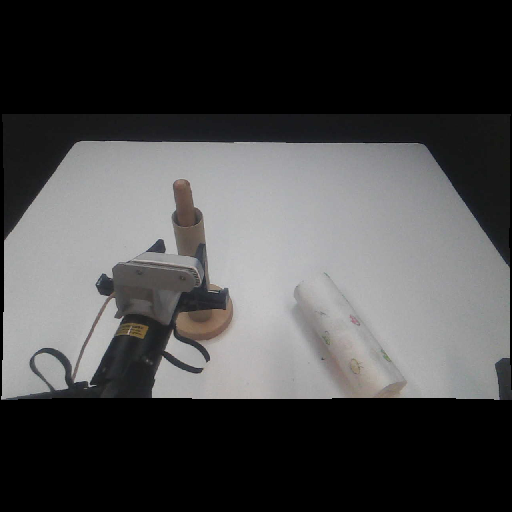}\par
\vspace{2pt}\framecaption{Approach}\end{minipage}\hfill
\begin{minipage}[t]{.323\linewidth}\centering
\includegraphics[trim=0 114 0 114,clip,width=\linewidth]{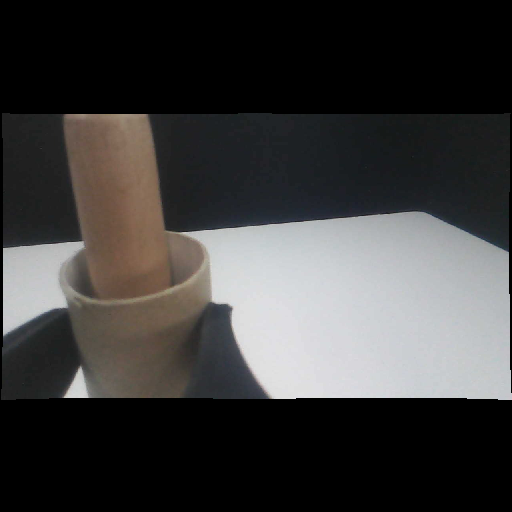}\par
\vspace{2pt}\framecaption{Wrist view during the lift}\end{minipage}\hfill
\begin{minipage}[t]{.323\linewidth}\centering
\includegraphics[trim=0 114 0 114,clip,width=\linewidth]{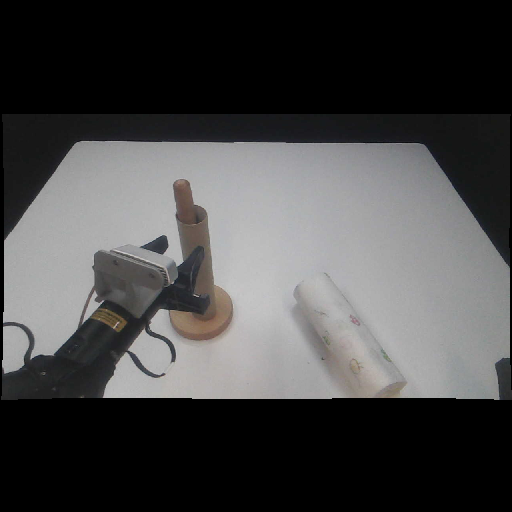}\par
\vspace{2pt}\framecaption{Sleeve still on the post}\end{minipage}
\caption{\textbf{Incomplete sleeve removal.} The wooden post still extends
above the rim of the sleeve as the gripper lifts.}
\label{fig:piper-sleeve}
\end{figure}

\textbf{Disc insertion.}
The left arm reached the blue disc but lacked the precision to pinch
its thin edge. The fingers closed on the near side of the disc, and the arm
never reached the stage of aligning the hole with the post.

\begin{figure}[!ht]
\centering
\begin{minipage}[t]{.323\linewidth}\centering
\includegraphics[trim=0 114 0 114,clip,width=\linewidth]{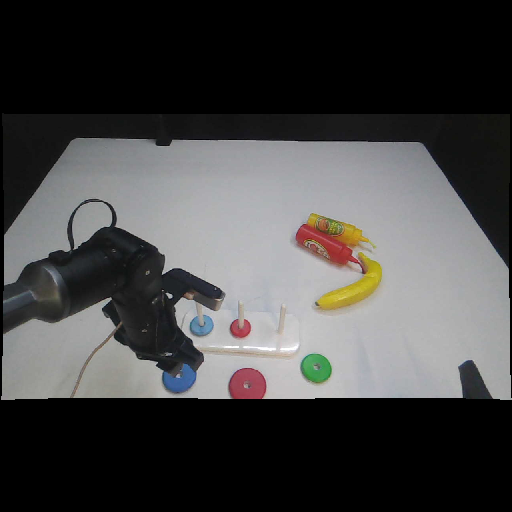}\par
\vspace{2pt}\framecaption{Approach to the blue disc}\end{minipage}\hfill
\begin{minipage}[t]{.323\linewidth}\centering
\includegraphics[trim=0 114 0 114,clip,width=\linewidth]{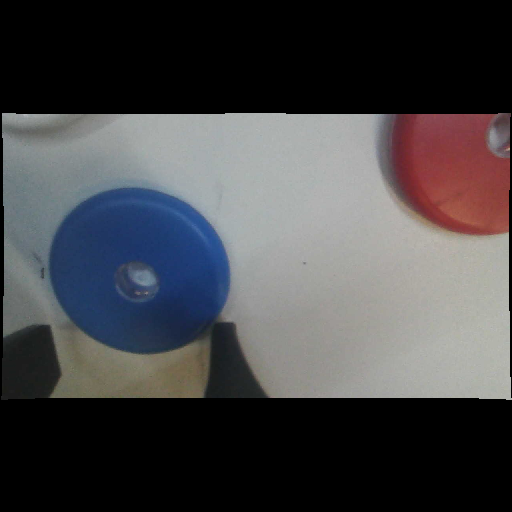}\par
\vspace{2pt}\framecaption{Wrist view before closure}\end{minipage}\hfill
\begin{minipage}[t]{.323\linewidth}\centering
\includegraphics[trim=0 114 0 114,clip,width=\linewidth]{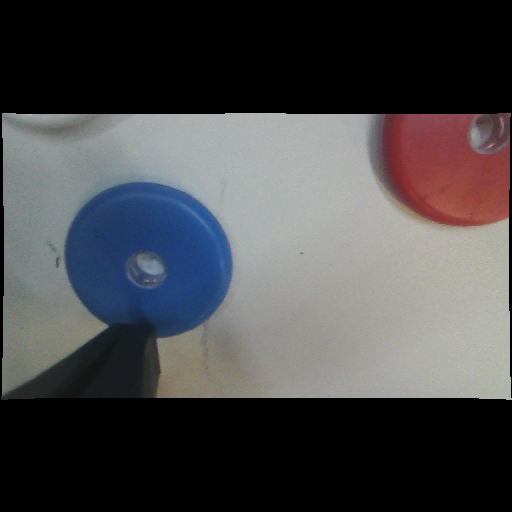}\par
\vspace{2pt}\framecaption{Wrist view after the lift attempt}\end{minipage}
\caption{\textbf{Missed disc grasp.} The wrist views show the fingertips
near one edge of the disc. The images do not confirm that the disc rose with the gripper.}
\label{fig:piper-disc}
\end{figure}

\textbf{Garment folding.}
After placing the first cuff (\cref{fig:piper-cuff}), the right arm
grasped fabric near the same spot and pulled the garment out of position.

\medskip
\textbf{Drawer storage.}
After the drawer opened (\cref{fig:piper-drawer}), the transparent pen
barrel was hard to see in the wrist camera and often lacked valid depth
readings. In subsequent grasp attempts, the right gripper closed and
lifted while the pen stayed on the table.